\documentclass{article}

\usepackage[main, final]{neurips_2026}
\usepackage[utf8]{inputenc}
\usepackage[T1]{fontenc}
\usepackage{hyperref}
\usepackage{url}
\usepackage{booktabs}
\usepackage{amsfonts}
\usepackage{nicefrac}
\usepackage{microtype}
\usepackage{xcolor}
\usepackage{subcaption}

\usepackage{amsmath,amssymb,amsthm}
\usepackage{mathtools}
\usepackage{hyperref}
\usepackage{booktabs}
\usepackage{enumitem}
\usepackage{wrapfig}
\usepackage{tikz}
\usetikzlibrary{arrows.meta,positioning,calc}

\usepackage{calc}
\newlength\myheight
\newlength\mydepth
\settototalheight\myheight{Xygp}
\newcommand*\inlinegraphics[1]{%
  \settototalheight\myheight{Xygp}%
  \settodepth\mydepth{Xygp}%
  \raisebox{-\mydepth}{\includegraphics[height=\myheight]{#1}}%
}

\hypersetup{colorlinks=true, linkcolor=blue, citecolor=blue, urlcolor=blue}

\theoremstyle{plain}
\newtheorem{theorem}{Theorem}[section]
\newtheorem{proposition}[theorem]{Proposition}
\newtheorem{lemma}[theorem]{Lemma}
\newtheorem{corollary}[theorem]{Corollary}
\theoremstyle{definition}
\newtheorem{definition}[theorem]{Definition}
\newtheorem{assumption}[theorem]{Assumption}
\newtheorem{remark}[theorem]{Remark}
\newtheorem{example}[theorem]{Example}

\newtheorem{vignette}[theorem]{Vignette}

\newcommand{\runin}[1]{\noindent\textbf{#1}\hspace{0.6em}}

\newcommand{\wham}{\textcolor{blue}{\textsc{Wham}}}
\newcommand{\emerald}{\textsc{Emerald}}

\title{When Actions Matter: Causal Affordances for Long-Horizon Credit Assignment in World Models}

\author{%
  Pradeep Kr. Banerjee\thanks{Equal contribution} \hspace{2.1em}
  Frank R{\"o}der\footnotemark[1] \hspace{2.1em} Nihat Ay\\
  Institute for Data Science Foundations, Hamburg University of Technology, Hamburg, Germany
}

\begin{document}

\maketitle

\begin{abstract}
Long-horizon tasks require identifying which past decisions actually mattered for distant outcomes. In deep achievement chains, a single early decision can determine success hundreds of steps later, far beyond the reach of short-horizon imagination. We introduce \textsc{Wham}, a world model agent for causal credit assignment in long-horizon tasks. \textsc{Wham} ascends Pearl's causal hierarchy within a learned world model to identify decision-critical bottleneck states, prioritizes replay and imagination around them, and propagates value through sparse bottleneck chains using replay-derived returns. A hierarchical bottleneck critic bridges credit across hundreds of timesteps with provably controlled error. On Crafter, \textsc{Wham} achieves $68.9\%$ ($+9.6$ points over a state-of-the-art baseline), with gains concentrated on the deepest links of the achievement chain: diamond collection rises from $0.3\%$ to $12.2\%$ with the central estimate exceeding the reported human expert rate ($12.0\%$). Long-horizon credit flows where actions shape distant outcomes. 
\end{abstract}

\begin{figure}[h!]
	\centering
    \setlength{\abovecaptionskip}{2pt}
    \setlength{\belowcaptionskip}{-3pt}
	\includegraphics[width=1.0\linewidth]{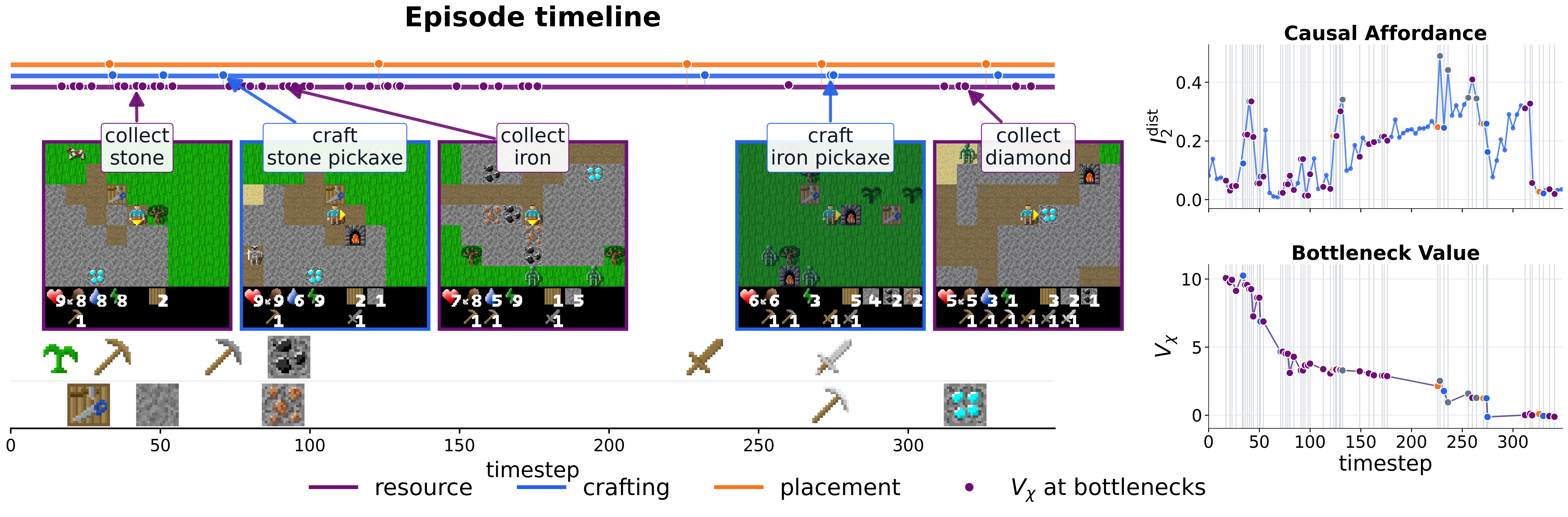}
    \caption{\textbf{\wham{} solves Crafter's diamond chain} (370 step episode).
    \emph{Left:} Episode timeline with observations at key achievements. Colored traces mark resource (purple), crafting (blue), and placement (orange) events; the bottom row shows when each item or tool is first obtained. \emph{Top right:} Causal affordance $I_2^{\mathrm{dist}}$ varies along the trajectory, highlighting states where action choice changes predicted returns. \emph{Bottom right:} The bottleneck value estimate $V_\chi$ is highest early in the chain and decreases as achievements are consumed, showing backward value propagation through the full prerequisite chain. Colored dots mark semantic events and detected bottlenecks, with signal values taken at the nearest stride point. Our code is available at \url{https://wham-rl.github.io/}.}
	\label{fig:diamond_chain}
\end{figure}

\section{Introduction}
\label{sec:introduction}
Which of an agent's past decisions actually mattered for the outcome it eventually achieved? This is the \emph{credit assignment problem} \citep{minsky1961steps,arumugam2021information, ferret2022thesis}: in a long sequence of actions, most are routine (walking, waiting, navigating), while a few are pivotal (acquiring a resource, crafting a tool, choosing to fight or flee). Identifying the pivotal decisions and reinforcing them is the central challenge of learning in sequential environments, particularly when the consequences of an action unfold only after hundreds or thousands of intervening steps. Existing credit assignment methods often rely on temporal proximity, eligibility traces, value bootstrapping, or attention mechanisms to distribute credit \citep{pignatelli2024a}. These mechanisms are powerful, but they do not by themselves explain \emph{why} a particular action mattered for a distant outcome.

World models offer a complementary route. The idea of an internal model as a core component of intelligence has deep roots in cognitive science and mental model theory \citep{sutton1981adaptive,johnsonlaird1983mental,gentner1983mental}, and has been operationalized in reinforcement learning through learned predictive models for planning and control \citep{sutton1991dyna,ha2018world,hafner2019dream,hafner2019learning,hafner2020mastering,hafner2023mastering,schrittwieser2020mastering, lecun2022path}. A learned world model offers a capability that purely reactive agents lack: by simulating counterfactual trajectories from a latent state, the agent can evaluate what would have happened under alternative actions. This transforms credit assignment from a retrospective inference problem into a prospective simulation problem, connecting it naturally to the interventional and counterfactual levels of Pearl's causal hierarchy \citep{pearl2009causality,pearl2019seven,bareinboim2022pearl,peters2017elements}.

Yet current world model agents do not fully exploit this capability for long-horizon credit assignment. Methods such as DreamerV3 \citep{hafner2023mastering} and \emerald{} \citep{burchi2025emerald} train actors from short imagined rollouts, which is effective when relevant rewards are within the imagination horizon. But in deep prerequisite chains, the decisive reward may lie far beyond it. In the Crafter benchmark~\citep{hafner2022benchmarking,matthews2024craftax}, diamond collection requires a sequence of prerequisites, from collecting wood and placing a table to crafting tools and mining rare resources, often spanning hundreds of timesteps (Figure~\ref{fig:crafterdag}). Credit must therefore propagate backward through a long chain of decisions that flat short-horizon imagination cannot bridge by itself. Hierarchical approaches \citep{sutton1999between, botvinick2009hierarchically,VICbacon2017option,hafner2022deep,gumbsch2023learning,schiewer2024exploring,hansen2025htdmpc2} offer a natural path forward, but they often require learning or specifying useful abstractions, subgoals, or temporally extended skills.

We introduce \wham{}, a world model agent for causal credit assignment in long-horizon tasks. We use Pearl's causal hierarchy as a lens for organizing credit assignment queries in the learned world model. We define \emph{causal affordance}, a measure of how much the action choice at a state changes the predicted long run return under model-internal action probes. High affordance states are used as candidate \emph{bottlenecks}: critical junctures in a long achievement chain. We then train a bottleneck value critic on replay-derived returns across detected bottleneck intervals, enabling value propagation over hundreds of primitive steps with provably controlled error. On Crafter, our results show that gains are largest on deeper achievement chains, matching the regime \wham{} is designed to address. We make the following key contributions:
\begin{itemize}[leftmargin=*]
\item \textbf{Causal affordance for long-horizon credit.} We define causal affordance as model-internal action--return mutual information, relate it to a notion of causal influence, and prove it controls Level~2 interventional value gaps that lower bound the ideal Level~3 counterfactual regret (Theorem~\ref{thm:cf_informal}).

\item \textbf{Hierarchical bottleneck value propagation.} We introduce a bottleneck value critic trained on replay-derived inter-bottleneck returns and prove a hierarchical error bound (Theorem~\ref{thm:hierarchical_main}): chain error is controlled by local bottleneck error with natural $\gamma$ attenuation across long gaps.

\item \textbf{Depth-dependent gains on Crafter.} \wham{} scores $68.9\%$, improving by $+9.6$ points over the state-of-the-art baseline \emerald{} with gains concentrated at the deep end of the prerequisite DAG: diamond collection (depth~7) rises from $0.3\%$ to $12.2\%$ as an IQM across ten seeds, with the best seed reaching $18.4\%$. 
\end{itemize}

\section{Background}
\label{sec:background}
\runin{Problem setting.}
We consider a partially observable Markov decision process (POMDP) with observations $o_t \in \mathcal{O}$, actions $a_t \in \mathcal{A}$, rewards $r_t$ received after action $a_t$, and discount factor $\gamma \in [0,1)$. The agent constructs a learned latent state $s_t=(z_t,h_t,\mathcal{K}_t)$, where $z_t$ is a stochastic latent encoding spatial structure, $h_t$ is a deterministic state encoding temporal context, and $\mathcal{K}_t$ is the Transformer cache. The policy $\pi(a_t\mid s_t)$ is trained in latent space to maximize the expected discounted return $G_t = \sum_{k=0}^\infty \gamma^k r_{t+k}$, with rewards after episode termination treated as zero.

\runin{World model.}
We build on \emerald{} \citep{burchi2025emerald}, a Transformer-based world model that extends the Dreamer family \citep{hafner2023mastering} with spatial latent states and masked spatial predictions. The model consists of the following trainable components:
\begin{align}
\setlength{\tabcolsep}{2pt}
\renewcommand{\arraystretch}{1.15}
\begin{tabular}{rllrl}
    & Encoder: & \hspace{0.5em} & $z_t$ & $\sim q_\phi(z_t\mid o_t)$ \\
    & Transformer (TSSM): & & $h_t$ & $= f_\phi(z_{1:t-1},a_{1:t-1})$ \\
    & MaskGIT predictor: & & $\hat z_t$ & $\sim p_\phi(\hat z_t\mid h_t,z_t^{\mathrm{mask}})$ \\
    & Decoder / Reward / Continue heads: & & $\hat o_t,\hat r_{t-1},\hat c_t$ & $\sim p_\phi(\cdot\mid h_t,z_t)$
\end{tabular}
\label{eq:emerald}
\end{align}
The encoder maps image observations to a spatial grid of discrete categorical tokens $z_t \in \{0,\ldots,C-1\}^{H_z \times W_z \times G}$, where $H_z, W_z$ are the spatial dimensions and each of the $G$ groups per spatial cell carries $C$ categories, providing a flexible latent representation \citep{hafner2020mastering}. These spatial latents are projected into temporal feature vectors and processed by a Transformer State Space Model (TSSM) \citep{chen2021transdreamer} with causal self-attention and relative positional encodings \citep{dai2019transformer}. The TSSM maintains a KV cache of the $L$ most recent steps for truncated backpropagation through time \citep{pasukonis2023evaluating}, producing temporal hidden states $h_t$ that carry long range context. The MaskGIT predictor \citep{chang2022maskgit,yan2023temporally} uses spatial attention to predict masked tokens conditioned on $h_t$, enabling accurate multi-step imagination in latent space.

\runin{Actor-critic learning.}
Following DreamerV3 \citep{hafner2023mastering}, the critic predicts a categorical distribution over Symlog-spaced return bins, trained with Symlog cross-entropy; $V_\psi(s_t)$ denotes its scalar value readout. During imagination, the actor $\pi_\theta$ generates $H$-step rollouts from cached KV states. The $\lambda$-return $R_t^\lambda$ bootstraps from $V_\psi$ at the horizon end, providing value targets for the actor. We write $Q_M^\pi(s, a) = \mathbb{E}_M[\sum_{k=0}^\infty \gamma^k r_{t+k} \mid s_t{=}s,  a_t{=}a,  \pi]$ for the action-value function under policy $\pi$ in the world model $M$, and $V_M^\pi(s) = \sum_a \pi(a|s)  Q_M^\pi(s,a)$ for the corresponding state-value function. The model credit $C^M(s,a) = Q_M^\pi(s,a) - V_M^\pi(s)$ measures how much better action $a$ is than the policy average. All learning takes place entirely in latent space. Full architectural and implementation details are provided in Appendix~\ref{app:methods}.

\runin{The credit assignment gap.}
The imagination horizon $H$ (typically 15 steps) limits the actor's foresight. At a state hundreds of steps before a key resource, $R_t^\lambda$ sees only $H$ steps of negligible reward and bootstraps from $V_\psi$, which was itself trained on $H$-step rollouts. Neither component has direct information about rewards far in the future. In Crafter \citep{hafner2022benchmarking}, the diamond achievement sits behind nine prerequisite achievements arranged in a DAG whose longest path has depth~7, spanning hundreds of primitive timesteps, far beyond any fixed imagination horizon; see Figure~\ref{fig:crafterdag} and Appendix~\ref{sub:crafter}. Bridging this gap is the focus of our method.

\section{Method}
\label{sec:method}
Our approach rests on a simple observation: in long-horizon tasks, most timesteps are routine (the agent walks, waits, navigates) and a few are pivotal (the agent crafts a tool, mines a resource, engages an enemy). If we can identify \emph{when actions matter} and propagate value information across the long gaps between these pivotal decisions, we can provide the actor with long-horizon credit that flat imagination cannot reach. We develop this idea in three steps: formalizing ``mattering'' through causal affordances (\S\ref{sec:causal_affordance}), using the resulting signal to focus learning (\S\ref{sec:causal_replay}), and building a hierarchical value mechanism that bridges credit across long bottleneck chains (\S\ref{sec:bottleneck_value}).

\subsection{Causal Affordance: When Does the Action Matter?}
\label{sec:causal_affordance}
\runin{Pearl's causal hierarchy and the world model.}
Pearl's \emph{ladder of causation} \citep{pearl2009causality, bareinboim2022pearl} distinguishes three levels of causal reasoning. Level~1 (\textit{association}) asks ``what do I observe?'' and involves only passive statistical dependencies. Level~2 (\textit{intervention}) asks ``what happens if I act?'' and requires the ability to simulate the effect of deliberately setting a variable. Level~3 (\textit{counterfactual}) asks ``what would have happened had I acted differently?'' and additionally requires reasoning about the specific noise realization that produced the observed outcome.

A trained world model provides a natural vehicle for ascending this hierarchy. By composing the Transformer step $h_{t+1} = f_\phi(z_{1:t}, a_{1:t})$ with the dynamics predictor $\hat{z}_{t+1} \sim p_\phi(\hat{z}_{t+1} \mid h_{t+1})$, the model can simulate what happens under different actions from the same state. We write $p_\phi(z' \mid s, a)$ as shorthand for this composed transition. This is not merely statistical prediction: in the learned one-step dynamics structural causal model (SCM), conditioning on the latent state and setting the action computes the model-internal interventional distribution:
\begin{align}P_\phi(z' \mid \operatorname{do}(A=a),S=s) = P_\phi(z' \mid A=a,S=s) = p_\phi(z'\mid s,a).\end{align}
Thus, action probes in the learned world model are interventional \emph{inside the learned model}. We exploit this to define a principled measure of action importance.

\runin{Causal affordance.}
We define the \emph{causal affordance} of a state as the mutual information between the action and the return, conditioned on the state:
\begin{definition}[Causal Affordance]
\label{def:I2dist_main}
The distributional causal affordance at state $s$ under policy $\pi$ and world model $M$ is
\begin{align}I_2^{\mathrm{dist}}(s) \doteq  I_\pi^M(A;  G \mid S{=}s) = \sum_{a \in \mathcal{A}} \pi(a \mid s) D_{\textup{KL}}\!\Big(P_M(G \mid \operatorname{do}(A{=}a),  S{=}s) \|  P_{M,\pi}(G \mid S{=}s)\Big) \label{eq:I2dist}\end{align}
where $P_M(G \mid \operatorname{do}(A{=}a), S{=}s)$ is the return distribution under intervention $\operatorname{do}(A{=}a)$ followed by policy $\pi$ in the world model, and $P_{M,\pi}(G \mid S{=}s) = \sum_a \pi(a|s)  P_M(G \mid \operatorname{do}(A{=}a), S{=}s)$ is the policy marginal return distribution. In the implementation, this ideal policy-weighted quantity is approximated by a finite probe-weighted critic quantity under a probe distribution $\rho$. Details of the probe procedure, mode selection, and the continuation return critic are given in Appendix~\ref{sec:I2_probes}.
\end{definition}
When $I_2^{\mathrm{dist}}(s)$ is large, different policy-supported actions lead to substantially different return distributions: the agent is at a \emph{decision point}. When it is near zero, policy-supported actions produce similar long-run outcomes: the state is routine.

Three properties of this definition merit emphasis. First, $I_2^{\mathrm{dist}}$ operates in \emph{return space} through the distributional critic, not in state space. Visually dramatic changes do not by themselves inflate $I_2^{\mathrm{dist}}$; the score depends on differences between the return distributions predicted under alternative actions. Second, by Corollary~\ref{cor:distributional_affordance_level2}, $I_2^{\mathrm{dist}}$ is a Level~2 model-internal interventional query in Pearl's hierarchy: it measures the effect of setting the action inside the learned world model, not a purely observational association. Third, $I_2^{\mathrm{dist}}$ coincides with a state conditional form of the edge-cutting \textit{causal influence} \citep{janzing2013quantifying} of the action on the return inside the learned model, measuring the information that flows from the action choice to the long-run outcome through the model's dynamics (Proposition~\ref{prop:edge_cutting_equals_mi}).

\runin{Complementary information signals.}
The causal affordance $I_2^{\mathrm{dist}}$ is complemented by two auxiliary metrics at different levels of the causal hierarchy (Theorem~\ref{thm:causal_hierarchy_correspondence}). \emph{Prediction surprise} $I_1(t) = D_{\text{KL}}(q_\phi(z_t \mid o_t) \| p_\phi(z_t \mid h_t))$ is a Level~1 (associational) measure that detects states where the observation was unexpected given the temporal context (see Appendix~\ref{app:I1}). \emph{State sensitivity} $I_3^{\mathrm{dist}}$ perturbs a subset of the latent tokens via MaskGIT inpainting, propagates both factual and perturbed states through the dynamics, and compares the resulting return distributions. Since the perturbation retains part of the factual latent evidence while resampling the masked tokens, $I_3^{\mathrm{dist}}$ is a Level~3 inspired partial abduction state sensitivity probe that can identify spatially localized features to which the predicted return is sensitive. Details of the $I_3^{\mathrm{dist}}$ probe are provided in Appendix~\ref{app:I3dist}.

\runin{Theoretical grounding.}
A natural Level~3 measure of action importance is the \emph{expected counterfactual regret} $\bar R_{\mathrm{CF}}(s,a)$: how much better the agent could have done with a different action under the same abduced stochastic factors. This is a Pearl Level~3 quantity because it requires a shared-noise coupling between factual and counterfactual trajectories. Computing it exactly is expensive and requires specifying a complete counterfactual SCM. We therefore use $I_2^{\mathrm{dist}}$ as a tractable Level~2 proxy that compares action-conditioned return distributions under learned model interventions. The following result, proved in Appendices~\ref{sec:causal_affordance_theory} and~\ref{sec:cf_regret}, states the precise relationship.

\begin{theorem}[Counterfactual regret and Level~2 affordance]
\label{thm:cf_informal}
Fix a state $s$ and a finite probed action set $\mathcal{A}_s\subseteq\mathcal{A}$ with probe distribution $\rho(\cdot\mid s)$ positive on $\mathcal{A}_s$, and let $a\in\mathcal{A}_s$. Here $I_2^{\mathrm{dist}}(s)$ denotes the ideal return distribution affordance under $\rho$. \textup{(a)} The expected counterfactual regret $\bar R_{\mathrm{CF}}(s,a)$ dominates the Level~2 interventional value gap $\Delta_{\mathrm{int}}(s,a) = \max_{a'\in\mathcal{A}_s} Q_M^\pi(s,a')-Q_M^\pi(s,a)$. That is, $\bar R_{\mathrm{CF}}(s,a) \geq \Delta_{\mathrm{int}}(s,a)$. \textup{(b)} Under a bounded return or sub-Gaussian return assumption, $I_2^{\mathrm{dist}}(s)$ gives a computable upper bound on the Level~2 gap $\Delta_{\mathrm{int}}(s,a)$ over the probed action support. \textup{(c)} If $I_2^{\mathrm{dist}}(s)=0$ and every action in $\mathcal{A}_s$ has positive probe probability, then all probed actions have identical model-based return distributions and hence $\Delta_{\mathrm{int}}(s,a)=0$ for every $a\in\mathcal{A}_s$.
\end{theorem}
Part~(c) is a Level~2 zero gap guarantee. The stronger Level~3 zero regret conclusion requires an additional shared noise condition (Appendix~\ref{sec:cf_regret}). Thus, $I_2^{\mathrm{dist}}$ is an efficient Level~2 screening signal for decision-critical states. States with small ideal $I_2^{\mathrm{dist}}$ have small interventional value gaps, motivating their deprioritization in practice.

\subsection{Causal Replay and Imagination Steering}
\label{sec:causal_replay}
The three information signals $I_1$, $I_2^{\mathrm{dist}}$, $I_3^{\mathrm{dist}}$ drive two mechanisms that focus learning on decision-critical transitions.

\runin{Causal prioritized replay.}
At every $s$-th timestep (a \emph{stride point}), compute the combined priority
\begin{align}p(t) = \max\Big(\alpha_1 \bar{I}_1(t) + \alpha_2 \bar{I}_2^{\text{dist}}(t) + \alpha_3 \bar{I}_3^{\text{dist}}(t),\ \epsilon\Big) \label{eq:priority}\end{align}
where $\bar{I}_k$ denotes running mean normalization, $\epsilon$ is a priority floor, and $\alpha_1, \alpha_2, \alpha_3, \epsilon$ are hyperparameters (see Appendix~\ref{app:hyperparams}). The episode level priority is the mean of the top $q\%$ of stride point priorities within the episode: $P(\text{ep}) = \text{TopQ}_{q}(\{p(t) : t \in \text{ep}\})$. Episodes are sampled for replay with probability proportional to $P(\text{ep})^\zeta$, ensuring that episodes containing rare, decision-critical events are revisited more frequently.

\runin{Priority biased imagination starts.}
Within the current batch of replayed chunks, imagination starts are sampled from a mixture of two distributions over stride points, one proportional to $p(t)^\kappa$ and the other uniform (Appendix~\ref{app:cpr}).

\subsection{Bottleneck Detection and Hierarchical Value Propagation}
\label{sec:bottleneck_value}

The causal affordance $I_2^{\mathrm{dist}}$ identifies \emph{where} actions matter. The remaining challenge is propagating value information \emph{across} the long gaps between these decision points, which span hundreds of timesteps and far exceed the imagination horizon $H$.

\runin{Bottleneck detection.}
At each stride point, the \emph{bottleneck score} combines the absolute magnitude of $I_2^{\mathrm{dist}}$ with a local contrast signal:
\begin{align}B(t) = I_2^{\mathrm{dist}}(t) \cdot \max\!\Big(0, I_2^{\mathrm{dist}}(t) - \text{LocalAvg}_{\Delta}(I_2^{\mathrm{dist}})\Big) \label{eq:bottleneck_score}\end{align}
where $\mathrm{LocalAvg}_{\Delta}$ averages over neighboring stride points within $\Delta$ stride units. The product is large only when affordance is both absolutely high and locally unusual, filtering out regions of uniformly elevated affordance, such as sustained combat. A learned boundary head, with the same architecture as the continue predictor and independent parameters, supplies a complementary event signal $\delta_t\in\{0,1\}$ that modulates the score as $B_{\mathrm{dual}}(t)=B(t)(\omega_1+\omega_2\delta_t)$, preserving it when the signals agree and attenuating it otherwise. States whose active score exceeds a running adaptive threshold are detected as \textit{bottleneck states}; before boundary activation, detection uses the raw score. Appendices~\ref{app:bottleneck} and~\ref{app:event_aware} give the supervision and detection details.

\runin{Bottleneck tables.}
For each episode in the replay buffer, we maintain an ordered list of detected bottlenecks $\mathcal{T}(\text{ep}) = [(t_i, z_{t_i}, h_{t_i})]_{i=1}^{n}$, storing the timestep and detached latent features at each bottleneck. Entries are added incrementally at scheduled table updates, with features refreshed when an entry is detected again. Tables for evicted episodes are removed at periodic scans.

\runin{Bottleneck value critic.}
A separate value network $V_\chi$ (same architecture as the baseline critic $V_\psi$, with independent parameters $\chi$) is trained on \emph{actual replay data} spanning bottleneck-to-bottleneck intervals. For consecutive bottleneck entries $(s_i, s_{i+1})$ with inter-bottleneck gap $\Delta_i = t_{i+1} - t_i$, the training target is:
\begin{align}G_i^{\text{BN}} = \sum_{\delta=0}^{\Delta_i - 1}\gamma^\delta r_{t_i+\delta} + \gamma^{\Delta_i} \mathrm{sg}\big(V_\chi(s_{i+1})\big) \label{eq:G_bn}\end{align}
where the rewards $r_{t_i+\delta}$ are read directly from the replay buffer (not predicted by the model) and $\mathrm{sg}(\cdot)$ denotes stop-gradient. For the final bottleneck in an episode, the target is the Monte Carlo return to episode end with no bootstrap. This TD style bootstrapping across bottleneck pairs creates a value chain: $V_\chi$ at later bottlenecks propagates backward to earlier ones, enabling value estimation over long inter-bottleneck intervals. A key structural property makes this chain robust: the inter-bottleneck reward sums are read from replay, rather than predicted by the learned dynamics model, and bootstrapping occurs only at sparse bottleneck states. The following result, proved in Appendix~\ref{sec:hierarchical}, formalizes the resulting error propagation conditional on a fixed bottleneck chain.

\begin{theorem}[Hierarchical Bottleneck Value Bound]
\label{thm:hierarchical_main}
Let $s_1,\ldots,s_n$ be a fixed replay chain of bottleneck states with inter-bottleneck gaps $\Delta_1,\ldots,\Delta_{n-1}$. Let $T^{\mathrm{BN}}$ denote the bottleneck Bellman operator induced by replay rewards along this chain, and suppose that the bottleneck critic $V_\chi$ satisfies the local residual bound $\left|V_\chi(s_i)-(T^{\mathrm{BN}}V_\chi)(s_i)\right|\leq \epsilon_\chi \quad \text{for every } i=1,\ldots,n$. Then
$$\left|V_\chi(s_1)-V^{\mathrm{BN},*}(s_1)\right| \leq\epsilon_\chi\sum_{j=0}^{n-1} \gamma^{\sum_{k=1}^{j}\Delta_k},$$
where the inner sum is interpreted as zero for $j=0$, and $V^{\mathrm{BN},*}$ is the true bottleneck chain return for the fixed chain.
\end{theorem}

\begin{example}[Crafter diamond chain]\label{ex:diamondchainVchi}
Figure~\ref{fig:diamond_chain} highlights stone collection, stone pickaxe crafting, iron collection, iron pickaxe crafting, and diamond collection across approximately $280$ primitive steps. For an illustrative chain anchored at these five milestones, the rounded event times give a cumulative discount coefficient of approximately $3.7$ at $\gamma=0.997$. Theorem~\ref{thm:hierarchical_main} therefore bounds the first anchor's error by approximately $3.7\epsilon_\chi$ under the local residual assumption. The roughly $185$ step gap between iron collection and iron pickaxe crafting illustrates how a single replay segment can span far beyond the $15$ step imagination horizon. Example~\ref{ex:diamond} gives the calculation.
\end{example}

\runin{Event-to-event prediction and fused value.}
While $V_\chi$ is trained from bottleneck-to-bottleneck targets, the actor also needs signal \emph{between} bottlenecks. 
A lightweight predictor $W_\xi$ takes the same latent features as all other heads and outputs the predicted features of the next bottleneck, $\hat s_\tau$, together with two scalars: the predicted time to the next event boundary $\widehat{\Delta\tau}$ and the predicted accumulated discounted reward $\hat{r}_{t:\tau}^\gamma$ until that boundary. These combine with the scalar readout of $V_\chi$ at the predicted bottleneck features to produce the implemented long-horizon value estimate from any state:
\begin{align}
V^{\mathrm{long}}(s_t)=\hat r^\gamma_{t:\tau}+\gamma^{\widehat{\Delta\tau}}\mathrm{sg}\big(V_\chi(\hat s_\tau)\big).
\label{eq:vlong}
\end{align}
Since $s_t$ need not itself be a detected bottleneck, the predictor supplies the next bottleneck's features $\hat s_\tau$ for evaluating $V_\chi$; the formal chain bound (Appendix~\ref{sec:hierarchical}) applies at detected bottleneck states, while feature prediction introduces an additional approximation. Appendix~\ref{sec:event_transition_model} gives the predictor details. The fused value blends the standard $\lambda$-return (short-horizon, from imagination) with this long-horizon estimate:
\begin{align}
V^{\mathrm{fused}}(s_t)=\nu R_t^\lambda+(1-\nu)V^{\mathrm{long}}(s_t),
\label{eq:vfused}
\end{align}
where $\nu\in[0,1]$ controls the blend. The actor uses normalized advantages derived from $V^{\mathrm{fused}}(s_t)-V_\psi(s_t)$, and the critic is trained on $V^{\mathrm{fused}}$ targets (rather than $R_t^\lambda$) for actor-critic consistency. As $V_\psi$ bootstraps subsequent imagined returns, its fused training targets carry information beyond the imagination horizon into policy learning. This consistency can make the distributional critic sensitive to long-horizon value differences from $V^{\textup{long}}$, which in turn can make $I_2^{\mathrm{dist}}$ more effective at detecting bottleneck states deep in the achievement chain.

\runin{Putting it together.}
Across the scheduled training updates: \emph{(i)} the TSSM processes a chunk, and causal probes compute or reuse $I_1$, $I_2^{\mathrm{dist}}$, $I_3^{\mathrm{dist}}$ at stride points; \emph{(ii)} the priority signal $p(t)$ drives episode replay sampling and imagination starts; \emph{(iii)} bottleneck states detected from the active score are stored in per-episode tables; \emph{(iv)} $V_\chi$ trains on bottleneck pair returns read from the replay buffer; \emph{(v)} during imagination, $W_\xi$ predicts the next bottleneck features and $V^{\mathrm{fused}}$ blends the short horizon $R_t^\lambda$ with the long horizon $V^{\text{long}}$, providing chain aware value targets to the critic. The bottleneck tables grow incrementally as training progresses, and the value estimates improve through the bootstrapping chain. The overall effect is that the actor can receive credit information about the downstream achievement chain through the critic used to bootstrap subsequent imagined returns, not merely the next $H$ steps. The complete training loop is given in Appendix~\ref{app:training_loop}.

\section{Experiments}
\label{sec:Experiments}

\begin{figure}[ht]
  \centering
  \includegraphics[width=1.0\linewidth]{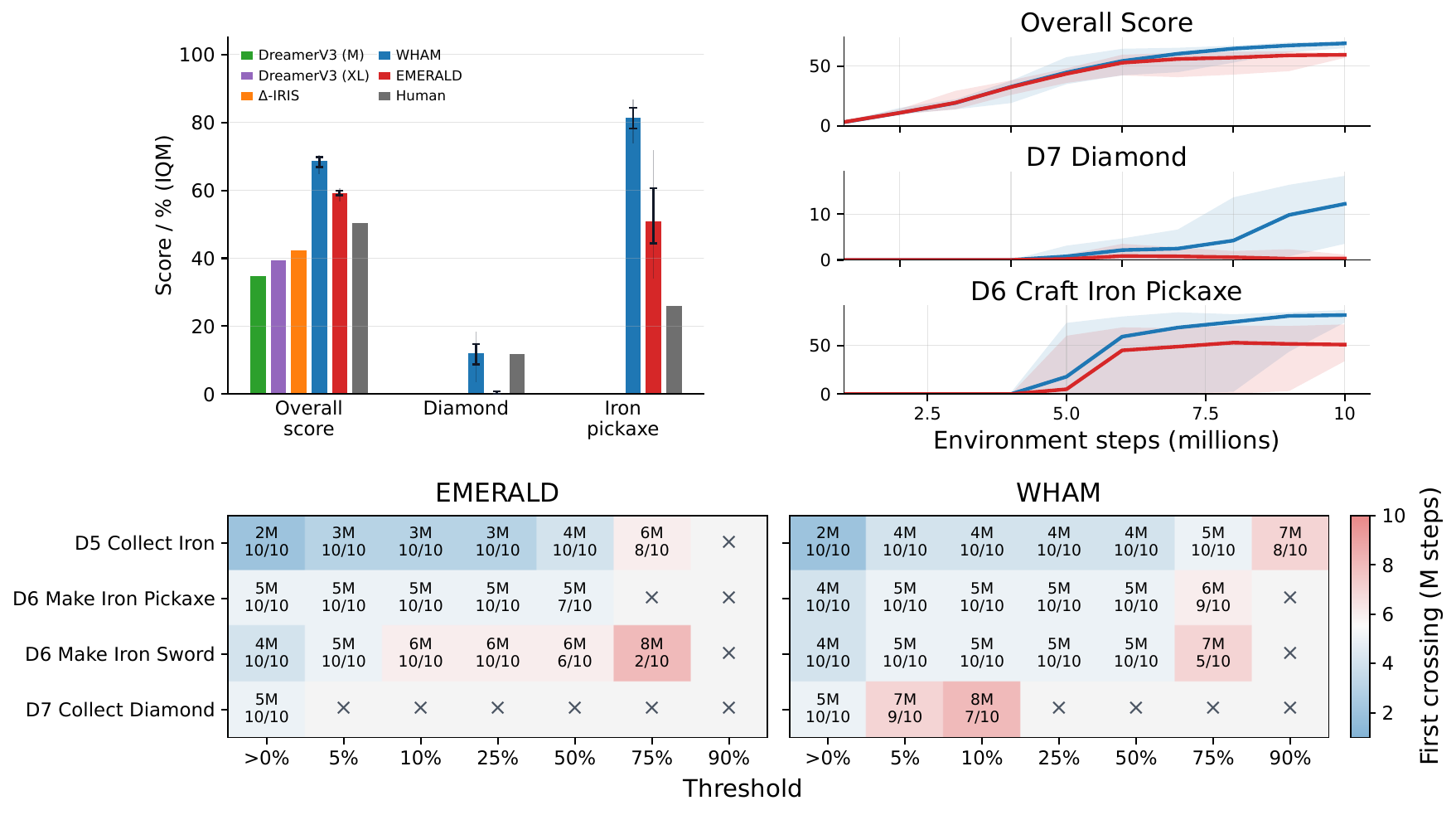}
  \caption{\textbf{\wham{} improves Crafter performance, learning dynamics, and deep chain progress over \emerald{}.} (a) Final overall score and success rates for \textit{Collect Diamond} and \textit{Make Iron Pickaxe}. The \wham{} and \emerald{} point estimates are IQMs across ten seeds with $95\%$ bootstrap confidence intervals (capped bars) and seed ranges (thin lines); Human, DreamerV3, and $\Delta$-IRIS values are taken from \citet{burchi2025emerald}. (b) Learning curves for the overall score, \textit{Collect Diamond}, and \textit{Make Iron Pickaxe} across ten seeds. Lines show IQMs and shaded regions show the minimum and maximum across seeds. (c) Time to success thresholds for the achievements at depths 5 to 7. Each cell reports the earliest crossing across seeds and the number of seeds that cross within the training budget; $\times$ indicates no crossing. Compared with \emerald{}, \wham{} reaches the higher thresholds of the deepest achievements earlier and with higher seed coverage.  
  The earliest \wham{} crossing of $75\%$ Iron Pickaxe success occurs at $6$M steps, with $9/10$ seeds reaching this threshold over training; the corresponding values for $10\%$ Diamond success are $8$M steps and $7/10$ seeds. \emerald{} almost never reaches the end of the chain ($0.3\%$ diamond), while \wham{} reaches $12.2\%$, compared with the reported human expert rate of $12.0\%$. The human reference lies within the \wham{} confidence interval.}
  \label{fig:main_results}
\end{figure}

\subsection{Improvement with Chain Depth}
\label{sub:chaindepth}
We evaluate \wham{} on Crafter \citep{hafner2022benchmarking}, a procedurally generated 2D survival environment with 22 achievements organized in a prerequisite DAG whose longest path has depth~7 (collect diamond; see Appendix~\ref{sub:crafter} and Figure~\ref{fig:crafterdag}). The overall score is the standard Crafter aggregate
\begin{align}\label{eq:crafter_score}
S = \exp\left(\frac{1}{N}\sum_{i=1}^{N}\ln(1+s_i)\right) - 1, \qquad N = 22,
\end{align}
where $s_i \in [0,100]$ is the success rate of achievement $i$. The score is computed independently per seed over 256 evaluation episodes and then aggregated across seeds. 
We compare against \emerald{} \citep{burchi2025emerald}, reimplemented in JAX on Craftax-Classic \citep{matthews2024craftax}, using the same base architecture, training budget (10M steps), and evaluation protocol; the only additions are causal information metrics, prioritized replay, and hierarchical value propagation (Section~\ref{sec:method}).

\runin{Main result.}
Table~\ref{tab:crafter_achievement_success} presents per achievement success rates sorted by chain depth, reported as the interquartile mean (IQM) with $95\%$ bootstrap confidence intervals over $10$ seeds \citep{agarwal2021deep}. \wham{} scores $68.9\%$ [$66.9$, $69.8$], improving $+9.6$ points over \emerald{}'s $59.3\%$ [$58.5$, $59.9$] and substantially exceeding human expert performance ($50.5\%$); the two confidence intervals are disjoint.
The gain is not uniformly distributed across achievements: it concentrates overwhelmingly on the deepest links in the prerequisite DAG, consistent with \wham{}'s design as a long-horizon credit assignment mechanism. See Figure~\ref{fig:main_results} and Figures~\ref{fig:achievement_score_All}, \ref{fig:heatmap_crossing} in Appendix~\ref{app:Experiments}.

\runin{Depth-dependent improvement pattern.}
Improvements are concentrated at the deep end of the prerequisite DAG: the mean change per depth stays within $\pm 2.7$ points at depths 0 to 4, then rises to $+9.7$, $+17.9$, and $+11.9$ points at depths 5, 6, and 7. 
At every deep chain achievement (collect iron, make iron pickaxe, collect diamond) the \wham{} and \emerald{} confidence intervals are disjoint.

At \emph{depth 0} (no prerequisites: collect wood, collect drink, eat cow, collect sapling, defeat zombie, defeat skeleton, wake up), improvements are marginal and mixed: the mean $\Delta$ is $+0.8$ points, with only wake up ($-1.4$) and collect sapling ($-0.1$) showing small decreases. These achievements have no prerequisites, so \wham{}'s long-horizon mechanisms may provide little additional signal.

At \emph{depths 1 to 4} (place table through place furnace), changes are small and mixed, ranging from $-0.4$ to $+6.4$ points. The baseline already achieves $>90\%$ on most of these, leaving limited headroom. The largest gain is make stone sword ($+6.4$), which requires a slightly longer chain and may benefit from improved prioritization. Make stone pickaxe ($+2.5$) and make stone sword have disjoint confidence intervals; the remaining intervals at these depths overlap.

The transition occurs at \emph{depth 5} (collect iron, $+9.7$ points: $80.3\% \to 90.0\%$, disjoint intervals). Collecting iron requires the agent to have previously crafted a stone pickaxe (depth~4) and to locate and mine an iron deposit, a sequence that can extend beyond the imagination horizon. The bottleneck value critic $V_\chi$ can bridge this gap by propagating the iron collection reward backward through the stone pickaxe bottleneck.

At \emph{depth 6}, the pattern intensifies. Iron pickaxe success jumps by $+30.5$ points ($51.0\% \to 81.5\%$), the single largest absolute improvement in Table~\ref{tab:crafter_achievement_success}, with well separated confidence intervals (\emerald{} [$44.4$, $60.7$] versus \wham{} [$78.3$, $84.3$]). In the diamond chain of Figure~\ref{fig:diamond_chain}, iron pickaxe requires make stone pickaxe $\to$ collect iron $\to$ make iron pickaxe, spanning roughly $200$ timesteps. The baseline's $51.0\%$ success indicates it reaches iron pickaxe in about half the evaluation episodes and cannot reliably plan for it; \wham{}'s $81.5\%$ indicates more consistent success. Make iron sword, a leaf node that is not on the diamond prerequisite path (Figure~\ref{fig:crafterdag}), improves more modestly ($+5.3$) likely because sword crafting competes with pickaxe crafting for the same iron resource; as an off-chain achievement it may benefit from \wham{}'s prioritization, and its confidence intervals overlap.

At \emph{depth 7}, diamond collection rises from $0.3\%$ to $12.2\%$, with disjoint confidence intervals (\emerald{} [$0.1$, $0.8$] versus \wham{} [$8.7$, $14.7$]). The \emerald{} baseline's near zero rate is consistent with a $15$ step imagination horizon providing no \emph{direct} imagined return signal for the diamond reward, leaving credit to propagate through a long chain of bootstrapped updates. Notably, \wham{}'s IQM diamond rate of $12.2\%$ exceeds the human expert rate ($12.0\%$) at the central estimate, 
consistent with credit propagation across the full ${\sim}300$ to $400$ step diamond prerequisite sequence.

\runin{The exploration tradeoff.}
\wham{}'s wake up success decreases slightly ($95.4\% \to 94.1\%$), with overlapping confidence intervals. In Crafter, the agent must sleep periodically to restore energy, and waking up successfully requires not dying during sleep. The decrease is consistent with a more aggressive exploration policy: an agent that pursues deep chain achievements (mining iron, seeking diamonds) exposes itself to more combat encounters and environmental hazards than one that prioritizes passive survival. Causal affordance may prioritize chain building actions over safe but unproductive behavior, inducing a rational tradeoff between ambition and survival.

Across ten seeds, \wham{} ranges from $64.9\%$ to $70.4\%$ overall and $3.5\%$ to $18.4\%$ on diamond. One possible explanation for the diamond variance is early exploration: seeds that discover iron-related achievements early develop useful $V_\chi$ estimates for the iron to diamond subchain, improving replay, imagination, and bottleneck value learning. Seeds that miss these events early could receive weaker deep chain signal. This possible feedback suggests that success on the deepest achievements depends on a critical mass of early bottleneck value signal, and that targeted exploration could further reduce variance.

\subsection{Bottleneck Vignettes: What Causal Affordance Detects}
\label{sub:bottleneck_vig}

What kinds of states does $I_2^{\mathrm{dist}}$ flag as bottlenecks in practice? Three vignettes from actual training episodes illustrate that causal affordance detects not only crafting milestones but also combat decisions and survival crises, wherever the agent's next action substantially changes its predicted future.

\begin{vignette}[Fight or flight \inlinegraphics{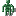}]\label{vig:1}
Causal affordance measures whether the action changes the return \emph{distribution}, not whether a reward is nearby. This distinction is vivid in a zombie encounter (Figure~\ref{fig:story_zombie_engage_disengage}). Three bottlenecks are detected: the agent \emph{engages} the zombie ($t=8$), \emph{disengages} after a brief fight at a wall ($t=20$), and is \emph{forced to reengage} when the zombie catches up ($t=24$), killing it within three steps.
At each bottleneck, the return distributions under ``attack'' and ``flee'' diverge sharply: one path risks death, the other risks prolonged pursuit. Between bottlenecks, the agent is simply running and all movement actions yield similar outcomes, so $I_2^{\mathrm{dist}}$ is low.
The zombie-kill reward arrives only at $t \approx 27$, yet the causally critical decisions occur much earlier. This illustrates that $I_2^{\mathrm{dist}}$ finds decision points that reward proximity misses, and that bottleneck detection is not limited to the crafting chain: it captures combat decisions that contribute to the defeat zombie and defeat skeleton achievements.
\end{vignette}

\begin{vignette}[Interleaved chains \inlinegraphics{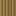}\inlinegraphics{figures/crafter_assets/zombie.png}\,\inlinegraphics{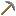}]\label{vig:2}
A 64-step chunk can contain bottlenecks from multiple achievement chains (Figure~\ref{fig:story_2_fights_crafting_stone_pickaxe}). At $t=32$, the agent collects wood near a crafting table while a nearby zombie has been dealing damage (crafting chain bottleneck).
At $t=36$, the agent turns to engage the zombie, fighting from $t=36$ to $t=40$ and losing health (combat chain bottleneck). At $t=40$, the zombie is killed, unlocking the defeat zombie achievement.
Finally, at $t=64$ the agent collects stone, and two steps later ($t=66$) crafts a stone pickaxe, a direct prerequisite for the iron and diamond chain.
The bottleneck detector interleaves combat and crafting decision points within the same chunk, reflecting the fact that in Crafter, survival and progression compete for the same actions. The $V_\chi$ critic must learn value for both types of bottleneck.
\end{vignette}

\begin{vignette}[The iron sword paradox \inlinegraphics{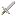}\,\inlinegraphics{figures/crafter_assets/zombie.png}]\label{vig:3}
Sometimes the most important bottleneck has nothing to do with the achievement that triggered it (Figure~\ref{fig:story_craft_sword_3_fights}).
At $t=316$, the agent stands at a crafting table; by $t=317$, it has crafted an iron sword \inlinegraphics{figures/crafter_assets/iron_sword.png} (achievement bottleneck).
But the subsequent bottlenecks reveal a survival crisis: at $t=340$, the agent loses its last energy point \inlinegraphics{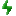} while a zombie stands directly in front of it.
Just after $t=348$, the agent loses a health point \inlinegraphics{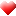} with the zombie still adjacent. By $t=372$, the agent has a single health point remaining and faces immediate death.
$I_2^{\mathrm{dist}}$ is high at each of these moments because the return distributions under ``fight'' and ``flee'' diverge sharply: one leads to survival, the other to episode termination. The paradox: the agent never uses the iron sword it just crafted. The bottleneck detector correctly prioritizes the survival crisis as more decision-critical than the crafting event, because at the survival bottlenecks, the action choice determines whether any future rewards are collected at all.
\end{vignette}

\section{Related Work}
\label{sec:related_work}

\runin{Long-horizon credit assignment.}
Temporal credit assignment is a long standing challenge in reinforcement learning, from eligibility traces and value propagation to modern deep RL analyses of delayed rewards \citep{sutton1991dyna,vanseijen2015deeper,van2021expected,pignatelli2024a}. Recent approaches use counterfactual credit, hindsight information, synthetic returns, return decomposition, transformer memory, self-imitation, or episodic backward updates to improve long-horizon learning \citep{ferret2022thesis,ferret2020secret,ferret2021sail,harutyunyan2019hindsight,arumugam2021information,hung2019optimizing,arjona2019Rudder,goyal2018recall,raposo2021synthetic,pmlr-v139-mesnard21a,mesnard2023quantile,meulemans2023would,venuto2022policy,nota2021posterior,ramesh2024sequence,ni2023transformers,oh2018self,lee2019sample,moon2023discovering}. \wham{} differs by using the learned world model to ask a causal question: whether changing the action at a state changes the downstream return distribution. This separates decision-criticality from temporal proximity. 

\runin{Hierarchy and temporal abstraction.}
Hierarchical RL reduces long horizons through options, subgoals, and temporally extended control \citep{sutton1999between,VICbacon2017option,botvinick2009hierarchically,botvinick2019reinforcement,nachum2019does}. Recent world model agents learn or exploit temporal abstractions in latent dynamics \citep{hafner2022deep,gumbsch2021sparsely,gumbsch2023learning,schiewer2024exploring,hansen2025htdmpc2,zhang2026hierarchical,klissarov2025discovering}. \wham{} is complementary to this line: rather than learning a separate hierarchy of policies or skills, it uses model-internal causal affordance to detect decision-critical bottleneck states and propagate replay-derived value across the resulting event chain. This makes temporal abstraction serve long-horizon credit assignment directly.

\runin{World models.}
World models support planning and policy learning through latent simulation \citep{ha2018world,hafner2019dream,hafner2023mastering,schrittwieser2020mastering,lecun2022path}. Recent Transformer and masked token world models improve predictive accuracy, spatial abstraction, and imagination quality \citep{chen2021transdreamer,chang2022maskgit,zhang2024storm,meo2024masked,robine2023transformer,micheli2022transformers,micheli2024efficient,alonso2024diffusion,burchi2025emerald}. 
\wham{} is largely orthogonal to these architectural advances: rather than only improving what the model predicts, it uses the learned simulator to decide \emph{where} credit should be assigned, prioritizing replay and value propagation at states whose actions change distant return distributions.

\runin{LLM-based agents.} SPRING \citep{wu2023spring} and Voyager \citep{wang2024voyager} use pretrained knowledge, symbolic observations, and test time GPT-4 queries. SPRING extracts game knowledge from the Crafter paper; Voyager combines an automatic curriculum and reusable skills in Minecraft, with optional wiki context. \wham{} learns from pixels, actions, and rewards without an LLM, external game knowledge, or a supplied tech tree. These approaches address different information and compute regimes and could complement \wham{}'s credit assignment mechanisms.

\runin{Causal affordance and action importance.}
Affordance theory asks which actions are meaningful in a state \citep{gibson1977theory,chemero2007gibsonian,khetarpal2020can,graves2022affordance,ferret2022thesis,shi2023skill,pignatelli2024a}. Information-theoretic causal influence measures how much information flows through causal mechanisms \citep{janzing2013quantifying}, while Pearl-style interventions distinguish association, intervention, and counterfactual reasoning \citep{pearl2009causality,bareinboim2022pearl,buesing2018woulda}. \wham{} combines these views: causal affordance is an action--return mutual information computed from model-internal action interventions. It identifies latent states where actions matter, while value or advantage determines which action to reinforce.
Related signals include information theoretic decision states \citep{goyal2019infobot}, empowerment as action--state channel capacity \citep{klyubin2005empowerment}, causal influence detection for exploration and off-policy data efficiency \citep{seitzer2021causal}, and classical bottleneck state discovery for option construction \citep{mcgovern2001automatic,simsek2005identifying}. Prioritized experience replay \citep{schaul2016prioritized} prioritizes by temporal difference error; our priority is instead an action conditioned return information quantity, measured on the return distribution inside the learned model and used not only to reweight replay but as anchors for an event-to-event value chain. Hippocampal replay offers a useful analogy. In rats, sequences of place cell activity can trace a path toward a remembered goal \citep{pfeiffer2013hippocampal} or replay a recent trajectory in reverse \citep{foster2006reverse}. In \wham{}, causal affordance helps select both the states from which the agent imagines possible futures and the bottlenecks through which value propagates backward (Appendix~\ref{sec:hippocampal}).

\section{Discussion}
\label{sec:conclusion}

We introduced \wham{}, a world model agent for long-horizon credit assignment. \wham{} identifies states where actions matter by probing whether alternative actions change the predicted return distribution, then uses those states to guide replay, imagination, and hierarchical value propagation to bridge credit across the temporal gaps where flat imagination fails. Its bottleneck value mechanism propagates replay-derived returns across sparse event chains, with a hierarchical error bound showing natural $\gamma$ attenuation across long inter-bottleneck gaps. On Crafter, \wham{} substantially improves diamond collection, with gains concentrated on the deepest links of the prerequisite DAG.

\runin{Limitations and outlook.}
\wham{} relies on its learned world model, so its affordance estimates depend on latent dynamics accuracy, critic calibration, and state-action coverage; the interventional interpretation is model-internal rather than an environment level causal guarantee. The bottleneck value bound is conditional on a fixed detected chain and local residual assumption, and does not guarantee optimal bottleneck detection, accurate evaluation of $V_\chi$ at predicted bottleneck features, or accurate event feature predictions.  The probes and event predictor add slight overhead through extra one-step transitions and network evaluations.
A natural next step is to scale from Crafter's symbolic survival chains to open-ended embodied domains such as Minecraft, where prerequisite structure, exploration, and delayed credit are richer. \wham{} points toward a broader view of world model learning in which learned simulators are not only used for short-horizon imagination, but also for identifying the causal structure of credit over long horizons.

\begin{ack}
We thank the anonymous reviewers for their constructive feedback. This work received no third-party funding or in-kind support. The authors declare no competing interests.
\end{ack}

{
\small
\bibliography{wham}

@article{arumugam2021information,
  title={An information-theoretic perspective on credit assignment in reinforcement learning},
  author={Arumugam, Dilip and Henderson, Peter and Bacon, Pierre-Luc},
  journal={arXiv preprint arXiv:2103.06224},
  year={2021}
}

@inproceedings{khetarpal2020can,
  title={What can I do here? A theory of affordances in reinforcement learning},
  author={Khetarpal, Khimya and Ahmed, Zafarali and Comanici, Gheorghe and Abel, David and Precup, Doina},
  booktitle={International Conference on Machine Learning},
  pages={5243--5253},
  year={2020},
  organization={PMLR}
}

@article{graves2022affordance,
  title={Affordance as general value function: a computational model},
  author={Graves, Daniel and G{\"u}nther, Johannes and Luo, Jun},
  journal={Adaptive Behavior},
  volume={30},
  number={4},
  pages={307--327},
  year={2022},
  publisher={SAGE Publications Sage UK: London, England}
}

@inproceedings{shi2023skill,
  title={Skill-based Model-based Reinforcement Learning},
  author={Shi, Lucy Xiaoyang and Lim, Joseph J and Lee, Youngwoon},
  booktitle={Conference on Robot Learning},
  pages={2262--2272},
  year={2023},
  organization={PMLR}
}

@article{sutton1999between,
  author={Richard S. Sutton and Doina Precup and Satinder Singh},
  title={Between {MDP}s and Semi-{MDP}s: A Framework for Temporal Abstraction in Reinforcement Learning},
  journal={Artificial Intelligence},
  volume={112},
  number={1--2},
  pages={181--211},
  year={1999},
  doi={10.1016/S0004-3702(99)00052-1}
}

@inproceedings{vanseijen2015deeper,
  title={A deeper look at planning as learning from replay},
  author={van Seijen, Harm and Sutton, Richard S.},
  booktitle={International Conference on Machine Learning},
  pages={2314--2322},
  year={2015},
  organization={PMLR}
}

@incollection{gibson1977theory,
  title={The theory of affordances},
  author={Gibson, James J},
  editor={Shaw, Robert and Bransford, John},
  booktitle={Perceiving, Acting, and Knowing: Toward an Ecological Psychology},
  publisher={Lawrence Erlbaum Associates},
  pages={67--82},
  year={1977}
}

@article{chemero2007gibsonian,
  title={Gibsonian affordances for roboticists},
  author={Chemero, Anthony and Turvey, Michael T},
  journal={Adaptive Behavior},
  volume={15},
  number={4},
  pages={473--480},
  year={2007},
  publisher={Sage Publications Sage UK: London, England}
}

@incollection{bareinboim2022pearl,
  author={Elias Bareinboim and Juan D. Correa and Dominik Ibeling and Thomas Icard},
  title={On {Pearl}'s Hierarchy and the Foundations of Causal Inference},
  booktitle={Probabilistic and Causal Inference: The Works of Judea Pearl},
  publisher={ACM Books},
  year={2022}
}

@book{pearl2009causality,
  author={Judea Pearl},
  title={Causality: Models, Reasoning, and Inference},
  publisher={Cambridge University Press},
  edition={2},
  year={2009}
}

@article{botvinick2009hierarchically,
  author={Matthew M. Botvinick and Yael Niv and Andrew C. Barto},
  title={Hierarchically Organized Behavior and Its Neural Foundations: A Reinforcement-Learning Perspective},
  journal={Cognition},
  year={2009},
  volume={113},
  number={3},
  pages={262--280}
}

@article{botvinick2019reinforcement,
  author={Matthew M. Botvinick and Samuel Ritter and Jane X. Wang and Zeb Kurth{-}Nelson and Charles Blundell and Demis Hassabis},
  title={Reinforcement Learning, Fast and Slow},
  journal={Trends in Cognitive Sciences},
  year={2019},
  volume={23},
  number={5},
  pages={408--422}
}

@inproceedings{burchi2025emerald,
  author={Maxime Burchi and Radu Timofte},
  title={Accurate and Efficient World Modeling with Masked Latent Transformers ({EMERALD})},
  booktitle={International Conference on Machine Learning},
  year={2025},
}

@phdthesis{ferret2022thesis,
  author={Johan Ferret},
  title={On Actions that Matter: Credit Assignment and Interpretability in Reinforcement Learning},
  school={Universit{\'e} de Lille},
  year={2022}
}

@article{pignatelli2024a,
  title={A Survey of Temporal Credit Assignment in Deep Reinforcement Learning},
  author={Eduardo Pignatelli and Johan Ferret and Matthieu Geist and Thomas Mesnard and Hado van Hasselt and Laura Toni},
  journal={Transactions on Machine Learning Research},
  issn={2835-8856},
  year={2024}
}

@article{minsky1961steps,
  title={Steps toward artificial intelligence},
  author={Minsky, Marvin},
  journal={Proceedings of the IRE},
  volume={49},
  number={1},
  pages={8--30},
  year={1961}
}

@inproceedings{ferret2020secret,
  author={Johan Ferret and Rapha{\"e}l Marinier and Matthieu Geist and Olivier Pietquin},
  title={Self-Attentional Credit Assignment for Transfer in Reinforcement Learning},
  booktitle={Proceedings of the Twenty-Ninth International Joint Conference on Artificial Intelligence},
  year={2020},
  pages={2626--2632}
}

@inproceedings{ferret2021sail,
  author={Johan Ferret and Olivier Pietquin and Matthieu Geist},
  title={Self-Imitation Advantage Learning},
  booktitle={Proceedings of the 20th International Conference on Autonomous Agents and MultiAgent Systems},
  year={2021}
}

@inproceedings{harutyunyan2019hindsight,
  author={Anna Harutyunyan and Will Dabney and Thomas Mesnard and Mohammad Gheshlaghi Azar and Bilal Piot and Nicolas Heess and Hado van Hasselt and Greg Wayne and Satinder Singh and Doina Precup and R{\'e}mi Munos},
  title={Hindsight Credit Assignment},
  booktitle={Advances in Neural Information Processing Systems},
  year={2019},
}

@article{raposo2021synthetic,
  title={Synthetic returns for long-term credit assignment},
  author={Raposo, David and Ritter, Sam and Santoro, Adam and Wayne, Greg and Weber, Theophane and Botvinick, Matt and van Hasselt, Hado and Song, Francis},
  journal={arXiv preprint arXiv:2102.12425},
  year={2021}
}

@article{hung2019optimizing,
  title={Optimizing agent behavior over long time scales by transporting value},
  author={Hung, Chia-Chun and Lillicrap, Timothy and Abramson, Josh and Wu, Yan and Mirza, Mehdi and Carnevale, Federico and Ahuja, Arun and Wayne, Greg},
  journal={Nature communications},
  volume={10},
  number={1},
  pages={5223},
  year={2019},
  publisher={Nature Publishing Group}
}

@article{ni2023transformers,
  title={When do transformers shine in {RL}? decoupling memory from credit assignment},
  author={Ni, Tianwei and Ma, Michel and Eysenbach, Benjamin and Bacon, Pierre-Luc},
  journal={Advances in Neural Information Processing Systems},
  volume={36},
  pages={50429--50452},
  year={2023}
}

@inproceedings{buesing2018woulda,
  title={Woulda, Coulda, Shoulda: Counterfactually-Guided Policy Search},
  author={Lars Buesing and Theophane Weber and Yori Zwols and Nicolas Heess and Sebastien Racaniere and Arthur Guez and Jean-Baptiste Lespiau},
  booktitle={International Conference on Learning Representations},
  year={2019}
}

@article{meulemans2023would,
  title={Would {I} have gotten that reward? Long-term credit assignment by counterfactual contribution analysis},
  author={Meulemans, Alexander and Schug, Simon and Kobayashi, Seijin and Wayne, Gregory and others},
  journal={Advances in Neural Information Processing Systems},
  volume={36},
  pages={68685--68735},
  year={2023}
}

@inproceedings{van2021expected,
  title={Expected eligibility traces},
  author={van Hasselt, Hado and Madjiheurem, Sephora and Hessel, Matteo and Silver, David and Barreto, Andr{\'e} and Borsa, Diana},
  booktitle={Proceedings of the AAAI conference on artificial intelligence},
  volume={35},
  number={11},
  pages={9997--10005},
  year={2021}
}

@book{gentner1983mental,
  author={Dedre Gentner and Albert L. Stevens},
  title={Mental Models},
  publisher={Lawrence Erlbaum Associates},
  year={1983}
}

@book{johnsonlaird1983mental,
  author={Philip N. Johnson-Laird},
  title={Mental Models: Towards a Cognitive Science of Language, Inference, and Consciousness},
  publisher={Harvard University Press},
  year={1983}
}

@article{sutton1981adaptive,
  title={An adaptive network that constructs and uses an internal model of its world},
  author={Sutton, Richard S and Barto, Andrew G},
  journal={Cognition and Brain Theory},
  volume={4},
  number={3},
  pages={217--246},
  year={1981}
}

@inproceedings{gumbsch2021sparsely,
  author={Christian Gumbsch and Martin V. Butz and Georg Martius},
  title={Sparsely Changing Latent States for Prediction and Planning in Partially Observable Domains},
  booktitle={Advances in Neural Information Processing Systems},
  year={2021},
}

@inproceedings{gumbsch2023learning,
  author={Christian Gumbsch and Noor Sajid and Georg Martius and Martin V. Butz},
  title={Learning Hierarchical World Models with Adaptive Temporal Abstractions from Discrete Latent Dynamics},
  booktitle={International Conference on Learning Representations},
  year={2024},
}

@article{ha2018world,
  author={David Ha and J{\"u}rgen Schmidhuber},
  title={World Models},
  journal={arXiv preprint arXiv:1803.10122},
  year={2018}
}

@inproceedings{hafner2022deep,
  author={Danijar Hafner and Kuang{-}Huei Lee and Ian Fischer and Pieter Abbeel},
  title={Deep Hierarchical Planning from Pixels},
  booktitle={Advances in Neural Information Processing Systems},
  year={2022},
}

@article{hafner2023mastering,
  title={Mastering diverse control tasks through world models},
  author={Danijar Hafner and Jurgis Pasukonis and Jimmy Ba and Timothy Lillicrap},
  journal={Nature},
  volume={640},
  number={8059},
  pages={647--653},
  year={2025},
  publisher={Nature Publishing Group}
}

@inproceedings{hansen2025htdmpc2,
  author={Nicklas Hansen and Jyothir S. V. and Vlad Sobal and Yann LeCun and Xiaolong Wang and Hao Su},
  title={Hierarchical World Models as Visual Whole-Body Humanoid Controllers},
  booktitle={International Conference on Learning Representations},
  year={2025}
}

@inproceedings{micheli2024efficient,
  title={Efficient World Models with Context-Aware Tokenization},
  author={Micheli, Vincent and Alonso, Eloi and Fleuret, Fran{\c{c}}ois},
  booktitle={International Conference on Machine Learning},
  pages={35623--35638},
  year={2024},
  organization={PMLR}
}

@article{sutton1991dyna,
  title={Dyna, an integrated architecture for learning, planning, and reacting},
  author={Sutton, Richard S},
  journal={ACM SIGART Bulletin},
  volume={2},
  number={4},
  pages={160--163},
  year={1991},
  publisher={ACM New York, NY, USA}
}

@inproceedings{hafner2019dream,
  title={Dream to control: Learning behaviors by latent imagination},
  author={Hafner, Danijar and Lillicrap, Timothy and Ba, Jimmy and Norouzi, Mohammad},
  booktitle={International Conference on Learning Representations},
  year={2020}
}

@inproceedings{hafner2022benchmarking,
  title={Benchmarking the Spectrum of Agent Capabilities},
  author={Hafner, Danijar},
  booktitle={International Conference on Learning Representations},
  year={2022}
}

@inproceedings{hafner2019learning,
  title={Learning latent dynamics for planning from pixels},
  author={Hafner, Danijar and Lillicrap, Timothy and Fischer, Ian and Villegas, Ruben and Ha, David and Lee, Honglak and Davidson, James},
  booktitle={International Conference on Machine Learning},
  pages={2555--2565},
  year={2019},
  organization={PMLR}
}

@article{schrittwieser2020mastering,
  title={Mastering {A}tari, {G}o, chess and {S}hogi by planning with a learned model},
  author={Schrittwieser, Julian and Antonoglou, Ioannis and Hubert, Thomas and Simonyan, Karen and Sifre, Laurent and Schmitt, Simon and Guez, Arthur and Lockhart, Edward and Hassabis, Demis and Graepel, Thore and others},
  journal={Nature},
  volume={588},
  number={7839},
  pages={604--609},
  year={2020},
  publisher={Nature Publishing Group}
}

@inproceedings{hafner2020mastering,
  title={Mastering {A}tari with discrete world models},
  author={Hafner, Danijar and Lillicrap, Timothy and Norouzi, Mohammad and Ba, Jimmy},
  booktitle={International Conference on Learning Representations},
  year={2021}
}

@article{alonso2024diffusion,
  title={Diffusion for world modeling: Visual details matter in {Atari}},
  author={Alonso, Eloi and Jelley, Adam and Micheli, Vincent and Kanervisto, Anssi and Storkey, Amos J and Pearce, Tim and Fleuret, Fran{\c{c}}ois},
  journal={Advances in Neural Information Processing Systems},
  volume={37},
  pages={58757--58791},
  year={2024}
}

@inproceedings{chang2022maskgit,
  title={Mask{GIT}: Masked generative image transformer},
  author={Chang, Huiwen and Zhang, Han and Jiang, Lu and Liu, Ce and Freeman, William T},
  booktitle={Proceedings of the IEEE/CVF Conference on Computer Vision and Pattern Recognition},
  pages={11315--11325},
  year={2022}
}

@inproceedings{yan2023temporally,
  title={Temporally consistent transformers for video generation},
  author={Yan, Wilson and Hafner, Danijar and James, Stephen and Abbeel, Pieter},
  booktitle={International Conference on Machine Learning},
  pages={39062--39098},
  year={2023},
  organization={PMLR}
}

@inproceedings{micheli2022transformers,
  title={Transformers are sample-efficient world models},
  author={Micheli, Vincent and Alonso, Eloi and Fleuret, Fran{\c{c}}ois},
  booktitle={International Conference on Learning Representations},
  year={2023}
}

@article{zhang2024storm,
  title={{STORM}: Efficient stochastic transformer based world models for reinforcement learning},
  author={Zhang, Weipu and Wang, Gang and Sun, Jian and Yuan, Yetian and Huang, Gao},
  journal={Advances in Neural Information Processing Systems},
  volume={36},
  year={2023}
}

@inproceedings{robine2023transformer,
  title={Transformer-based world models are happy with 100k interactions},
  author={Robine, Jan and H{\"o}ftmann, Marc and Uelwer, Tobias and Harmeling, Stefan},
  booktitle={International Conference on Learning Representations},
  year={2023}
}

@inproceedings{chen2021transdreamer,
  title={TransDreamer: Reinforcement Learning with Transformer World Models},
  author={Chen, Chang and Yoon, Jaesik and Wu, Yi-Fu and Ahn, Sungjin},
  booktitle={Deep RL Workshop NeurIPS 2021},
  year={2021}
}

@inproceedings{pasukonis2023evaluating,
  title={Evaluating Long-Term Memory in {3D} Mazes},
  author={Pa{\v{s}}ukonis, Jurgis and Lillicrap, Timothy P and Hafner, Danijar},
  booktitle={International Conference on Learning Representations},
  year={2023}
}

@inproceedings{dai2019transformer,
  title={Transformer-{XL}: Attentive Language Models beyond a Fixed-Length Context},
  author={Dai, Zihang and Yang, Zhilin and Yang, Yiming and Carbonell, Jaime G and Le, Quoc and Salakhutdinov, Ruslan},
  booktitle={Proceedings of the 57th Annual Meeting of the Association for Computational Linguistics},
  pages={2978--2988},
  year={2019}
}

@article{meo2024masked,
  title={Masked Generative Priors Improve World Models Sequence Modelling Capabilities},
  author={Meo, Cristian and Lica, Mircea and Ikram, Zarif and Nakano, Akihiro and Shah, Vedant and Didolkar, Aniket Rajiv and Liu, Dianbo and Goyal, Anirudh and Dauwels, Justin},
  journal={arXiv preprint arXiv:2410.07836},
  year={2024}
}

@article{guss2019minerl,
  title={The {MineRL} 2019 competition on sample efficient reinforcement learning using human priors},
  author={Guss, William H and Codel, Cayden and Hofmann, Katja and Houghton, Brandon and Kuno, Noboru and Milani, Stephanie and Mohanty, Sharada and Liebana, Diego Perez and Salakhutdinov, Ruslan and Topin, Nicholay and others},
  journal={arXiv preprint arXiv:1904.10079},
  year={2019}
}

@misc{lecun2022path,
  author={Yann LeCun},
  title={A path towards autonomous machine intelligence, {V}ersion 0.9.2, 2022-06-27},
  year={2022},
  howpublished={OpenReview preprint}
}

@article{zhang2026hierarchical,
  title={Hierarchical Planning with Latent World Models},
  author={Zhang, Wancong and Terver, Basile and Zholus, Artem and Chitnis, Soham and Sutaria, Harsh and Assran, Mido and Balestriero, Randall and Bar, Amir and Bardes, Adrien and LeCun, Yann and others},
  journal={arXiv preprint arXiv:2604.03208},
  year={2026}
}

@article{schiewer2024exploring,
  title={Exploring the limits of hierarchical world models in reinforcement learning},
  author={Schiewer, Robin and Subramoney, Anand and Wiskott, Laurenz},
  journal={Scientific Reports},
  volume={14},
  number={1},
  pages={26856},
  year={2024},
  publisher={Nature Publishing Group}
}

@article{janzing2013quantifying,
  title={Quantifying causal influences},
  author={Janzing, Dominik and Balduzzi, David and Grosse-Wentrup, Moritz and Sch{\"o}lkopf, Bernhard},
  journal={The Annals of Statistics},
  pages={2324--2358},
  year={2013}
}

@article{wilson1994reactivation,
  author = {Wilson, Matthew A. and McNaughton, Bruce L.},
  title = {Reactivation of Hippocampal Ensemble Memories during Sleep},
  journal = {Science},
  volume = {265},
  number = {5172},
  pages = {676--679},
  year = {1994}
}

@article{foster2006reverse,
  author = {Foster, David J. and Wilson, Matthew A.},
  title = {Reverse Replay of Behavioural Sequences in Hippocampal Place Cells during the Awake State},
  journal = {Nature},
  volume = {440},
  number = {7084},
  pages = {680--683},
  year = {2006}
}

@article{davidson2009hippocampal,
  author = {Davidson, Thomas J. and Kloosterman, Fabian and Wilson, Matthew A.},
  title = {Hippocampal Replay of Extended Experience},
  journal = {Neuron},
  volume = {63},
  number = {4},
  pages = {497--507},
  year = {2009}
}

@article{gupta2010hippocampal,
  author = {Gupta, Anoopum S. and van der Meer, Matthijs A. A. and Touretzky, David S. and Redish, A. David},
  title = {Hippocampal Replay Is Not a Simple Function of Experience},
  journal = {Neuron},
  volume = {65},
  number = {5},
  pages = {695--705},
  year = {2010}
}

@article{pfeiffer2013hippocampal,
  author = {Pfeiffer, Brad E. and Foster, David J.},
  title = {Hippocampal Place-Cell Sequences Depict Future Paths to Remembered Goals},
  journal = {Nature},
  volume = {497},
  number = {7447},
  pages = {74--79},
  year = {2013}
}

@article{olafsdottir2015hippocampal,
  author = {{\'{O}}lafsd{\'{o}}ttir, H. Freyja and Barry, Caswell and Saleem, Aman B. and Hassabis, Demis and Spiers, Hugo J.},
  title = {Hippocampal Place Cells Construct Reward Related Sequences through Unexplored Space},
  journal = {eLife},
  volume = {4},
  pages = {e06063},
  year = {2015}
}

@article{ambrose2016reverse,
  author = {Ambrose, R. Ellen and Pfeiffer, Brad E. and Foster, David J.},
  title = {Reverse Replay of Hippocampal Place Cells Is Uniquely Modulated by Changing Reward},
  journal = {Neuron},
  volume = {91},
  number = {5},
  pages = {1124--1136},
  year = {2016}
}

@article{foster2017replay,
  author = {Foster, David J.},
  title = {Replay Comes of Age},
  journal = {Annual Review of Neuroscience},
  volume = {40},
  pages = {581--602},
  year = {2017}
}

@article{buzsaki2015sharp,
  author = {Buzs{\'{a}}ki, Gy{\"{o}}rgy},
  title = {Hippocampal Sharp Wave-Ripple: A Cognitive Biomarker for Episodic Memory and Planning},
  journal = {Hippocampus},
  volume = {25},
  number = {10},
  pages = {1073--1188},
  year = {2015}
}

@article{mattar2018prioritized,
  author = {Mattar, Marcelo G. and Daw, Nathaniel D.},
  title = {Prioritized Memory Access Explains Planning and Hippocampal Replay},
  journal = {Nature Neuroscience},
  volume = {21},
  number = {11},
  pages = {1609--1617},
  year = {2018}
}

@article{igata2021prioritized,
  author = {Igata, Hideyoshi and Ikegaya, Yuji and Sasaki, Takuya},
  title = {Prioritized Experience Replays on a Hippocampal Predictive Map for Learning},
  journal = {Proceedings of the National Academy of Sciences},
  volume = {118},
  number = {1},
  pages = {e2011266118},
  year = {2021}
}

@article{wittkuhn2021replay,
  author = {Wittkuhn, Lennart and Chien, Samson and Hall-McMaster, Sam and Schuck, Nicolas W.},
  title = {Replay in Minds and Machines},
  journal = {Neuroscience \& Biobehavioral Reviews},
  volume = {129},
  pages = {367--388},
  year = {2021}
}

@article{caze2018hippocampal,
  author = {Caz{\'{e}}, Romain D. and Khamassi, Mehdi and Aubin, Lise and Girard, Beno{\^{i}}t},
  title = {Hippocampal Replays under the Scrutiny of Reinforcement Learning Models},
  journal = {Journal of Neurophysiology},
  volume = {120},
  number = {6},
  pages = {2877--2896},
  year = {2018}
}

@article{deng2022variable,
  author = {Deng, Xinyi and Chen, Shizhe and Sosa, Marielena and Karlsson, Mattias P. and Wei, Xue-Xin and Frank, Loren M.},
  title = {A Variable Clock Underlies Internally Generated Hippocampal Sequences},
  journal = {Journal of Neuroscience},
  volume = {42},
  number = {18},
  pages = {3797--3810},
  year = {2022}
}

@article{nagy2025adaptive,
  title={Adaptive compression as a unifying framework for episodic and semantic memory},
  author={Nagy, David G and Orb{\'a}n, Gerg{\H{o}} and Wu, Charley M},
  journal={Nature Reviews Psychology},
  volume={4},
  number={7},
  pages={484--498},
  year={2025},
  publisher={Nature Publishing Group}
}

@book{okeefe1978hippocampus,
  author = {O'Keefe, John and Nadel, Lynn},
  title = {The Hippocampus as a Cognitive Map},
  publisher = {Clarendon Press},
  address = {Oxford},
  year = {1978}
}

@article{tolman1948cognitive,
  author = {Tolman, Edward C.},
  title = {Cognitive Maps in Rats and Men},
  journal = {Psychological Review},
  volume = {55},
  number = {4},
  pages = {189--208},
  year = {1948}
}

@inproceedings{matthews2024craftax,
    author={Michael Matthews and Michael Beukman and Benjamin Ellis and Mikayel Samvelyan and Matthew Jackson and Samuel Coward and Jakob Foerster},
    title = {Craftax: A Lightning-Fast Benchmark for Open-Ended Reinforcement Learning},
    booktitle = {International Conference on Machine Learning ({ICML})},
    year = {2024}
}

@misc{jiang2025notes,
  title={Notes on tabular methods},
  author={Jiang, Nan},
  year={2025}
}

@book{polyanskiy2025information,
  title={Information theory: From coding to learning},
  author={Polyanskiy, Yury and Wu, Yihong},
  year={2025},
  publisher={Cambridge University Press}
}

@book{peters2017elements,
  title={Elements of causal inference: {F}oundations and learning algorithms},
  author={Peters, Jonas and Janzing, Dominik and Sch{\"o}lkopf, Bernhard},
  year={2017},
  publisher={MIT Press}
}

@article{pearl2019seven,
  title={The seven tools of causal inference, with reflections on machine learning},
  author={Pearl, Judea},
  journal={Communications of the ACM},
  volume={62},
  number={3},
  pages={54--60},
  year={2019}
}

@inproceedings{venuto2022policy,
  title={Policy Gradients Incorporating the Future},
  author={David Venuto and Elaine Lau and Doina Precup and Ofir Nachum},
  booktitle={International Conference on Learning Representations},
  year={2022}
}

@inproceedings{pmlr-v139-mesnard21a,
  title = 	 {Counterfactual Credit Assignment in Model-Free Reinforcement Learning},
  author =       {Mesnard, Thomas and Weber, Theophane and Viola, Fabio and Thakoor, Shantanu and Saade, Alaa and Harutyunyan, Anna and Dabney, Will and Stepleton, Thomas S and Heess, Nicolas and Guez, Arthur and Moulines, Eric and Hutter, Marcus and Buesing, Lars and Munos, Remi},
  booktitle={International Conference on Machine Learning},
  pages={7654--7664},
  year={2021}
}

@inproceedings{mesnard2023quantile,
  title={Quantile credit assignment},
  author={Mesnard, Thomas and Chen, Wenqi and Saade, Alaa and Tang, Yunhao and Rowland, Mark and Weber, Theophane and Lyle, Clare and Gruslys, Audrunas and Valko, Michal and Dabney, Will and others},
  booktitle={International Conference on Machine Learning},
  pages={24517--24531},
  year={2023}
}

@inproceedings{goyal2018recall,
  title={Recall Traces: {B}acktracking Models for Efficient Reinforcement Learning},
  author={Anirudh Goyal and Philemon Brakel and William Fedus and Soumye Singhal and Timothy Lillicrap and Sergey Levine and Hugo Larochelle and Yoshua Bengio},
  booktitle={International Conference on Learning Representations},
  year={2019}
}

@inproceedings{VICbacon2017option,
  title={The option-critic architecture},
  author={Bacon, Pierre-Luc and Harb, Jean and Precup, Doina},
  booktitle={AAAI Conference on Artificial Intelligence},
  volume={31},
  number={1},
  year={2017}
}

@article{nachum2019does,
  title={Why does hierarchy (sometimes) work so well in reinforcement learning?},
  author={Nachum, Ofir and Tang, Haoran and Lu, Xingyu and Gu, Shixiang and Lee, Honglak and Levine, Sergey},
  journal={arXiv preprint arXiv:1909.10618},
  year={2019}
}

@inproceedings{nota2021posterior,
  title={Posterior Value Functions: {H}indsight Baselines for Policy Gradient Methods},
  author={Nota, Chris and Thomas, Philip and Da Silva, Bruno C},
  booktitle={International Conference on Machine Learning},
  pages={8238--8247},
  year={2021}
}

@article{arjona2019Rudder,
  title={{RUDDER}: {R}eturn decomposition for delayed rewards},
  author={Arjona-Medina, Jose A and Gillhofer, Michael and Widrich, Michael and Unterthiner, Thomas and Brandstetter, Johannes and Hochreiter, Sepp},
  journal={Advances in Neural Information Processing Systems},
  volume={32},
  year={2019}
}

@article{ramesh2024sequence,
  title={Sequence Compression Speeds Up Credit Assignment in Reinforcement Learning},
  author={Ramesh, Aditya A and Young, Kenny and Kirsch, Louis and Schmidhuber, J{\"u}rgen},
  journal={arXiv preprint arXiv:2405.03878},
  year={2024}
}

@software{jax2018github,
  author = {James Bradbury and Roy Frostig and Peter Hawkins and Matthew James Johnson and Yash Katariya and Chris Leary and Dougal Maclaurin and George Necula and Adam Paszke and Jake Vander{P}las and Skye Wanderman-{M}ilne and Qiao Zhang},
  title = {{JAX}: composable transformations of {P}ython+{N}um{P}y programs},
  url = {http://github.com/jax-ml/jax},
  version = {0.3.13},
  year = {2018},
}

@article{farebrother2026compositional,
  title={Compositional Planning with Jumpy World Models},
  author={Farebrother, Jesse and Pirotta, Matteo and Tirinzoni, Andrea and Bellemare, Marc G and Lazaric, Alessandro and Touati, Ahmed},
  journal={arXiv preprint arXiv:2602.19634},
  year={2026}
}

@article{klissarov2025discovering,
  title={Discovering temporal structure: An overview of hierarchical reinforcement learning},
  author={Klissarov, Martin and Bagaria, Akhil and Luo, Ziyan and Konidaris, George and Precup, Doina and Machado, Marlos C},
  journal={arXiv preprint arXiv:2506.14045},
  year={2025}
}

@inproceedings{seitzer2021causal,
  title={Causal Influence Detection for Improving Efficiency in Reinforcement Learning},
  author={Seitzer, Maximilian and Sch{\"o}lkopf, Bernhard and Martius, Georg},
  booktitle={Advances in Neural Information Processing Systems},
  volume={34},
  pages={22905--22918},
  year={2021}
}

@inproceedings{goyal2019infobot,
  title={Info{B}ot: {T}ransfer and Exploration via the Information Bottleneck},
  author={Anirudh Goyal and Riashat Islam and Daniel Strouse and Zafarali Ahmed and Hugo Larochelle and Matthew Botvinick and Yoshua Bengio and Sergey Levine},
  booktitle={International Conference on Learning Representations},
  year={2019}
}

@inproceedings{klyubin2005empowerment,
  title={All else being equal be empowered},
  author={Klyubin, Alexander S and Polani, Daniel and Nehaniv, Chrystopher L},
  booktitle={European Conference on Artificial Life},
  pages={744--753},
  year={2005},
  organization={Springer}
}

@inproceedings{mcgovern2001automatic,
  title={Automatic discovery of subgoals in reinforcement learning using diverse density},
  author={McGovern, Amy and Barto, Andrew G},
  booktitle={International Conference on Machine Learning},
  pages={361--368},
  year={2001}
}

@inproceedings{simsek2005identifying,
  title={Identifying useful subgoals in reinforcement learning by local graph partitioning},
  author={{\c{S}}im{\c{s}}ek, {\"O}zg{\"u}r and Wolfe, Alicia P and Barto, Andrew G},
  booktitle={International Conference on Machine Learning},
  pages={816--823},
  year={2005}
}

@inproceedings{schaul2016prioritized,
  title={Prioritized Experience Replay},
  author={Schaul, Tom and Quan, John and Antonoglou, Ioannis and Silver, David},
  booktitle={International Conference on Learning Representations},
  year={2016}
}

@inproceedings{agarwal2021deep,
  title={Deep Reinforcement Learning at the Edge of the Statistical Precipice},
  author={Agarwal, Rishabh and Schwarzer, Max and Castro, Pablo Samuel and Courville, Aaron and Bellemare, Marc G},
  booktitle={Advances in Neural Information Processing Systems},
  volume={34},
  pages={29304--29320},
  year={2021}
}

@inproceedings{oberst2019counterfactual,
  title={Counterfactual Off-Policy Evaluation with {Gumbel-Max} Structural Causal Models},
  author={Oberst, Michael and Sontag, David},
  booktitle={Proceedings of the 36th International Conference on Machine Learning},
  series={Proceedings of Machine Learning Research},
  volume={97},
  pages={4881--4890},
  year={2019},
  publisher={PMLR}
}

@inproceedings{oh2018self,
  title={Self-Imitation Learning},
  author={Oh, Junhyuk and Guo, Yijie and Singh, Satinder and Lee, Honglak},
  booktitle={Proceedings of the 35th International Conference on Machine Learning},
  series={Proceedings of Machine Learning Research},
  volume={80},
  pages={3878--3887},
  year={2018},
  publisher={PMLR}
}

@inproceedings{lee2019sample,
  title={Sample-Efficient Deep Reinforcement Learning via Episodic Backward Update},
  author={Lee, Su Young and Choi, Sungik and Chung, Sae-Young},
  booktitle={Advances in Neural Information Processing Systems},
  volume={32},
  year={2019}
}

@inproceedings{moon2023discovering,
  title={Discovering Hierarchical Achievements in Reinforcement Learning via Contrastive Learning},
  author={Moon, Seungyong and Yeom, Junyoung and Park, Bumsoo and Song, Hyun Oh},
  booktitle={Advances in Neural Information Processing Systems},
  volume={36},
  year={2023}
}

@article{beattie2016deepmind,
  title = {{Deep{M}ind {L}ab}},
  author = {Beattie, Charles and Leibo, Joel Z. and Teplyashin, Denis and Ward, Tom and Wainwright, Marcus and K{\"u}ttler, Heinrich and Lefrancq, Andrew and Green, Simon and Vald{\'e}s, V{\'i}ctor and Sadik, Amir and Schrittwieser, Julian and Anderson, Keith and York, Sarah and Cant, Max and Cain, Adam and Bolton, Adrian and Gaffney, Stephen and King, Helen and Hassabis, Demis and Legg, Shane and Petersen, Stig},
  journal = {arXiv preprint arXiv:1612.03801},
  year = {2016}
}

@inproceedings{wu2023spring,
  title={{SPRING}: Studying Papers and Reasoning to play Games},
  author={Wu, Yue and Min, So Yeon and Prabhumoye, Shrimai and Bisk, Yonatan and Salakhutdinov, Ruslan and Azaria, Amos and Mitchell, Tom M. and Li, Yuanzhi},
  booktitle={Advances in Neural Information Processing Systems},
  volume={36},
  year={2023}
}

@article{wang2024voyager,
  title={{Voyager}: An Open-Ended Embodied Agent with Large Language Models},
  author={Wang, Guanzhi and Xie, Yuqi and Jiang, Yunfan and Mandlekar, Ajay and Xiao, Chaowei and Zhu, Yuke and Fan, Linxi and Anandkumar, Anima},
  journal={Transactions on Machine Learning Research},
  year={2024}
}
\bibliographystyle{plainnat}
}

\appendix

\clearpage
\section{Architecture and Methods}
\label{app:methods}

\subsection{Base Architecture}
\label{app:emerald}

We build on DreamerV3 \citep{hafner2023mastering} and \emerald{} \citep{burchi2025emerald}, which extends the Dreamer family with spatial latent states and masked spatial predictions.

\subsubsection{World Model Components}
\label{app:wm_components}

The world model consists of the following trainable components:
\begin{align}
\begin{aligned}
\text{Encoder:} \quad & z_t \sim q_\phi(z_t \mid o_t) \\
\text{Transformer (TSSM):} \quad & h_t = f_\phi(z_{1:t-1}, a_{1:t-1}) \\
\text{MaskGIT Predictor:} \quad & \hat{z}_t \sim p_\phi(\hat{z}_t \mid h_t, z_t^{\text{mask}}) \\
\text{Decoder:} \quad & \hat{o}_t \sim p_\phi(\hat{o}_t \mid h_t, z_t) \\
\text{Reward Predictor:} \quad & \hat{r}_{t-1} \sim p_\phi(\hat{r}_{t-1} \mid h_t, z_t) \\
\text{Continue Predictor:} \quad & \hat{c}_t \sim p_\phi(\hat{c}_t \mid h_t, z_t)
\end{aligned}
\label{eq:emerald_app}
\end{align}

\runin{Encoder.}
The encoder is a convolutional network with categorical latent outputs. It maps image observations $o_t$ to a spatial grid of discrete tokens $z_t \in \{0, \ldots, C{-}1\}^{H_z \times W_z \times G}$, where $H_z = W_z = 4$ are the spatial dimensions, $G = 32$ is the number of feature groups per spatial cell, and $C = 32$ is the number of categories per group. This yields $N_{\text{tok}} = H_z \cdot W_z \cdot G = 512$ categorical tokens in total. Sampling uses straight-through one-hot with uniform mixing ($\epsilon = 0.01$). The latent admits two views: (i) one-hot $z_t^{\text{oh}} \in \{0,1\}^{H_z \times W_z \times G \times C}$ (flattened to a $(G \cdot C) \times H_z \times W_z$ feature map), used as input to all downstream heads; and (ii) integer indexed $z_t^{(n)} \in \{0, \ldots, C{-}1\}$, used by the MaskGIT predictor's embedding table.

\runin{Transformer State Space Model (TSSM).}
A causal Transformer-XL \citep{dai2019transformer} with relative sinusoidal positional encodings, width $D = 512$, 8 attention heads, $K = 4$ blocks, and feedforward ratio 2. Each timestep attends causally to the $L = 64$ most recent positions via a fixed size KV cache. The per timestep output is $h_t \in \mathbb{R}^{512}$. The complete world model state is $s_t = (z_t, h_t, \mathcal{K}_t)$, where $\mathcal{K}_t$ denotes the per block KV memory and its aligned boundary history for attention masking.

The temporal input at each step is formed by projecting the previous latent grid through a $1{\times}1$ convolution, flattening, and linearly mapping to $D$ dimensions. This is concatenated with the previous action (one-hot encoded) and passed through a mixer MLP to produce the Transformer input. At episode boundaries, the previous action is zeroed and the previous latent is replaced with a learned initial state.

\runin{Truncated backpropagation through time (TBTT).}
Truncation is implemented by carrying over the KV cache (detached) from one training chunk to the next. Gradients flow through all $T$ steps within a chunk but not across chunk boundaries. Episode boundaries within stitched chunks are handled by a reset mask derived from ``first step'' indicators, preventing attention from crossing episodes. Batch slot $i$ must consistently correspond to the same persistent stream across consecutive training steps to preserve KV cache coherence.

\runin{MaskGIT predictor.}
Contains two prediction pathways:
\begin{enumerate}[leftmargin=*]
\item \emph{Dynamics predictor} (unconditional prior): A linear projection at each spatial cell mapping from the TSSM's decoded per cell feature to categorical logits for all $G$ groups with $C$ categories. Used when no iterative refinement is requested (single forward pass). This pathway is also used for all $I_2^{\mathrm{dist}}$ and $I_3^{\mathrm{dist}}$ probes.

\item \emph{MaskGIT spatial Transformer} (inpainting network): $K_{\text{mask}} = 2$ bidirectional attention layers operating over the $H_z \times W_z$ spatial grid. Each group token integer (including the dedicated mask token $\texttt{[M]} = C$) is embedded via a $(C{+}1) \times C$ embedding table, then concatenated across groups and fused with the per cell temporal feature. The spatial Transformer outputs logits of shape $(G, C)$ at each cell. Used during training (random masking) and imagination ($S$ iterative decoding steps).
\end{enumerate}
Masking operates at the granularity of $N_{\text{tok}}$ individual group tokens, while attention operates at the coarser $H_z \times W_z$ spatial level.

\runin{Prediction heads.}
Reward, continue, actor, and critic heads all consume the feature tuple $(z_t^{\text{oh}}, h_t)$. The one-hot latent grid is projected by a $1{\times}1$ convolution, flattened, and linearly mapped to $D$ dimensions; this is concatenated with $h_t$ and processed by a 2 layer MLP. The reward and value heads output a Symlog discrete distribution with 255 bins over $[-20, 20]$ \citep{hafner2023mastering}. The continue head outputs a Bernoulli distribution.

\subsubsection{Training Losses}
\label{app:losses}

The complete world model objective aggregates five terms:
\begin{align}\mathcal{L}(\phi) = \frac{1}{T}\sum_{t=1}^T \left[\mathcal{L}_{\text{mask}}^{(t)} + \mathcal{L}_{\text{dyn}}^{(t)} + \mathcal{L}_{\text{rec}}^{(t)} + \mathcal{L}_{\text{rew}}^{(t)} + \mathcal{L}_{\text{con}}^{(t)} \right] \label{eq:wm_loss}\end{align}

\runin{MaskGIT loss.}
\begin{align}\mathcal{L}_{\text{mask}} = 0.5\max\left(1,\frac{C}{|\mathcal{M}_t|}\sum_{n\in\mathcal{M}_t}D_{\mathrm{KL}}\left(\mathrm{sg}(q_{\phi,n})\|p^{\mathrm{mask}}_{\phi,n}\right)\right),\qquad C=32, \label{eq:mask_loss}\end{align}
A random masking schedule $\tau \sim \text{Uniform}[0,1)$ determines the number of masked tokens via a cosine schedule:
$M(\tau) = \max(1, \lfloor\cos(\frac{\pi}{2}\tau) \cdot N_{\text{tok}}\rfloor)$.
A random permutation selects $M(\tau)$ group tokens to mask; their integer indices are replaced with the dedicated mask token $\texttt{[M]} = C$. The MaskGIT predictor uses both temporal context (via $h_t$) and spatial context (unmasked tokens in $z_t$) to predict masked tokens. Here $\mathcal{M}_t$ is the masked token set, $q_{\phi,n}$ is the encoder posterior for token $n$, and $p^{\mathrm{mask}}_{\phi,n}$ is its MaskGIT prediction. The loss compares these distributions on masked positions only, averages over those positions, multiplies by $C=32$, applies a floor of $1$ nat, and uses weight $0.5$. This trains bidirectional spatial inpainting: the predictor uses unmasked groups (and other spatial sites) and temporal context to infer masked categories. The inpainting network is applied once per frame given the randomly masked latent. Iterative refinement (draft and revise) is used \textit{only} during imagination.

\runin{Dynamics, reconstruction, reward, and continue losses.}
\begin{align}
\mathcal{L}_{\text{dyn}} &= \frac{1}{H_zW_z}\sum_{u=1}^{H_zW_z}\left[\beta_{\text{dyn}}\max\left(1,\sum_{g=1}^{G}D_{\mathrm{KL}}(\mathrm{sg}(q_{\phi,u,g})\|p_{\phi,u,g})\right)\right. \nonumber\\
&\left.\qquad+\beta_{\text{reg}}\max\left(1,\sum_{g=1}^{G}D_{\mathrm{KL}}(q_{\phi,u,g}\|\mathrm{sg}(p_{\phi,u,g}))\right)\right] \label{eq:dyn_loss} \\
\mathcal{L}_{\text{rec}} &= \|\hat{o}_t - o_t\|_2^2
\label{eq:rec_loss} \\
\mathcal{L}_{\text{rew}} &= \text{SymlogCE}(\hat{r}_{t-1}, r_{t-1}),
\qquad
\mathcal{L}_{\text{con}} = \text{BCE}(\hat{c}_t, c_t)
\label{eq:rew_con_loss}
\end{align}
with $\beta_{\text{dyn}} = 0.5$, $\beta_{\text{reg}} = 0.1$. Here $u$ indexes spatial cells and $g$ indexes categorical groups; each group KL sums over its $C$ categories.

The world model forms two distributions over $z_t$: the \textit{prior} (predicted before seeing the observation, based only on $h_t$) and the \textit{posterior} (after encoding the actual observation $o_t$). The dynamics loss $\mathcal{L}_{\text{dyn}}$ pushes these to agree. If the prior is very different from the posterior, the model is \textit{surprised} as reality didn't match its prediction (this forms the basis for our $I_1$ metric). This loss trains the model to make accurate predictions and trains the encoder to produce representations that are predictable from the dynamics.

The reconstruction loss $\mathcal{L}_{\text{rec}}$ ensures the latent representation retains enough information to recreate the original image, preventing the encoder from throwing away useful details.

The reward predictor takes $(h_t, z_t)$ and predicts the reward $r_{t-1}$ received on entering the current state. The Symlog transformation handles the scale of rewards, making the loss well behaved across its range.

The continuation predictor predicts whether the episode continues ($c_t = 1$) or ends ($c_t = 0$) at this step. This is crucial for imagination: during dreaming, the model needs to know when an imagined trajectory should end (the agent would have died). Imagination uses the binary mode of the continuation distribution, with its initial value replaced by the observed continuation flag from replay.

\subsubsection{Actor-Critic}
\label{app:actor_critic}

During imagination, the actor $\pi_\theta$ generates rollouts of $H$ steps from detached stride point states (at intervals of $s$ steps in the training chunk). The $\lambda$-return is:
\begin{align}R_t^\lambda = \hat{r}_t + \gamma\hat{c}_{t+1}\left[ (1{-}\lambda)V_\psi(s_{t+1}) + \lambda R_{t+1}^\lambda\right], \quad R_{H+1}^\lambda = V_\psi(s_{H+1}) \label{eq:lambda_return}\end{align}
Let $v_t$ denote the categorical critic prediction at $s_t$. The critic loss combines the $\lambda$-return target with an EMA target critic $V_{\psi'}$ (decay 0.98):
\begin{align}\mathcal{L}_{\text{critic}} = \frac{1}{H}\sum_{t=1}^H \left[ \text{SymlogCE}(v_t, R_t^\lambda) + \text{SymlogCE}(v_t, V_{\psi'}(s_t))\right] \label{eq:critic_loss}\end{align}
The actor loss uses normalized advantages with entropy regularization:
\begin{align}\mathcal{L}_{\text{actor}} = \frac{1}{H}\sum_{t=1}^H \left[ -\mathrm{sg}(A_t^\lambda)\log\pi_\theta(a_t \mid s_t) - \eta \mathcal{H}(\pi_\theta(\cdot \mid s_t))\right] \label{eq:actor_loss}\end{align}
where $A_t^\lambda = (R_t^\lambda - V_\psi(s_t)) / \max(1, S_R)$ and $S_R = \text{EMA}(\text{Per}(R_t^\lambda, 95) - \text{Per}(R_t^\lambda, 5))$ with momentum $0.99$. Default: $\gamma = 0.997$, $\lambda = 0.95$, $H = 15$. Both the actor and critic losses are multiplied by cumulative discount and continuation weights $w_t = (\prod_{k=1}^{t} \gamma \hat{c}_k) / \gamma$, i.e., the cumulative product of $\gamma \hat{c}_k$ with the leading $\gamma$ divided out so that $w_1 = \hat{c}_1$, downweighting contributions from imagined steps that are unlikely to have survived.

\subsection{Causal Information Metrics}
\label{app:causal_metrics}

We compute three information signals at stride points. These signals are used for causal prioritized replay, imagination start selection, and bottleneck detection. Appendix~\ref{app:theory} gives the model-internal causal interpretation; here we specify the implemented probes.

\subsubsection{Prediction Surprise $I_1$}
\label{app:I1}
The prediction surprise signal measures how much the encoder posterior changes the model's belief relative to the temporal prior:
\begin{align}I_1(t) = D_{\mathrm{KL}}\left(q_\phi(z_t\mid o_t) \| p_\phi(z_t\mid h_t)\right). \label{eq:I1}\end{align}
This is the unweighted KL summed over all $512$ latent tokens, before the floor of $1$ nat and spatial averaging used in the dynamics training loss. It is available from the standard world model training pass and requires no additional forward passes. In the causal hierarchy interpretation, $I_1$ is an observational or associational signal because it compares conditional distributions and does not involve an intervention.

\subsubsection{$I_2^{\mathrm{dist}}$: Distributional causal affordance}
\label{sec:I2_probes}

The implemented probe measures how action choice changes the categorical critic output at a predicted successor. It approximates the ideal dependence between actions and returns of the main text using a finite probe distribution and a modal successor for each action.

\begin{definition}[$I_2^{\mathrm{dist}}$: implemented probe]
\label{def:I2dist_app}
At stride point $t$, let $s_t=(z_t,h_t,\mathcal{K}_t)$ be the detached state and $a_t$ the factual action. Let $K_{\mathrm{eff}}=\min(K_a,|\mathcal{A}|-1)$. Sample $K_{\mathrm{eff}}$ distinct actions uniformly without replacement from $\mathcal{A}\setminus\{a_t\}$. Together with $a_t$, these form $\mathcal{A}^{\mathrm{probe}}_t$ of size $m=K_{\mathrm{eff}}+1$, and $\rho_t$ is uniform on this set. With the default $K_a=16$ and $17$ Crafter actions, all actions are probed and $\rho_{\min}=1/17$. This supplies the support factor for the ideal return distribution bound; it does not remove the approximation between the implemented score and that ideal quantity.

For each probed action $a\in\mathcal{A}^{\mathrm{probe}}_t$:
\begin{enumerate}[leftmargin=*]
\item \textbf{one-step TSSM transition.}
Run a single learned transition from the same detached state: $h^a = f_\phi(\mathcal{K}_t,z_t,a)$, using the cached KV state. Probe generated KV entries are discarded.

\item \textbf{Mode selection.}
For each successor token, select the most probable category and encode it as a one-hot vector. Denote the resulting latent by $\widehat z^a$.
\item \textbf{Critic evaluation.}
Let $\mathbf{p}^a\in\Delta^{N-1}$ denote the distribution over $N$ bins predicted by the critic with parameters $\psi$ at $(\widehat z^a,h^a)$.
\end{enumerate}
The probe marginal categorical distribution is
$$\bar{\mathbf{p}}_t = \frac{1}{m} \sum_{a\in\mathcal{A}^{\mathrm{probe}}_t} \mathbf{p}^a.$$
The implemented distributional causal affordance is
\begin{align}I_2^{\mathrm{dist}}(t) = \frac{1}{m} \sum_{a\in\mathcal{A}^{\mathrm{probe}}_t} D_{\mathrm{KL}}\left(\mathbf{p}^a \| \bar{\mathbf{p}}_t\right). \label{eq:I2dist_app}\end{align}
\end{definition}

Conditional on the state and the sampled probe set, let $A\sim\rho_t$ and let $J$ be a categorical bin index with $\Pr(J=k|A=a,s_t)=p_k^a$. Equation~\eqref{eq:I2dist_app} is exactly $I_{\rho_t}(A;J|s_t)$ for this channel. Identifying it with $I_\rho^M(A;G|S=s_t)$ additionally requires the probed distributions to represent the corresponding model return laws. Modal successor selection, critic approximation, and training on fused targets do not establish that identity. The theoretical return $G$ retains its discounted reward definition in Appendix~\ref{sec:theory_notation}.

The critic is queried at the predicted successor, without adding the predicted immediate reward or transforming the distribution using discount or termination predictions. Under the idealization that these outputs represent the action conditioned continuation return laws, the statistic is the corresponding continuation return mutual information. If the immediate reward is a common deterministic value $c$ for every probed action at the fixed state and $\gamma>0$, the transformation $g\mapsto c+\gamma g$ is shared and invertible, so continuation and full return mutual information agree. That argument does not cover random immediate rewards or action dependent shifts. The policy-weighted construction is recovered when the return law assumptions hold and $\rho_t=\pi$ on the relevant support. The successor critic excludes the reward received on entering that state. For example, under an ideal continuation critic with no other rewards, obtaining a unit reward now rather than one step later changes the full return by only $1-\gamma$, while the two successor values differ by one. Thus the probe can emphasize reward timing even when the full return difference is small. Terminal stride points with no outgoing action receive $I_2^{\mathrm{dist}}=0$.

Mode selection replaces the distribution of successor tokens with its modal configuration. Actions with different successor distributions can therefore give identical probed features and identical critic outputs. This approximation is separate from critic estimation error and from the distinction between the critic's training targets and discounted reward returns.

$I_2^{\mathrm{dist}}$ operates in return space via the distributional critic rather than in latent state space. Visually large changes can affect many latent tokens without making the predicted return distributions under alternative actions more distinguishable. The probe measures these distributional differences, rather than the magnitude of the visual change itself.

\runin{Warmup and computational cost.}
$I_2^{\mathrm{dist}}$ requires an informative distributional critic. During the first $N_{\mathrm{warmup}}=5\times10^5$ environment steps, we set $I_2^{\mathrm{dist}}=I_3^{\mathrm{dist}}=0$ and skip their probes. Priorities are driven by $I_1$, and the bottleneck score is zero.

Each probe requires one TSSM forward step, one dynamics predictor head evaluation, and one critic MLP evaluation. With $m=K_{\mathrm{eff}}+1$ probes per stride point, $T/s$ stride points per batch slot, and $B$ batch slots, the total cost is $m\cdot(T/s)\cdot B$ single step TSSM probe evaluations per training step.

\subsubsection{$I_3^{\mathrm{dist}}$: Distributional state sensitivity}
\label{app:I3dist}
$I_3^{\mathrm{dist}}$ measures whether specific spatial features of the current latent state affect the return distribution predicted by the learned model and critic. It does so by constructing a plausible perturbed latent state using MaskGIT inpainting, advancing both factual and perturbed states by one learned transition under the same action, and comparing the resulting critic distributions.

\begin{definition}[$I_3^{\mathrm{dist}}$: implemented probe]
\label{def:I3dist_app}
At stride point $t$, let $s_t=(z_t,h_t,\mathcal{K}_t)$ be the factual latent state. The implemented probe proceeds as follows:

\begin{enumerate}[leftmargin=*]
\item \textbf{Choose a mask.}
Select a random $p\times p$ spatial patch of the latent grid. The default is $p=2$.

\item \textbf{Construct a masked latent.}
Replace the selected token indices with the mask token $\texttt{[M]}=C$, while retaining all unmasked tokens at their factual values.

\item \textbf{Inpaint with MaskGIT.}
Run the MaskGIT spatial predictor conditioned on $h_t$ and the unmasked factual tokens to sample replacement tokens. This yields a perturbed stochastic latent $\widetilde z_t$. The perturbed state is $\widetilde s_t=(\widetilde z_t,h_t,\mathcal{K}_t)$.

\item \textbf{Advance factual and perturbed states.}
Using the same factual action $a_t$ and the same cache $\mathcal{K}_t$, run one learned transition from both $s_t$ and $\widetilde s_t$. Use the tokenwise modes as in Appendix~\ref{sec:I2_probes}. Pair each resulting latent with its corresponding deterministic hidden state to obtain $\widehat s^{\mathrm{fact}}$ and $\widehat s^{\mathrm{pert}}$, respectively.

\item \textbf{Evaluate critic distributions.}
Let $\mathbf{p}^{\mathrm{fact}},\mathbf{p}^{\mathrm{pert}}\in\Delta^{N-1}$ denote the distributions predicted by the same critic at $\widehat s^{\mathrm{fact}}$ and $\widehat s^{\mathrm{pert}}$, respectively.

\item \textbf{Measure distributional change.}
For a single inpainted sample,
\begin{align}I_3^{\mathrm{dist}}(t) = D_{\mathrm{KL}}\left(\mathbf{p}^{\mathrm{fact}} \| \mathbf{p}^{\mathrm{pert}}\right). \label{eq:I3dist_app}\end{align}
For $K_s$ inpainted samples, each with an independently selected patch, we average:
\begin{align}I_3^{\mathrm{dist}}(t) = \frac{1}{K_s}\sum_{k=1}^{K_s}D_{\mathrm{KL}}\left(\mathbf{p}^{\mathrm{fact}} \| \mathbf{p}^{\mathrm{pert},(k)}\right).\end{align}
\end{enumerate}
\end{definition}
$I_3^{\mathrm{dist}}(t)$ compares critic predicted return distributions after deterministic mode transitions, using them as a computationally efficient proxy for the full stochastic query.

\runin{Causal interpretation.} The probe is Level~3 inspired because the perturbed state retains part of the factual latent evidence and resamples only the masked part. The formal connection to Pearl's Level~3 counterfactual framework is developed in Appendix~\ref{app:theory}, where we show it implements a partial abduction query in the learned latent SCM.

\runin{Cache consistency and computational cost.}
The inpainting step reads $h_t$ but does not modify the temporal cache $\mathcal{K}_t$. Both factual and perturbed one-step transitions use the same input cache, and all probe generated KV entries are discarded. The probes are therefore cache consistent.

For a single inpainted sample at a stride point, the cost is one MaskGIT inpainting pass, two TSSM one-step transitions, and two critic evaluations. With $K_s$ inpainted samples, the cost is $K_s$ inpainting passes and $1+K_s$ one-step TSSM transitions. After warmup, $I_3^{\mathrm{dist}}$ is recomputed every $256$ environment steps at a randomly selected half of the current batch's stride points. Other valid stride points reuse cached raw $I_3^{\mathrm{dist}}$ values, or zero if no value has been stored. Its normalization EMA is updated only from fresh probes.

\subsection{Causal Prioritized Replay}
\label{app:cpr}

The three information signals combine into a per stride point priority:
\begin{align}p(t) = \max\left(\alpha_1 \bar{I}_1(t) + \alpha_2 \bar{I}_2^{\text{dist}}(t) + \alpha_3 \bar{I}_3^{\text{dist}}(t),\ \epsilon\right) \label{eq:priority_app}\end{align}
where $\bar{I}_k(t) = I_k(t) / \max(\text{EMA}_k, \epsilon_{\text{ema}})$ normalizes each metric by its running mean with EMA momentum $\beta_{\text{ema}}$. We use $\epsilon_{\mathrm{ema}}=\epsilon$. Table~\ref{tab:hyperparams_app} gives the normalization and priority settings. The exponent $\zeta$ is applied once, at episode selection: episodes are drawn with probability proportional to $P(\mathrm{ep})^\zeta$. It is not applied to the per stride priorities.

\runin{Episode level priority.}
For each episode in the replay buffer: $P(\text{ep}) = \text{TopQ}_q(\{p(t) : t \in \text{ep}\})$, the mean of the top $q\%$ of stride point priorities (default $q = 20\%$). This is more robust than a simple mean, which would dilute sparse important events in long episodes.

\runin{Persistent episode streams.}
The replay buffer maintains $B$ persistent streams, each assigned to an episode. When a stream's episode is exhausted, a new episode is sampled with probability proportional to $P(\text{ep})^\zeta$. Within each stream, the model processes consecutive $T$ step chunks, carrying over the KV cache between chunks for TBTT. Episode boundaries within stitched chunks are marked by ``first step'' indicators and handled by the attention reset mask.

\runin{Priority lifecycle.}
Priorities $p(t)$ are updated whenever a stride point is processed during training. To reduce oscillation, we exponentially smooth each update using the weights in Table~\ref{tab:hyperparams_app} for the new and previous priorities, respectively. Unprocessed episodes use the current $\mathrm{EMA}(P)$ as their priority, updated from processed episode priorities. Cached priorities and probe values are removed when episodes leave replay; bottleneck tables and cluster records are cleaned up periodically.

\runin{Return gated priority boost.}
As an optional variant, when the return boost is enabled and a freshly collected episode enters the buffer, its total undiscounted return $G_{\text{ep}} = \sum_t r_t$ is compared to running return statistics $\mu_G, \sigma_G$ (EMA, momentum 0.99). If $G_{\text{ep}} > \mu_G + 1.5\sigma_G$, the episode receives maximum priority $P(\text{ep}) = \max_{\text{ep}' \in \mathcal{D}} P(\text{ep}')$. This is intended to accelerate learning from rare high return episodes (e.g., the first episode that achieves iron pickaxe), encouraging the critic to develop value structure at rare achievement states before the signal decays. This optional rule is not used in the headline configuration.

\runin{Priority biased imagination starts.}
DreamerV3 starts imagination from positions spaced $s$ steps apart in the training chunk (stride points). We bias the selection toward high priority states using a mixture of priority proportional and uniform sampling:
$$\Pr(\text{start from } s_t) = \kappa_{\text{frac}} \cdot \frac{p(t)^\kappa}{\sum_{t'} p(t')^\kappa} + (1 - \kappa_{\text{frac}}) \cdot \frac{1}{B \cdot T/s}.$$
Each draw uses the uniform component with probability $1-\kappa_{\mathrm{frac}}$. In our experiments, $\kappa(u)=\kappa_{\max}\min(u/(3\times10^6),1)$, where $u$ counts environment steps. Sampling is with replacement across the current batch. This preserves broad coverage while focusing more actor-critic updates on states where the information signals indicate that actions matter.

\subsection{Bottleneck Detection}
\label{app:bottleneck}
\runin{Raw bottleneck score.}
The raw bottleneck score combines the absolute magnitude of $I_2^{\mathrm{dist}}$ with a local contrast signal. Let $\mathcal{W}_t$ denote the set of available stride points in the same episode within $\Delta$ stride units of $t$:
$$\mathcal{W}_t\doteq\{t'\text{ a stride point}:|t'-t|\leq s\Delta,\ t'\text{ belongs to the same episode as }t\}.$$
The local average is
$$\operatorname{LocalAvg}_{\Delta}(I_2^{\mathrm{dist}})(t) \doteq \frac{1}{|\mathcal{W}_t|} \sum_{t'\in\mathcal{W}_t} I_2^{\mathrm{dist}}(t').$$
The raw bottleneck score is
$$B(t) \doteq I_2^{\mathrm{dist}}(t) \cdot \max \left(0, I_2^{\mathrm{dist}}(t) - \operatorname{LocalAvg}_{\Delta}(I_2^{\mathrm{dist}})(t)\right).$$
We use $\Delta=10$ stride units, corresponding to $40$ environment steps at stride $s=4$. The local average uses available neighbors from the same episode, including preceding chunk context, and is truncated at the current chunk and episode boundaries.

\runin{Boundary modulated bottleneck score.}
When the learned boundary head is active, the raw bottleneck score is modulated by the binary boundary prediction $\delta_t$:
$$B_{\mathrm{dual}}(t) \doteq B(t)(\omega_1+\omega_2\delta_t), \qquad \omega_1=0.3,\quad \omega_2=0.7.$$
The boundary head cannot create a nonzero bottleneck score when $B(t)=0$; it can only preserve or attenuate the raw affordance based score.

Let $S_B(t)$ denote the score used for thresholding:
$$
S_B(t)\doteq
\begin{cases} B(t), & \text{before the boundary head is active},\\
B_{\mathrm{dual}}(t), & \text{after the boundary head is active}.
\end{cases}
$$
The running statistics $\mu_B$ and $\sigma_B$ are EMA maintained statistics of $S_B(t)$ over stride points, with momentum $0.99$. Thresholding uses the previous running statistics and a standard deviation floor of $10^{-3}$; the statistics are then updated from the current batch. A stride state $s_t$ is detected as a bottleneck if $S_B(t)>\mu_B+\sigma_B$.

\runin{Bottleneck clustering.}
Detected bottleneck states are grouped into types via online $k$-means on the $D$ dimensional vectors $h_t$, with $N_{\mathrm{clust}}=32$ clusters. Centroids are initialized by $k$-means on the first $1024$ detected bottleneck vectors. For each new bottleneck vector $h_t$, the nearest centroid $\mu_j$ is updated by $\mu_j \leftarrow (1-\alpha_{\mathrm{clust}})\mu_j + \alpha_{\mathrm{clust}}h_t$, with default $\alpha_{\mathrm{clust}}=0.01$. Each cluster maintains a set of unique episode IDs from contributing bottleneck states. A cluster is considered valid only if it contains states from at least $3$ distinct episodes. At least one valid cluster is required to enable $V_\chi$ training. This is a global activation gate: individual training samples are not restricted to valid clusters. Clusters do not gate event based fusion in the reported configuration.

\subsection{Bottleneck Value Critic $V_\chi$}
\label{app:vchi}

\runin{Architecture and scalar value.}
The bottleneck critic has the same architecture as the baseline critic, with independent parameters $\chi$: its spatial projection $g_\chi$ is followed by an MLP and a categorical head with $255$ Symlog bins. Let $\mathbf p_\chi(s)$ denote this categorical output. We use $\mathrm{MLP}_\chi$ to denote the computation after the projection, including the scalar readout of the categorical distribution, so $V_\chi(s)=\mathrm{MLP}_\chi(g_\chi(z^{\mathrm{oh}}),h)$. The projection is not shared with other networks. Value targets and bounds use the scalar $V_\chi$; categorical training losses use $\mathbf p_\chi$.

\runin{Training target.}
For consecutive bottleneck entries $(s_i,s_{i+1})$ in the per-episode table, with $\Delta_i=t_{i+1}-t_i$, the bottleneck target is
$$G_i^{\mathrm{BN}}=\sum_{\delta=0}^{\Delta_i-1} \gamma^\delta r_{t_i+\delta}+\gamma^{\Delta_i}\operatorname{sg}\left(V_\chi(s_{i+1})\right).$$
The rewards $r_{t_i+\delta}$ are read from the replay buffer and are \textit{not} model predicted. For the final bottleneck in an episode, the target is the Monte Carlo return to the episode end, with no bootstrap term.

The bottleneck critic loss is
$$\mathcal{L}_\chi=\frac{1}{|\mathcal{B}_{\mathrm{BN}}|}\sum_{(s,G)\in\mathcal{B}_{\mathrm{BN}}}\operatorname{SymlogCE}\big(\mathbf p_\chi(s),\mathrm{sg}(G)\big).$$

\runin{Bottleneck tables.}
For each episode in the replay buffer, an ordered list of detected bottlenecks is maintained:
$$\mathcal{T}(\mathrm{ep})=[(t_i,z_{t_i},h_{t_i})]_{i=1}^{n}.$$
Each entry stores the timestep and detached latent features. Scheduled updates insert or refresh detected bottlenecks; other existing entries retain their stored features. Tables of evicted episodes are removed periodically. The update schedule is given in Appendix~\ref{app:training_loop}. Replay buffer eviction manages the tables, with no additional cap on entries per episode.

\runin{Training minibatch construction.}
In the reported configuration, each critic minibatch contains up to $32$ samples. Consecutive pairs whose two entries were refreshed in the current table update are taken first. Remaining slots are filled by drawing eligible episodes proportional to $P(\mathrm{ep})^\zeta$ and selecting an entry uniformly from each drawn episode. An entry supplies a successor bootstrap if a later entry exists, or a Monte Carlo target to the episode end otherwise. Thus final entries and episodes with a single bottleneck are included. The loss averages over valid samples; an empty eligible batch skips the update.
Training of $V_\chi$ starts once the bottleneck tables contain at least $128$ total entries, clustering is initialized, and at least one cluster contains entries from three distinct episodes. Eligible updates follow the interval in Table~\ref{tab:hyperparams_app}. The predictor and fusion activation rules are specified in Appendix~\ref{sec:event_transition_model}.

Theorem~\ref{thm:hierarchical} concerns $V_\chi$ at the detected bottleneck occurrences of a fixed replay chain. Once the event predictor is active, imagination queries the critic at predicted features of the next bottleneck (Appendix~\ref{sec:event_transition_model}). Prediction errors and queries away from the fixed chain are outside that bound.

\subsection{Event Boundaries and Prediction Targets}
\label{app:event_aware}

The boundary head modulates bottleneck detection (Appendix~\ref{app:bottleneck}). The resulting tables define the events and prediction targets used by the event predictor (Appendix~\ref{sec:event_transition_model}).

\runin{Boundary head.}
The boundary head has the same architecture as the continue predictor, with independent parameters, and produces $b_t\in(0,1)$ from the detached features $(z_t^{\mathrm{oh}},h_t)$ through its own spatial projection. Its binary output is $\delta_t=\mathbf{1}[b_t>\tau_b]$ with $\tau_b=0.5$.
Let $\mathcal{S}_{\mathrm{stride}}$ denote the set of stride points in the training chunk. At each stride point, define the pseudo labels $y_t^{(2)}=\mathbf{1}[I_2^{\mathrm{dist}}(t)>\mu_{I_2}+k\sigma_{I_2}]$ and $y_t^{(1)}=\mathbf{1}[I_1(t)>\mu_{I_1}+k\sigma_{I_1}]$, with $k=1.0$. Let $w_2(u)$ denote the coefficient of the affordance label at training progress $u$. The boundary loss is
$$\mathcal{L}_b=\frac{1}{|\mathcal{S}_{\mathrm{stride}}|}\sum_{t\in\mathcal{S}_{\mathrm{stride}}}\left[w_2(u)\operatorname{BCE}(b_t,y_t^{(2)})+\lambda_b\operatorname{BCE}(b_t,y_t^{(1)})\right],\qquad\lambda_b=0.3.$$
The schedule uses the environment step clock $u$ and is $w_2(u)=\min(1,\max(0,(u-5\times10^5)/(2\times10^5)))$. It is zero during probe warmup, then increases linearly to $1$ over $2\times10^5$ environment steps. The boundary head and event predictor are updated every $256$ environment steps.

\runin{Next event and targets.}
For a stride point $t$ in episode $\mathrm{ep}$, let $\tau$ be the first timestep greater than $t$ in $\mathcal{T}(\mathrm{ep})$. If no such entry exists, set $\tau=T+1$, where $T$ is the final reward index under the convention of Appendix~\ref{sec:hierarchical}. Thus, the terminal endpoint lies immediately after the last reward included in the target. Define
\begin{align}
\Delta\tau_{\mathrm{target}}&=(\tau-t)/1000,\label{eq:target_delta_tau}\\
r_{\mathrm{accum}}&=\sum_{\delta=0}^{\tau-t-1}\gamma^\delta r_{t+\delta},\label{eq:target_raccum}\\
h_\tau^{\mathrm{target}}&=\mathrm{sg}(h_\tau),\label{eq:target_h}\\
\tilde z_\tau^{\mathrm{target}}&=\mathrm{sg}\big(g_\chi(z_\tau^{\mathrm{oh}})\big).\label{eq:target_z}
\end{align}
The scalar targets use rewards from replay. Feature targets use the stored successor features and the current detached projection $g_\chi$. When no later table entry exists, the reward target includes the remaining episode return and the feature losses are masked. Episodes no longer available in replay are excluded from predictor training.
\subsection{Event Feature Prediction for Bottleneck Bootstrapping}
\label{sec:event_transition_model}

The bottleneck critic $V_\chi$ is trained at detected bottlenecks (Appendix~\ref{app:vchi}). To use this information at an arbitrary imagined state, the event predictor $W_\xi$ predicts the time and discounted reward to the next event and, when that event is a bottleneck, its features in the input space of $V_\chi$.

\runin{Architecture.}
The predictor reads detached world model outputs through its own spatial projection $p_\xi$, giving $x_t=(p_\xi(\mathrm{sg}(z_t^{\mathrm{oh}})),\mathrm{sg}(h_t))\in\mathbb{R}^{2D}$. The projection $p_\xi$ is trained by $\mathcal{L}_W$; the stop-gradient prevents this loss from updating the world model. A shared trunk ($2D\to D_W$, LayerNorm, SiLU, with $D_W=512$) takes $x_t$ as input and feeds four heads:
\begin{enumerate}[leftmargin=*]
\item the normalized event duration $\widehat{\Delta\tau}_{\mathrm{norm}}(s_t)\in\mathbb{R}$;
\item the accumulated discounted reward $\hat r^\gamma_{t:\tau}(s_t)\in\mathbb{R}$;
\item the deterministic feature $\hat h_\tau(s_t)\in\mathbb{R}^{D}$ of the next bottleneck;
\item its projected stochastic feature $\hat{\tilde z}_\tau(s_t)\in\mathbb{R}^{D}$, expressed in the output space of the bottleneck critic's projection $g_\chi$.
\end{enumerate}
Although $p_\xi$ and $g_\chi$ have the same output dimension, their parameters and feature spaces differ. The fourth head is trained against $g_\chi(z_\tau^{\mathrm{oh}})$, not against $p_\xi(z_\tau^{\mathrm{oh}})$.

\runin{Training.}
The predictor uses stride points from the current chunk and the targets in Eqs.~\eqref{eq:target_delta_tau} to~\eqref{eq:target_z}. Its loss is
\begin{align}
\mathcal{L}_W &= \mathrm{MSE}(\widehat{\Delta\tau}_{\mathrm{norm}},\Delta\tau_{\mathrm{target}})+\mathrm{MSE}(\hat r^\gamma_{t:\tau},r_{\mathrm{accum}}) \nonumber\\
&\quad+\beta_h\mathrm{MSE}(\hat h_\tau,h_\tau^{\mathrm{target}})+\beta_z\mathrm{MSE}(\hat{\tilde z}_\tau,\tilde z_\tau^{\mathrm{target}}). \label{eq:loss_W}
\end{align}
Feature losses are averaged over their $D$ coordinates and examples with valid feature targets; they contribute zero when no such targets are available. Scalar losses use examples whose episodes remain in replay. We use $\beta_h=\beta_z=1$. All targets are detached. The projection $g_\chi$ is updated only through $\mathcal{L}_\chi$ and supplies detached targets to $W_\xi$.

\runin{Value estimation during imagination.}
At every imagined step after activation, set $\widehat{\Delta\tau}=1000\max(0,\widehat{\Delta\tau}_{\mathrm{norm}})$ and $\hat s_\tau=(\hat{\tilde z}_\tau,\hat h_\tau)$. The predicted stochastic feature already lies after $g_\chi$, so the bootstrap bypasses that projection and uses the scalar readout defined in Appendix~\ref{app:vchi}:
\begin{align}V^{\mathrm{long}}(s_t)=\hat r^\gamma_{t:\tau}+\gamma^{\widehat{\Delta\tau}}\mathrm{sg}\big(\mathrm{MLP}_\chi(\hat{\tilde z}_\tau,\hat h_\tau)\big).\label{eq:vlong_predicted}\end{align}
This implements Eq.~\eqref{eq:vlong}, where $V_\chi(\hat s_\tau)$ abbreviates this scalar readout on predicted features. There is no upper duration clip and no explicit suppression of the bootstrap based on whether a later bottleneck precedes termination. The continuation predictions affect the imagined $\lambda$-returns and cumulative loss weights, but do not multiply the bootstrap term in $V^{\mathrm{long}}$.
The fused target is $V^{\mathrm{fused}}(s_t)=\nu R_t^\lambda+(1-\nu)V^{\mathrm{long}}(s_t)$ with $\nu=0.9$, as in Eq.~\eqref{eq:vfused}. The actor uses $A_t=(V^{\mathrm{fused}}(s_t)-V_\psi(s_t))/\max(1,S_R)$ in Eq.~\eqref{eq:actor_loss}. In Eq.~\eqref{eq:critic_loss}, $V^{\mathrm{fused}}$ replaces the first target $R_t^\lambda$; the EMA critic regularization target is retained. Targets are detached during actor and critic updates, and the auxiliary networks are trained by their own losses. The return normalization scale $S_R$ is computed from $V^{\mathrm{fused}}$ after activation and from $R^\lambda$ before activation.

\runin{Activation.}
The boundary head and the two scalar predictor heads train from the first scheduled temporal update. The two feature heads become eligible when the tables contain at least $128$ entries, and only rows with a subsequent table entry supply feature targets. Before that threshold, $\mathcal{L}_W$ contains its scalar terms only; an empty episode table gives the episode endpoint as the next event. Boundary modulation and event based fusion also become eligible at $128$ entries. Before fusion is active, the actor and critic use $R_t^\lambda$. The reported configuration sets the additional fusion warmup to zero and does not gate fusion by cluster validity. Consequently, fusion and feature training can start before $V_\chi$ training, which additionally requires initialized clustering and at least one valid cluster (Appendix~\ref{app:vchi}). These gates use the currently available table count. Before its first update in a run from initialization, the zero initialized output layer gives a uniform categorical distribution and $V_\chi=0$, so $V^{\mathrm{long}}$ initially reduces to the predicted accumulated reward.

\runin{Computational cost.}
After activation, each imagined step adds a predictor evaluation and evaluates the bottleneck critic on the predicted features. The two feature heads contain $2D_WD=524{,}288$ weights at $D_W=D=512$, or $525{,}312$ parameters if both heads include biases. Training uses at most $B(T/s)=256$ candidate stride points with the default batch, chunk length, and stride; the number with valid feature targets can be smaller. Table~\ref{tab:model_size} reports the component counts.

\begin{remark}[Semantics and scope of $V^{\mathrm{long}}$]
\label{rem:vlong_semantics}
\textbf{(i) Bottleneck backup.} Consider a nonfinal bottleneck occurrence $s_i$ in a fixed replay chain (Appendix~\ref{sec:hierarchical}). If the predicted duration, accumulated reward, and both feature vectors are exact for its successor $s_{i+1}$, then $V^{\mathrm{long}}(s_i)=(T^{\mathrm{BN}}V_\chi)(s_i)$. Assumption~\ref{ass:local_bottleneck_residual} therefore gives $|V^{\mathrm{long}}(s_i)-V_\chi(s_i)|\leq\epsilon_\chi$. The same recursion gives
\begin{align*}
|V^{\mathrm{long}}(s_i)-V^{\mathrm{BN},*}(s_i)| &= \gamma^{\Delta_i}|V_\chi(s_{i+1})-V^{\mathrm{BN},*}(s_{i+1})|\\
&\leq\epsilon_\chi\sum_{j=1}^{n-i}\gamma^{\sum_{k=i}^{i+j-1}\Delta_k}.
\end{align*}
These statements do not cover prediction errors or queries away from that chain.

\textbf{(ii) Policy learning.} Holding the state and normalization fixed, $V^{\mathrm{long}}(s_t)$ is independent of the sampled action and contributes zero expected score function gradient at that step. Its learned information affects the actor through $V_\psi$, which is trained on fused targets and bootstraps subsequent $\lambda$-returns. Theorem~\ref{thm:finite_horizon_credit_error} quantifies the sensitivity of an $H$-step credit estimate to bootstrap error; it does not establish that fusion necessarily reduces this error. The critic also supplies the distributions used by the affordance probes.

\textbf{(iii) Prediction approximations.} The feature heads predict points in the critic's input space. Under squared loss, an ideal regression fit estimates conditional means of those features given the predictor input, among examples with an available subsequent table entry. Passing mean features through a nonlinear critic need not equal the mean successor value. For $0<\gamma<1$, $\gamma^{\mathbb{E}[\Delta\tau]}\leq\mathbb{E}[\gamma^{\Delta\tau}]$, but this inequality gives no general direction for the error of the full bootstrap because duration and value can be dependent. An overestimate of $50$ steps multiplies its discount by $\gamma^{50}\approx0.861$ at $\gamma=0.997$; an underestimate of $50$ steps gives the reciprocal factor. When no later bottleneck exists, the scalar reward target already includes the remaining episode return and no feature target is supplied. Retaining a bootstrap in that case is an extrapolation of the feature heads and need not vanish at termination.
\end{remark}

\begin{remark}[Relation to THICK]
\label{rem:thick_relation}
The fused value formulation $V^{\mathrm{fused}}=\nu R_t^\lambda+(1-\nu)V^{\mathrm{long}}$ with $\nu=0.9$ and the concept of a dedicated long-horizon critic are inspired by THICK \citep{gumbsch2023learning}, which learns a two-level world model with a high level predictor that forecasts the state, time, and reward at the next context change. \wham{} differs from THICK in three respects.

\begin{enumerate}[nosep,leftmargin=*]
\item \emph{Event detection criterion.} THICK defines events through changes in a latent context maintained by GateL0RD, whose learned update gate is regularized for sparsity \citep{gumbsch2021sparsely}. \wham{} instead selects events using causal affordance with boundary modulation. Its action probe $I_2^{\mathrm{dist}}$ compares the critic distributions at model predicted successors of alternative actions. Coupling detection to the distributional value function makes it sensitive to predicted downstream consequences even when immediate rewards are absent. A change in visual configuration alone need not yield high affordance: the relevant distinction is whether available actions lead to different predicted returns. This ties temporal abstraction to the consequences of decisions in the task.
\item \emph{Replay-derived rewards between bottlenecks.} THICK predicts accumulated rewards between events through its high level model. \wham{} trains $V_\chi$ using discounted rewards read directly from replay between detected bottlenecks. This construction underlies the hierarchical error bound (Theorem~\ref{thm:hierarchical}), which controls error along a fixed replay chain through local Bellman residuals without a reward prediction term. The event predictor $W_\xi$ separately predicts accumulated reward, duration, and successor features for value queries at imagined states.
\item \emph{Downstream mechanisms.} The information signals in \wham{} also determine episode replay priorities and imagination starts. These mechanisms use continuous priority scores, while discrete bottleneck detections define the event chain used to train $V_\chi$. This couples temporal value propagation to the allocation of replay and imagined updates.
\end{enumerate}
The predictor supports value estimation within the task, rather than planning through compositions of pretrained policies as in jumpy world models \citep{farebrother2026compositional}.
\end{remark}

\subsection{Training Loop Integration}
\label{app:training_loop}

One complete learner iteration uses the following order. Update schedules are measured in environment steps; configuration values are listed in Tables~\ref{tab:hyperparams_app} and~\ref{tab:model_hyperparams}.

\runin{Phase 1: Episode selection and chunk loading.}
For each of the $B$ persistent streams: if the current episode is exhausted, sample a new episode with probability $\propto P(\text{ep})^\zeta$. Load the next $T$ step chunk from the stream. Handle episode stitching and boundary flags.

\runin{Phase 2: World model training and causal probes.}
Encode observations and run the TSSM with the carried KV cache. Within this forward pass, compute the world model losses and $I_1$, detach stride states, and compute $I_2^{\mathrm{dist}}$ after warmup. Recompute $I_3^{\mathrm{dist}}$ on its scheduled subset of stride points and reuse cached values elsewhere. Compute bottleneck scores and flags, and select imagination starts using the priority mixture. Update the world model parameters after these computations, retaining detached features and caches.

\runin{Phase 3: Imagination and actor-critic training.}
Run $H$ imagined steps with $S$ MaskGIT decoding steps per frame. Compute $\lambda$-returns and, when enabled by the activation schedule, query $W_\xi$ to form $V^{\mathrm{long}}$ and $V^{\mathrm{fused}}$. Train the actor using normalized advantages and the critic using detached fused targets, with $R_t^\lambda$ as the fallback before fusion. Retain the EMA critic regularization target and update the EMA critic after the actor and critic updates.

\runin{Phase 4: Data collection and priority updates.}
Collect new transitions with the updated policy. Completed episodes enter replay with the current priority EMA as their initial fallback, optionally applying the return gated boost described in Appendix~\ref{app:cpr}. Write the current batch's causal priorities and fresh $I_3^{\mathrm{dist}}$ values back to replay.

\runin{Phase 5: Bottleneck tables and activation.}
Update the bottleneck tables from the current batch on the auxiliary update schedules. Insert or refresh flagged entries and retain other existing entries. Update cluster centroids and activation flags, and periodically remove records for evicted episodes.

\runin{Phase 6: Auxiliary training.}
On its scheduled updates, train the active bottleneck critic on replay targets, using a successor bootstrap for nonfinal entries and the Monte Carlo return to episode end for final entries. Train the boundary head on its information based pseudo labels and $W_\xi$ on duration, accumulated reward, and eligible successor feature targets. Apply the activation and masking rules in Appendix~\ref{sec:event_transition_model}; bottleneck critic training additionally requires the clustering conditions in Appendix~\ref{app:vchi}. These auxiliary updates affect the next learner iteration. Detach and carry over the KV caches for the next iteration.

\subsection{Hyperparameters}
\label{app:hyperparams}

Tables~\ref{tab:hyperparams_app} and~\ref{tab:model_hyperparams} consolidate key \wham{} hyperparameters.

\begin{table}[!ht]
\centering\small
\caption{\textbf{\wham{} Hyperparameters}. Intervals are in environment steps.}
\begin{tabular}{llll}
\toprule
\textbf{Parameter} & \textbf{Symbol} & \textbf{Default} & \textbf{Search Range} \\
\midrule
\multicolumn{4}{l}{\emph{Causal Metrics}} \\
Counterfactual actions & $K_a$ & 16 & $\{4, 8, 16\}$ \\
Inpaint samples ($I_3^{\mathrm{dist}}$) & $K_s$ & 8 & \\
Inpaint decode steps & $S_{\text{cf}}$ & 1 & $\{1, 2\}$ \\
$I_3^{\mathrm{dist}}$ stride fraction &  & 0.5 & $\{0.25, 0.5, 1.0\}$ \\
$I_3^{\mathrm{dist}}$ probe interval & & 256 & \\
Inpainting patch size & $p$ & 2 & $\{1, 2\}$ \\
$I_2^{\mathrm{dist}}$ warmup & $N_{\mathrm{warmup}}$ & $5\!\times\!10^5$ &  \\
\midrule
\multicolumn{4}{l}{\emph{Priority}} \\
Priority weights & $\alpha_1, \alpha_2, \alpha_3$ & 0.3, 0.6, 0.1 & \\
Priority exponent & $\zeta$ & 0.6 & $\{0.4, 0.6, 0.8\}$ \\
Priority floor & $\epsilon$ & 0.01 &  \\
Episode priority quantile & $q$ & 20\% & $\{10, 20, 50\}\%$ \\
Priority smoothing &  & 0.7/0.3 &  \\
Return gated boost (optional) & & Not used & \\
EMA momentum & $\beta_{\text{ema}}$ & 0.99 &  \\
\midrule
\multicolumn{4}{l}{\emph{Imagination Steering}} \\
Imagination bias & $\kappa_{\max}$ & 2.0 & $\{1.0, 2.0, 3.0\}$ \\
Uniform floor &  & $\geq 30\%$ &  \\
\midrule
\multicolumn{4}{l}{\emph{Bottleneck Detection}} \\
Local window (stride units) & $\Delta$ & 10 & $\{5, 10, 20\}$ \\
Event clusters & $N_{\text{clust}}$ & 32 & $\{16, 32, 64\}$ \\
Cluster learning rate & $\alpha_{\text{clust}}$ & 0.01 &  \\
Cluster initialization points & & 1024 & \\
Cross episode minimum &  & 3 episodes &  \\
Boundary $I_2$ ramp length &  & $2\!\times\!10^5$ &  \\
\midrule
\multicolumn{4}{l}{\emph{Bottleneck Value Critic}} \\
Fused mixing & $\nu$ & 0.9 & $\{0.8, 0.9, 0.95\}$ \\
$V_\chi$ learning rate &  & $2\!\times\!10^{-4}$ &  \\
$V_\chi$ batch size & $|\mathcal{B}_{\text{BN}}|$ & 32 & \\
$V_\chi$ update interval & & $\geq1000$ & \\
Min table entries &  & 128 &  \\
\midrule
\multicolumn{4}{l}{\emph{Boundary Head and $W_\xi$}} \\
Boundary threshold & $\tau_b$ & 0.5 & $\{0.3, 0.5, 0.7\}$ \\
Pseudo label $k$ & $k$ & 1.0 & $\{0.5, 1.0, 1.5\}$ \\
Surprise coefficient & $\lambda_b$ & 0.3 & $\{0.1, 0.3, 0.5\}$ \\
$W_\xi$ learning rate & & $2\!\times\!10^{-4}$ & \\
$\Delta\tau$ normalization &  & $\div 1000$ &  \\
Predictor hidden width & $D_W$ & 512 & \\
Feature loss weights & $\beta_h,\beta_z$ & 1.0, 1.0 & \\
Candidate stride points per chunk batch & $B(T/s)$ & 256 & \\
Dual signal weights & $\omega_1, \omega_2$ & 0.3, 0.7 &  \\
Boundary head and $W_\xi$ update interval & & 256 & \\
Additional fusion warmup & & 0 & \\
\bottomrule
\end{tabular}
\label{tab:hyperparams_app}
\end{table}

\begin{table}[h]
\centering
\caption{\textbf{Base model hyperparameters}.}
\small
\begin{tabular}{ll}
\toprule
\textbf{Parameter} & \textbf{Value} \\
\midrule
Parallel environments & 16 \\
Batch size $B$ (persistent streams) & 16 \\
Sequence length $T$ & 64 \\
Replay buffer capacity & 1M frames \\
Latent space $(H_z \times W_z \times G \times C)$ & $4 \times 4 \times 32 \times 32$ \\
TSSM blocks / width & 4 / 512 \\
MaskGIT blocks / width & 2 / 256 \\
Attention context length & 64 \\
Imagination stride $s$ & 4 \\
Imagination horizon $H$ / decode steps $S$ & 15 / 3 \\
Discount $\gamma$ / $\lambda$-return parameter & 0.997 / 0.95 \\
World model / Actor-Critic LR & $10^{-4}$ / $3 \times 10^{-5}$ \\
Critic EMA decay & 0.98 \\
Actor entropy scale $\eta$ & $3 \times 10^{-4}$ \\
\bottomrule
\end{tabular}
\label{tab:model_hyperparams}
\end{table}

\subsection{Model Size}
\label{sub:model_size}

\begin{table}[!ht]
  \centering
  \caption{\textbf{Parameter counts} for \emerald{} and \wham{}.}
  \begin{tabular}{lrr}
    \toprule
    Component & \emerald{} & \wham{} \\
    \midrule
    World model & 26{,}452{,}227 & 26{,}452{,}227 \\
    Actor & 1{,}977{,}617 & 1{,}977{,}617 \\
    Critic & 2{,}099{,}711 & 2{,}099{,}711 \\
    Bottleneck critic $V_\chi$ & & 2{,}099{,}711 \\
    Event predictor $W_\xi$ & & 2{,}232{,}450 \\
    Boundary head & & 1{,}969{,}409 \\
    \midrule
    \textbf{Total} & 30{,}529{,}555 & 36{,}831{,}125 \\
    \bottomrule
  \end{tabular}
  \label{tab:model_size}
\end{table}

The component counts in Table~\ref{tab:model_size} give $6{,}301{,}570$ additional parameters for \wham{}, or $20.6\%$ above \emerald{}. The additions are the bottleneck critic $V_\chi$, the event predictor $W_\xi$, and the boundary head. The predictor estimates event duration, accumulated discounted reward, and the critic input features of the next bottleneck. It is trained by $\mathcal{L}_W$ and supplies the long-horizon component of the fused actor and critic targets. Counts include all trainable network parameters, including both feature heads, and exclude the nonindependent EMA target critic and optimizer state.

\subsection{Runtimes}
\label{sub:runtimes}

Table~\ref{tab:runtimes} reports approximate runtime per seed. The original \emerald{} PyTorch implementation is a reference; the experimental comparison uses our JAX~\citep{jax2018github}/Craftax~\citep{matthews2024craftax} implementations. The final headline comparison uses ten seeds per method (Table~\ref{tab:crafter_achievement_success}). The reported hardware is an NVIDIA GeForce RTX 4090 GPU, an AMD Ryzen Threadripper PRO 5975WX 32-Core CPU, and 256 GB of RAM.

\begin{table}[!ht]
\centering
\small
\caption{\textbf{Approximate runtime per seed}. Values exclude hyperparameter search.}
\label{tab:runtimes}
\begin{tabular}{@{}l l r@{}}
\toprule
Method & Implementation & Single seed \\
\midrule
\emerald{} & PyTorch Crafter & $\sim$140h \\
\emerald{} & JAX/Craftax & $\sim$55h \\
\wham{} & JAX/Craftax & $\sim$64h \\
\bottomrule
\end{tabular}
\end{table}

\section{Ablations}
\label{app:ablations}

We examine anchor selection, value propagation, information signals, and the allocation of imagined updates. All ablation runs and additional environment comparisons use five training seeds; the full \wham{} and \emerald{} reference results use ten seeds, as reported in Table~\ref{tab:crafter_achievement_success}. All Crafter comparisons use $10$M environment steps. Crafter estimates are IQMs; brackets, where provided, give $95\%$ bootstrap confidence intervals. Achievement success rates are percentages.

\paragraph{Selecting anchors and using their values.} The detector controls retain the bottleneck critic and match the reference anchor density and replay mass. Fixed interval anchors select every $N$th stride point; random anchors use Bernoulli selection at the matched expected density; TD error anchors select states with large absolute temporal difference errors from the baseline critic. Diamond success is $3.1\%$ $[0.0, 14.5]$ with fixed interval anchors, $4.3\%$ $[0.0, 11.7]$ with random anchors, and $2.5\%$ $[0.5, 5.3]$ with TD error anchors, compared with $12.2\%$ $[8.7, 14.7]$ for full \wham{} and $0.3\%$ $[0.1, 0.8]$ for \emerald{}. Alternative selectors therefore retain some capacity to complete the chain, while the central estimates favor \wham{}'s selection criterion. Regular spacing alone offers no clear advantage over random anchors. Disabling fusion ($\nu=1$) while retaining auxiliary training gives $1.0\%$ $[0.4, 2.5]$. Removing the bottleneck critic together with the boundary head and event predictor gives $0.8\%$ $[0.3, 1.7]$; removing the boundary head and event predictor together while retaining the critic gives $3.9\%$. These comparisons support both the choice of anchors and the use of temporal value estimates in the training targets.

\paragraph{Signal weight and learning influence.} The three information signals probe different aspects of a state: $I_1$ measures prediction surprise, $I_2^{\mathrm{dist}}$ compares predicted consequences of alternative actions, and $I_3^{\mathrm{dist}}$ measures sensitivity to plausible latent perturbations. Surprise only priority gives Diamond success of $0.2\%$ $[0.0, 3.1]$, while affordance only priority gives $2.9\%$ $[0.4, 5.9]$. Removing the state sensitivity probe gives $1.2\%$ $[0.0, 5.5]$, although its coefficient in the full mixture is only $\alpha_3=0.1$. A small coefficient need not imply a small learning contribution: the mixture determines which experiences receive further updates, so its weights influence the distribution of training experience. The results support retaining state sensitivity alongside action sensitivity rather than treating their roles as interchangeable. The configuration without causal signals gives $0.5\%$ $[0.0, 2.0]$.

\paragraph{Selecting episodes and selecting imagination starts.} Replay prioritization selects episodes, whereas imagination steering selects starting states within processed chunks. Replaying an informative episode does not by itself ensure that imagination begins at its informative states. Without prioritized replay, Iron Pickaxe success is $77.7\%$ $[50.4, 80.9]$ and Diamond success is $4.3\%$ $[0.0, 12.5]$. Without imagination steering, the corresponding rates are $27.7\%$ $[0.4, 79.3]$ and $0.2\%$ $[0.0, 3.9]$. Full \wham{} reaches Iron Pickaxe success of $81.5\%$ $[78.3, 84.3]$. These contrasting central estimates highlight the distinction between selecting useful trajectories and allocating imagined updates within them. Enabling the optional return based replay boost gives Diamond success of $3.3\%$ $[0.0, 7.0]$; the default configuration leaves this boost off.

\paragraph{Imagination horizon and chain completion.} Increasing the imagination horizon from $H=15$ to $H=30$ with $256$ starts doubles the imagined transition budget per update. For \emerald{}, this gives an overall Crafter score of $54.3$ $[42.0, 69.5]$, Iron Pickaxe success of $40.2\%$ $[0.4, 82.8]$, and Diamond success of $3.3\%$ $[0.0, 7.4]$. Halving the starts to $128$ preserves the baseline budget of $3840$ imagined transitions per update, allocating longer rollouts to fewer starting states; the corresponding results are $56.7$ $[50.4, 63.9]$, $45.1\%$ $[18.6, 71.6]$, and $1.6\%$ $[0.0, 4.8]$. Neither configuration closes the gap to default \wham{} in the central estimates. For \wham{} at $H=30$ with $256$ starts, Iron Pickaxe success is $82.8\%$ $[59.8, 84.8]$, while Diamond success is $4.9\%$ $[0.0, 12.5]$: obtaining the prerequisite tool and completing the final achievement remain distinct demands. These comparisons support event based value propagation as a useful complement to short imagined rollouts; simply extending the baseline rollouts, with either the same or twice the imagined transition budget, does not recover the default \wham{} results.

\paragraph{Sparsified Crafter.} We also evaluated Crafter without health shaping, rewarding iron, iron pickaxe, and diamond, with a second variant additionally rewarding stone, coal, furnace placement, and stone pickaxe. Both methods remained at the Iron Pickaxe performance floor within the 10M step budget. Removing intermediate feedback makes exploration of the prerequisite chain more demanding; \wham{}’s bottleneck bootstrapping supports long-horizon credit assignment by propagating rewards across distant decisions once those rewards enter replay.

\paragraph{Other environments.}\label{app:newEnvs} We also compare \wham{} and the same \emerald{} base agent on Key-to-Door \citep{hung2019optimizing} and DMLab \citep{beattie2016deepmind}, reusing the Crafter hyperparameters. Key-to-Door separates an early key pickup from a terminal door reward by a distractor phase, testing long-horizon credit assignment without a technology tree. After $5$M environment steps, at distractor lengths $L=60,240,500$, \wham{} achieves mean terminal door success rates of $55\%$ $[46, 63]$, $41\%$ $[32, 49]$, and $28\%$ $[19, 36]$, respectively; the corresponding \emerald{} rates are $37\%$ $[28, 43]$, $21\%$ $[13, 27]$, and $10\%$ $[4, 17]$. Success decreases with delay for both methods, while \wham{} maintains a higher central estimate at each tested delay. DMLab's \texttt{rooms\_select\_nonmatching\_object} requires remembering an object seen in one room and selecting a different object in another, testing object memory in an egocentric 3D environment. At $10$M steps, mean episode returns are $46$ $[35, 54]$ for \wham{} and $40$ $[27, 48]$ for \emerald{}. These comparisons examine delayed credit and object memory beyond Crafter's prerequisite chains; brackets in this paragraph give $95\%$ seed bootstrap confidence intervals.

\section{Theoretical Analysis}
\label{app:theory}

\subsection{Notation and Latent MDP Setup}
\label{sec:theory_notation}

We write $\mathcal{S}$ for the learned latent state space, $\mathcal{A}$ for a finite action space, $\gamma\in[0,1)$ for the discount factor, and $\pi:\mathcal{S}\to\Delta(\mathcal{A})$ for a policy. When architecture specific state components are needed, we write $s_t=(z_t,h_t,\mathcal{K}_t)$, where $z_t$ is the stochastic latent state, $h_t$ is the deterministic temporal state, and $\mathcal{K}_t$ is the Transformer cache; see Appendix~\ref{app:methods} for architectural details.

The reference latent MDP is $M^\star=(\mathcal{S},\mathcal{A},P,R,\gamma)$, where $P(\cdot\mid s,a)$ is the reference transition kernel and $R(s,a)$ is the reference reward function. The learned model is abstracted as $M=(\mathcal{S},\mathcal{A},\widehat P,\widehat R,\gamma)$, where $\widehat P(\cdot\mid s,a)$ is the learned transition model and $\widehat R$ is the learned reward model. When rewards are state action based we write $\widehat R(s,a)$; when the next latent state is explicit we write $\widehat R(s,a,s')$.
For a fixed policy $\pi$, we use $Q^\pi,V^\pi,A^\pi$ for the reference action value, value, and advantage functions, and $Q_M^\pi,V_M^\pi$ for their learned model analogues. Returns are denoted by $G_t=\sum_{k=0}^{\infty}\gamma^k r_{t+k}$, with continuation return $G_{t+1}$ satisfying $G_t=r_t+\gamma G_{t+1}$. For causal affordance statements, $\rho(\cdot\mid s)$ denotes a generic action probe distribution on a finite probed action set $\mathcal{A}_s\subseteq\mathcal{A}$. The policy-weighted case is recovered by taking $\rho(\cdot\mid s)=\pi(\cdot\mid s)$ and $\mathcal{A}_s=\mathcal{A}$. $Z^M(s,a)$ denotes the learned model return distribution induced by setting the initial action to $a$ at state $s$ and then following $\pi$.

Unless stated otherwise, $R(s,a)$ denotes the expected immediate reference reward, with $|R(s,a)|\leq r_{\max}$, and $V_{\max}\doteq r_{\max}/(1-\gamma)$. The uniform errors are $\epsilon_R\doteq\sup_{s,a}|R(s,a)-\widehat R(s,a)|$ and $\epsilon_P\doteq\sup_{s,a}\|P(\cdot|s,a)-\widehat P(\cdot|s,a)\|_{\mathrm{TV}}$. If rewards depend on the next state, the expected rewards in these bounds are $R(s,a)=\int R(s,a,s')P(ds'|s,a)$ and $\widehat R(s,a)=\int\widehat R(s,a,s')\widehat P(ds'|s,a)$. Thus $\epsilon_R$ bounds the error between these expectations; it is not merely a pointwise reward head error over $(s,a,s')$. For a bootstrap value $\widehat V$, let $\epsilon_V\doteq\sup_s|\widehat V(s)-V^\pi(s)|$. We use $|\int f\,d(\mu-\nu)|\leq\operatorname{span}(f)\|\mu-\nu\|_{\mathrm{TV}}$, where $\operatorname{span}(f)=\sup_s f(s)-\inf_s f(s)$; in particular, $|V^\pi(s)|\leq V_{\max}$ and $\operatorname{span}(V^\pi)\leq2V_{\max}$.

The external environment may be partially observable, but all formal results below are stated on the learned latent state space: we assume that $M^\star$ and $M$ are Markov on the shared latent space $\mathcal{S}$. Encoder approximation error, latent aliasing, finite sample error, optimization error, and support violations are not included unless explicitly stated.

\subsection{Causal Preliminaries}
\label{sec:causal_preliminaries}

We use standard terminology from structural causal models (SCMs) and Pearl's causal hierarchy \citep{pearl2009causality,pearl2019seven,bareinboim2022pearl,peters2017elements}. An intervention $\operatorname{do}(X=x)$ replaces the structural equation for $X$ by the constant assignment $X=x$ while leaving all other structural equations unchanged. Pearl's hierarchy distinguishes three increasingly expressive query classes. Level~1, association, consists of observational queries such as $P(Y\mid X)$. Level~2, intervention, consists of active manipulation queries such as $P(Y\mid \operatorname{do}(X=x))$. Level~3, counterfactual reasoning, consists of queries such as $P(Y_x\mid X=x',Y=y')$, asking what $Y$ would have been under $X=x$, given that the factual observation was $X=x'$ and $Y=y'$.

In the notation of \citet[Thm.~1] {bareinboim2022pearl}, the Causal Hierarchy Theorem states that
$$\mathcal{L}_1 \subsetneq \mathcal{L}_2 \subsetneq \mathcal{L}_3.$$
Thus, each level subsumes the lower levels and strictly extends them: in general, a quantity requiring Level~$k$ information cannot be computed from Level~$k{-}1$ information alone.

The backdoor criterion is the standard graphical condition under which an interventional effect can be computed from observational conditionals. A set $Z$ satisfies the backdoor criterion relative to $(X,Y)$ if no element of $Z$ is a descendant of $X$, and $Z$ blocks every path from $X$ to $Y$ that begins with an arrow into $X$. When this condition holds,
$$P(Y\mid \operatorname{do}(X=x)) = \sum_z P(Y\mid X=x,Z=z)P(Z=z),$$
with the analogous integral form for continuous variables. In our learned one-step dynamics SCM, conditioning on the current latent state $S=s$ blocks the backdoor path from the action to the predicted next latent state, which is why conditional action probes have a model-internal interventional interpretation.

A counterfactual query follows the abduction, action, and prediction procedure: infer or restrict the exogenous noise from the factual evidence, replace the structural equation of the intervened variable, and predict the outcome while holding the abduced exogenous factors fixed. This shared noise requirement is what distinguishes Level~3 counterfactual comparisons from Level~2 interventional comparisons, which average over exogenous noise.

For discrete variables, any categorical conditional distribution can be represented by a deterministic structural equation driven by uniform exogenous noise through the inverse CDF construction. Thus, if $U\sim\operatorname{Uniform}(0,1)$ and $P(X=\cdot\mid Y=y)$ is categorical, one may write $$X=F^{-1}_{P(\cdot\mid y)}(U).$$ This justifies treating categorical next token sampling in the learned world model as a deterministic structural equation with exogenous sampling noise.

\subsection{Learned Model Interventions}
\label{sec:interventional}

We formalize the sense in which action probes in the learned world model are interventional inside the learned dynamics.
\begin{definition}[Learned one-step dynamics SCM]
\label{def:dynamics_scm}
Given a learned transition mechanism $p_\phi(z'\mid s,a)$, define the learned one-step dynamics SCM
$$\mathcal{M}_\phi^{\mathrm{dyn}} = \left\langle
\mathbf{U}^{\mathrm{dyn}},\mathbf{V}^{\mathrm{dyn}},\mathbf{F}^{\mathrm{dyn}},P(\mathbf{U}^{\mathrm{dyn}})
\right\rangle$$ as follows. The endogenous variables are
$$\mathbf{V}^{\mathrm{dyn}} = \{S_t,A_t,Z'_{t+1}\},$$
where $S_t$ is the current latent state, $A_t\in\mathcal{A}$ is the action, and $Z'_{t+1}$ is the predicted next stochastic latent state. The exogenous variables are
$$\mathbf{U}^{\mathrm{dyn}} = \{U_S,U_A,U'_Z\},$$ and are assumed mutually independent. The structural equations are
$$S_t=f_S(U_S),$$
$$A_t=f_A(S_t,U_A),$$
and $$Z'_{t+1}=g_\phi(S_t,A_t,U'_Z).$$
The action mechanism $f_A$ is chosen so that, conditional on $S_t=s$, $A_t\mid S_t=s \sim \rho(\cdot\mid s)$, where $\rho(\cdot\mid s)$ is the action distribution used for policy-weighted or probe-weighted quantities. The transition mechanism $g_\phi$ is chosen so that, for every state action pair $(s,a)$ for which the learned transition is defined, $g_\phi(s,a,U'_Z) \sim p_\phi(\cdot\mid s,a)$. Equivalently, whenever the conditional distribution is well defined, for example when $\rho(a\mid s)>0$,
$$P_\phi(Z'_{t+1}=z'\mid S_t=s,A_t=a) = p_\phi(z'\mid s,a).$$
The corresponding interventional distribution is defined for any action $a$ for which $p_\phi(\cdot\mid s,a)$ is defined.
\end{definition}

\runin{Mapping to the \wham{} architecture.}
In Eq.~\eqref{eq:emerald_app}, the learned latent state $S_t$ corresponds to the world model state formed by the stochastic latent $z_t$, the  deterministic TSSM state $h_t$, and the Transformer cache $\mathcal{K}_t$. The action $A_t$ is supplied either by the actor policy or by the probe distribution used for causal affordance estimation. The structural equation $Z'_{t+1}=g_\phi(S_t,A_t,U'_Z)$ abstracts a single learned transition call: given $(S_t,A_t)$, the TSSM updates the temporal state and the dynamics prediction head produces categorical logits for the next stochastic latent tokens. The encoder, decoder, reward predictor, critic, and actor are not endogenous variables in this one-step transition SCM; they are used elsewhere for inference, reconstruction, return prediction, and policy learning. Thus the SCM models only the prediction mechanism relevant to action intervention queries. For readability, the SCM writes the random next component as $Z'_{t+1}$; the deterministic TSSM/cache update is a deterministic function of $(S_t,A_t)$ and can be included in the full next state without changing the interventional argument.

\begin{remark}[Tokenwise factorization in \wham{}]
\label{rem:tokenwise_scm}
The \wham{} dynamics predictor produces independent categorical distributions for each of the $N_{\mathrm{tok}}$ next state tokens given the temporal state. The joint noise therefore factorizes as $U'_Z=(U'_1,\ldots,U'_{N_{\mathrm{tok}}})$ with mutually independent $U'_n\sim\operatorname{Uniform}(0,1)$, and the next state equation becomes $$Z'_{t+1,n} = g^\phi_n(S_t,A_t,U'_n), \qquad n=1,\ldots,N_{\mathrm{tok}}.$$ For categorical token probabilities $\mathbf{p}^{(n)}_\phi(s,a)\in\Delta^{C-1}$, the structural equation is the inverse CDF representation $g^\phi_n(s,a,u)= F^{-1}_{\operatorname{Cat}(\mathbf{p}^{(n)}_\phi(s,a))}(u)$.
\end{remark}

\begin{theorem}[Model-internal interventional sufficiency]
\label{thm:model_internal_interventional_sufficiency}
In the learned one-step dynamics SCM of Definition~\ref{def:dynamics_scm}, for every latent state $s$ and every action $a$ for which $p_\phi(\cdot\mid s,a)$ is defined,
$$P_\phi\left(Z'_{t+1}=z'\mid\operatorname{do} (A_t=a),S_t=s\right) = p_\phi(z'\mid s,a).$$
Moreover, whenever the observational conditional is well defined, for example when $\rho(a\mid s)>0$,
$$P_\phi\left(Z'_{t+1}=z'\mid A_t=a,S_t=s\right) = p_\phi(z'\mid s,a),$$
and therefore $$P_\phi\left(Z'_{t+1}=z'\mid\operatorname{do} (A_t=a),S_t=s\right) = P_\phi\left(Z'_{t+1}=z'\mid A_t=a,S_t=s \right).$$
\end{theorem}

\begin{proof}
By Definition~\ref{def:dynamics_scm}, the next latent state is generated by
$$Z'_{t+1}= g_\phi(S_t,A_t,U'_Z),$$
where $U'_Z$ is independent of the exogenous noise used to generate $A_t$ conditional on $S_t=s$.

First consider the intervention $\operatorname{do}(A_t=a)$. By the definition of the do operator, the structural equation for $A_t$ is replaced by the constant assignment $A_t=a$, while the structural equation for $Z'_{t+1}$ remains unchanged. Conditional on $S_t=s$, the next latent state is therefore generated as
$$Z'_{t+1} = g_\phi(s,a,U'_Z).$$
Since $g_\phi(s,a,U'_Z)$ has distribution $p_\phi(\cdot\mid s,a)$ by construction, $$P_\phi\left(Z'_{t+1}=z'\mid \operatorname{do} (A_t=a),S_t=s \right) = p_\phi(z'\mid s,a).$$

Now suppose the observational conditional is well defined. Conditional on $S_t=s$ and $A_t=a$, the same structural equation gives
$$Z'_{t+1} = g_\phi(s,a,U'_Z),$$ with the same exogenous transition noise distribution. Hence
$$P_\phi\left(Z'_{t+1}=z'\mid A_t=a,S_t=s\right) = p_\phi(z'\mid s,a).$$
Combining the two equalities proves the claim.
\end{proof}

\begin{remark}[Backdoor interpretation]
\label{rem:backdoor_interpretation}
The DAG associated with Definition~\ref{def:dynamics_scm} has endogenous arrows $S_t\to A_t$, $S_t\to Z'_{t+1}$, $A_t\to Z'_{t+1}$. The arrow $S_t\to A_t$ represents the policy or probe mechanism used to generate actions from the current state. Together with $S_t\to Z'_{t+1}$, it creates the backdoor path $A_t\leftarrow S_t\to Z'_{t+1}$. Conditioning on $S_t=s$ blocks this path. Therefore, after conditioning on the current latent state, the remaining dependence of $Z'_{t+1}$ on $A_t$ is through the learned transition mechanism $p_\phi(z'\mid s,a)$.
\end{remark}

\begin{figure}
\centering
\begin{tikzpicture}[
    node distance=1.5cm and 2cm,
    every node/.style={draw, circle, minimum size=0.8cm},
    exo/.style={dashed},
    >=Stealth
]
\node (S) {$S_t$};
\node (A) [right=of S] {$A_t$};

\node (Z1) [below right=1.0cm and -0.2cm of S] {$Z'_{t+1,1}$};
\node (Zn) [right=0.9cm of Z1] {$Z'_{t+1,n}$};
\node (ZN) [right=0.9cm of Zn] {$Z'_{t+1,N}$};

\node (US) [above left=0.8cm and 0.4cm of S, exo] {$U_S$};
\node (UA) [above right=0.8cm and 0.4cm of A, exo] {$U_A$};

\node (U1) [below=0.8cm of Z1, exo] {$U'_1$};
\node (Un) [below=0.8cm of Zn, exo] {$U'_n$};
\node (UN) [below=0.8cm of ZN, exo] {$U'_N$};

\draw[->, dashed] (US) -- (S);
\draw[->] (S) -- (A);
\draw[->, dashed] (UA) -- (A);

\draw[->] (S) -- (Z1);
\draw[->] (S) -- (Zn);
\draw[->] (S) -- (ZN);

\draw[->] (A) -- (Z1);
\draw[->] (A) -- (Zn);
\draw[->] (A) -- (ZN);

\draw[->, dashed] (U1) -- (Z1);
\draw[->, dashed] (Un) -- (Zn);
\draw[->, dashed] (UN) -- (ZN);

\node[draw=none] at ($(Zn)!0.5!(ZN)$) {$\cdots$};
\node[draw=none] at ($(Un)!0.5!(UN)$) {$\cdots$};
\end{tikzpicture}
\caption{
\textbf{Learned one-step dynamics SCM}. 
The current latent state $S_t$ is externally given for the one-step transition query, or equivalently generated by background factors $U_S$. The action $A_t$ is generated from $S_t$ and $U_A$ according to the policy or probe mechanism, and each predicted next state token $Z'_{t+1,n}$ is generated from $(S_t,A_t,U'_n)$. The arrow $S_t\to A_t$ therefore represents action selection before intervention; it is not part of the learned transition module itself. Conditioning on $S_t=s$ blocks the backdoor path $A_t\leftarrow S_t\to Z'_{t+1,n}$, and $\operatorname{do}(A_t=a)$ replaces only the action selection equation. Thus the resulting model-internal interventional transition is the learned conditional transition $p_\phi(\cdot\mid s,a)$.
}
\label{fig:learned_one_step_scm}
\end{figure}
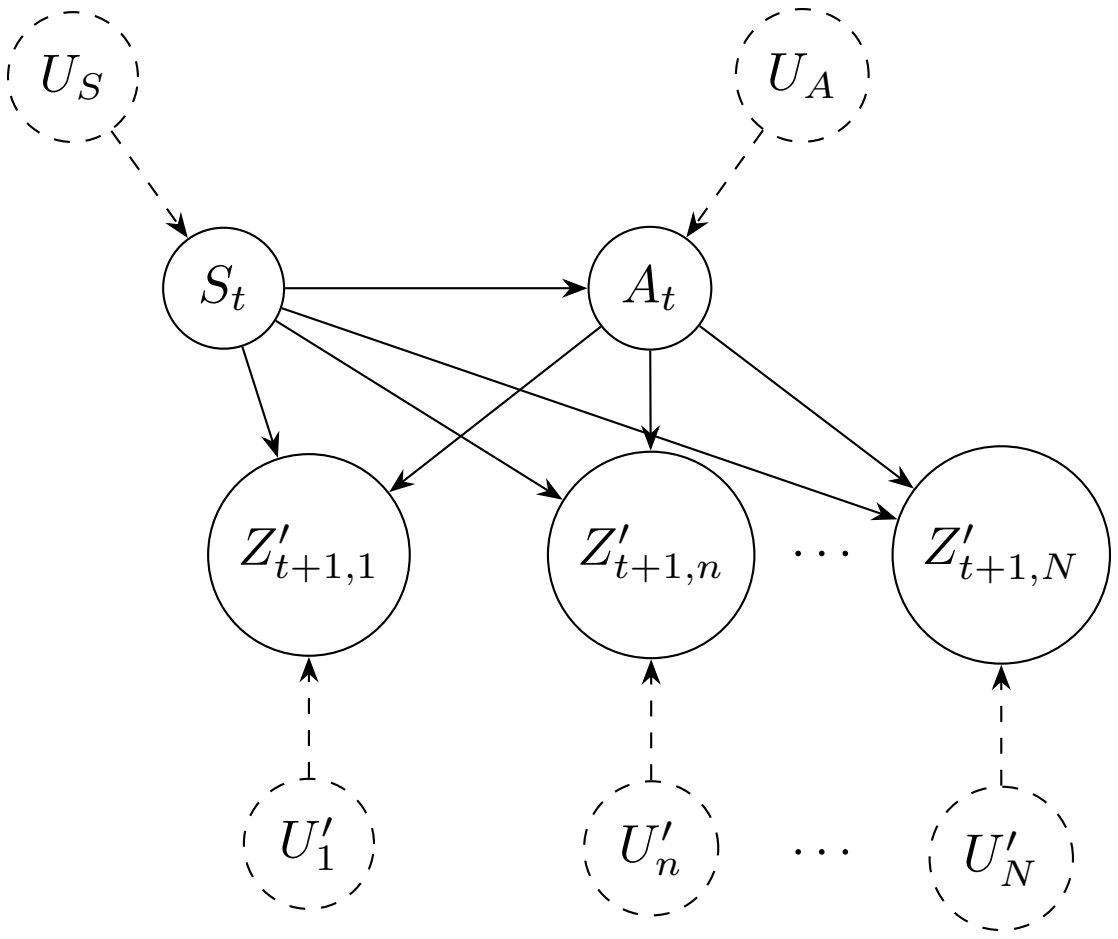

\begin{corollary}[Distributional affordance as a model-internal Level~2 query]
\label{cor:I2dist_do}
\label{cor:distributional_affordance_level2}
Let $G$ denote a return random variable generated by rolling out the learned model after the initial action and then following policy $\pi$. Let $\mathcal{A}_s$ be a finite probed action set at state $s$, and let $\rho(\cdot\mid s)$ be a probe distribution on $\mathcal{A}_s$. Define
$$Z^M(s,a) \doteq P_M(G\mid \operatorname{do}(A=a),S=s),$$
and
$$\bar Z^M_\rho(s) \doteq \sum_{a\in\mathcal{A}_s} \rho(a\mid s)Z^M(s,a).$$
Then
$$I_\rho^M(A;G\mid S=s) = \sum_{a\in\mathcal{A}_s} \rho(a\mid s) D_{\mathrm{KL}}\left(Z^M(s,a)  \| \bar Z^M_\rho(s)\right)$$
is a Level~2 interventional quantity inside the learned model. When $\rho(\cdot\mid s)=\pi(\cdot\mid s)$ and $\mathcal{A}_s=\mathcal{A}$, this recovers the causal affordance $I_2^{\mathrm{dist}}(s)$ of Definition~\ref{def:I2dist_main}.
\end{corollary}

\begin{proof}
By Theorem~\ref{thm:model_internal_interventional_sufficiency}, setting the initial action to $a$ inside the learned SCM induces the model-internal interventional transition $p_\phi(\cdot\mid s,a)$. Rolling out the learned model after this intervened initial action gives the return distribution $Z^M(s,a)$. The KL to mixture average is therefore exactly the conditional mutual information between the probed action and the learned model return under the intervention semantics of Definition~\ref{def:dynamics_scm}. The policy-weighted case follows by taking $\rho=\pi$ and $\mathcal{A}_s=\mathcal{A}$.
\end{proof}

\begin{remark}[Model-internal scope]
\label{rem:model_vs_environment_interventions}
Theorem~\ref{thm:model_internal_interventional_sufficiency} is exact inside the learned dynamics SCM. Agreement with the true environment intervention $P_{\mathrm{env}}(z'|\operatorname{do}(A=a),S=s)$ additionally requires latent state sufficiency and model accuracy; the simulation lemma (Lemma~\ref{lem:simulation}) bounds the resulting value error.
\end{remark}

\subsection{Causal Affordance and Causal Influence}
\label{sec:causal_affordance_theory}

We now collect the formal properties of distributional causal affordance. The key point is that, after conditioning on a latent state $S=s$, the learned model defines a conditional channel from the probed action $A$ to the downstream return $G$. The affordance score is the mutual information of this conditional channel. Equivalently, it is the information lost by cutting the edge from the action to the return in the learned model channel.

\begin{definition}[Probe-weighted distributional causal affordance] \label{def:distributional_affordance_general}
Fix a latent state $s$, a finite probed action set $\mathcal{A}_s\subseteq\mathcal{A}$, and a probe distribution $\rho(\cdot\mid s)$ on $\mathcal{A}_s$. For each action $a\in\mathcal{A}_s$, let
$$Z^M(s,a) \doteq P_M(G\mid \operatorname{do}(A=a),S=s)$$
denote the learned model return distribution after setting the initial action to $a$ and then following policy $\pi$. Define the probe marginal return distribution
$$\bar Z^M_\rho(s) \doteq \sum_{a\in\mathcal{A}_s} \rho(a\mid s)Z^M(s,a).$$
The probe-weighted distributional causal affordance is
$$I_\rho^M(A;G\mid S=s) \doteq \sum_{a\in\mathcal{A}_s} \rho(a\mid s) D_{\mathrm{KL}}
\left(Z^M(s,a) \| \bar Z^M_\rho(s)\right).$$
When $\rho(\cdot\mid s)=\pi(\cdot\mid s)$ and $\mathcal{A}_s=\mathcal{A}$, this recovers the policy-weighted causal affordance $I_\pi^M(A;G\mid S=s)$ used in the main text.
\end{definition}

Following~\citet{janzing2013quantifying}, who quantify causal influence by the information lost when an edge is ``cut'' and replaced by an independent copy, we formalize the conditional version for the action to return channel.

\begin{definition}[Conditional distribution after cutting]\label{def:conditional_post_cutting}
For the conditional learned model channel $A\to G$ at fixed state $s$, define the joint distribution
$$P_\rho^M(A=a,G\in dg\mid S=s) \doteq \rho(a\mid s)Z^M(s,a)(dg).$$
The distribution after cutting replaces the action input to the return generating channel by an independent copy $\widetilde A\sim\rho(\cdot\mid s)$, independent of $A$ conditional on $S=s$. Thus
$$P_{\rho}^{M,\mathrm{cut}}(A=a,G\in dg\mid S=s) \doteq \rho(a\mid s) \sum_{b\in\mathcal{A}_s} \rho(b\mid s)Z^M(s,b)(dg).$$
Equivalently,
$$P_{\rho}^{M,\mathrm{cut}}(A,G\mid S=s) = P_\rho(A\mid S=s)\bar Z^M_\rho(G\mid S=s).$$
\end{definition}

\begin{definition}[Conditional edge-cutting influence] \label{def:conditional_edge_cutting_influence}
The conditional edge-cutting influence of $A$ on $G$ at state $s$ inside the learned model is
$$\mathcal{I}_{\rho,A\to G}^M(s) \doteq D_{\mathrm{KL}}\left(P_\rho^M(A,G\mid S=s)  \| P_{\rho}^{M,\mathrm{cut}}(A,G\mid S=s)\right).$$
\end{definition}

\begin{proposition}[Equivalence to conditional mutual information between actions and returns] \label{prop:edge_cutting_equals_mi}
For the conditional learned model channel at fixed state $s$,
$$\mathcal{I}_{\rho,A\to G}^M(s) = I_\rho^M(A;G\mid S=s).$$
Thus distributional causal affordance is the conditional edge-cutting influence of the probed action on the learned model return.
\end{proposition}

\begin{proof}
By Definition~\ref{def:conditional_post_cutting},
$$P_\rho^M(A=a,G\in dg\mid S=s) = \rho(a\mid s)Z^M(s,a)(dg),$$
whereas
$$P_{\rho}^{M,\mathrm{cut}}(A=a,G\in dg\mid S=s) = \rho(a\mid s)\bar Z^M_\rho(s)(dg).$$
Therefore,
\begin{align*}
\mathcal{I}_{\rho,A\to G}^M(s) &= D_{\mathrm{KL}}
\left(P_\rho^M(A,G\mid S=s) \| P_{\rho}^{M,\mathrm{cut}}(A,G\mid S=s)\right) \\
&= \sum_{a\in\mathcal{A}_s}\rho(a\mid s) D_{\mathrm{KL}}\left(Z^M(s,a) \| \bar Z^M_\rho(s)\right) = I_\rho^M(A;G\mid S=s).
\end{align*}
\end{proof}

Proposition~\ref{prop:edge_cutting_equals_mi} is a conditional channel statement: cutting the action to return channel at state $s$ removes exactly $I_\rho^M(A;G|S=s)$ nats when natural logarithms are used. Agreement with the true environment level causal influence depends on model accuracy (Remark~\ref{rem:model_vs_environment_interventions}).

\begin{remark}[Affordance measures importance, not direction]\label{rem:lucky_outcomes}
A large value of $I_2^{\mathrm{dist}}(s)$ indicates that the action changes the predicted return distribution, not that the factual action should be reinforced. The direction of policy improvement is determined by an expected value contrast, such as $C^M(s,a)=Q_M^\pi(s,a)-V_M^\pi(s)$. Thus, in stochastic tasks with lucky outcomes, $I_2^{\mathrm{dist}}$ can mark a state as decision-critical while the advantage determines whether the action should be encouraged or avoided.
\end{remark}

\begin{proposition}[Zero distributional affordance and return distribution equivalence] \label{prop:zero_dist_affordance_support_equivalence}
Let $\operatorname{supp}\rho_s \doteq
\{a\in\mathcal{A}_s:\rho(a\mid s)>0\}$. The following statements are equivalent:
\begin{enumerate}[leftmargin=*]
\item $I_\rho^M(A;G\mid S=s)=0$.
\item For every $a\in\operatorname{supp}\rho_s$,
$Z^M(s,a)=\bar Z^M_\rho(s)$.
\item All actions in $\operatorname{supp}\rho_s$ have identical learned model return distributions:
$$Z^M(s,a)=Z^M(s,b) \quad \text{for all } a,b\in\operatorname{supp}\rho_s.$$
\end{enumerate}
\end{proposition}

\begin{proof}
Each KL divergence in Definition~\ref{def:distributional_affordance_general} is nonnegative. Since each action in $\operatorname{supp}\rho_s$ has strictly positive weight, the sum is zero if and only if $D_{\mathrm{KL}}\left(Z^M(s,a) \| \bar Z^M_\rho(s)\right) = 0$ for every $a\in\operatorname{supp}\rho_s$. KL divergence is zero if and only if the two distributions are equal up to null sets, giving $Z^M(s,a)=\bar Z^M_\rho(s)$ for every $a\in\operatorname{supp}\rho_s$. This proves the equivalence between (1) and (2). Statement (2) immediately implies (3). Conversely, if all supported action conditioned return distributions are equal to a common distribution $Z_s$, then their mixture $\bar Z^M_\rho(s)$ is also $Z_s$, so every KL term with positive weight is zero. Hence (3) implies (1).
\end{proof}

\begin{corollary}[Zero distributional affordance implies zero value gap on support] \label{cor:zero_dist_affordance_zero_value_gap_support}
If $I_\rho^M(A;G\mid S=s)=0$, then
$$Q_M^\pi(s,a)=Q_M^\pi(s,b) \quad \text{for all } a,b\in\operatorname{supp}\rho_s.$$
Consequently,
$$\max_{b\in\operatorname{supp}\rho_s}Q_M^\pi(s,b)-Q_M^\pi(s,a)=0$$ for every $a\in\operatorname{supp}\rho_s$.
\end{corollary}

\begin{proof}
By Proposition~\ref{prop:zero_dist_affordance_support_equivalence}, all supported action conditioned return distributions are identical. Taking expectations with respect to the return variable gives equal model-based action values for all supported actions. The supported action value gap is therefore zero.
\end{proof}

\begin{remark}[Probe support condition]
\label{rem:no_conclusion_unprobed_actions}
The support condition is essential. If $a\notin\operatorname{supp}\rho_s$, then $Z^M(s,a)$ does not appear in $I_\rho^M(A;G\mid S=s)$. Therefore zero affordance under $\rho$ says nothing about unprobed actions or actions with zero probe probability.
\end{remark}

\begin{lemma}[Sub-Gaussian change of measure]
\label{lem:subgaussian_change_of_measure}
Let $p$ and $q$ be probability distributions over a return random variable $G$, with $p\ll q$. Suppose $G-\mathbb{E}_q[G]$ is $\sigma_G^2$ sub-Gaussian under $q$, meaning
$$\log\mathbb{E}_q \left[\exp\left(\lambda(G-\mathbb{E}_q[G])\right)\right] \leq \frac{\sigma_G^2\lambda^2}{2} \quad \text{for all } \lambda\in\mathbb{R}.$$
Then
$$\left|\mathbb{E}_p[G]-\mathbb{E}_q[G]\right|\leq\sqrt{
2\sigma_G^2D_{\mathrm{KL}}(p\|q)}.$$
\end{lemma}

\begin{proof}
For any $\lambda\in\mathbb{R}$, the change of measure inequality \citep{polyanskiy2025information} gives
$$\lambda \left(\mathbb{E}_p[G]-\mathbb{E}_q[G]\right) \leq D_{\mathrm{KL}}(p\|q) + \log \mathbb{E}_q \left[\exp\left(\lambda(G-\mathbb{E}_q[G])\right) \right].$$
Using the sub-Gaussian assumption,
$\lambda\left(\mathbb{E}_p[G]-\mathbb{E}_q[G]\right) \leq D_{\mathrm{KL}}(p\|q) + \frac{\sigma_G^2\lambda^2}{2}$.
Optimizing over positive $\lambda$ gives
$$\mathbb{E}_p[G]-\mathbb{E}_q[G] \leq \sqrt{2\sigma_G^2D_{\mathrm{KL}}(p\|q)}.$$
Applying the same argument with negative $\lambda$ gives the reverse direction, proving the absolute value bound.
\end{proof}

\begin{proposition}[Distributional affordance controls interventional value gaps]
\label{prop:I2_controls_value_gap}
Assume that $\rho(a\mid s)>0$ for every $a\in\mathcal{A}_s$, and define
$$\rho_{\min}(s) \doteq \min_{a\in\mathcal{A}_s}\rho(a\mid s).$$
Assume that the return variable $G$ is $\sigma_G^2$ sub-Gaussian under the mixture distribution $\bar Z^M_\rho(s)$. Then, for every $a\in\mathcal{A}_s$,
$$\max_{b\in\mathcal{A}_s}Q_M^\pi(s,b)-Q_M^\pi(s,a) \leq 2 \sqrt{\frac{2\sigma_G^2}{\rho_{\min}(s)} I_\rho^M(A;G\mid S=s)}.$$
\end{proposition}

\begin{proof}
Let $\mu_a \doteq Q_M^\pi(s,a) = \mathbb{E}_{G\sim Z^M(s,a)}[G]$, and let $\bar\mu \doteq \mathbb{E}_{G\sim\bar Z^M_\rho(s)}[G]$. By Lemma~\ref{lem:subgaussian_change_of_measure},
$$|\mu_a-\bar\mu| \leq \sqrt{2\sigma_G^2 D_{\mathrm{KL}}\left(Z^M(s,a) \| \bar Z^M_\rho(s)\right)}.$$
Since
$$I_\rho^M(A;G\mid S=s) = \sum_{b\in\mathcal{A}_s}
\rho(b\mid s) D_{\mathrm{KL}}\left(Z^M(s,b) \| \bar Z^M_\rho(s)\right),$$
and $\rho(b\mid s)\geq\rho_{\min}(s)$, we have
$$D_{\mathrm{KL}}\left(Z^M(s,b) \| \bar Z^M_\rho(s)\right) \leq \frac{I_\rho^M(A;G\mid S=s)
}{\rho_{\min}(s)}$$
for every $b\in\mathcal{A}_s$. Hence $$|\mu_b-\bar\mu| \leq \sqrt{\frac{2\sigma_G^2}{\rho_{\min}(s)} I_\rho^M(A;G\mid S=s)}$$
for every $b\in\mathcal{A}_s$. Therefore, for any $a$,
\begin{align*}
\max_{b\in\mathcal{A}_s}Q_M^\pi(s,b)-Q_M^\pi(s,a) &= \max_{b\in\mathcal{A}_s}(\mu_b-\mu_a) \\
&\leq \max_{b\in\mathcal{A}_s}\left(|\mu_b-\bar\mu|+|\mu_a-\bar\mu|\right) \\
&\leq 2 \sqrt{\frac{2\sigma_G^2}{\rho_{\min}(s)} I_\rho^M(A;G\mid S=s)}.
\end{align*}
\end{proof}

\begin{corollary}[Bounded return value gap bound]
\label{cor:bounded_return_value_gap_bound}
If the return is supported in $[-V_{\max},V_{\max}]$ under the mixture distribution $\bar Z^M_\rho(s)$, then Proposition~\ref{prop:I2_controls_value_gap} holds with $\sigma_G^2=V_{\max}^2$. In particular,
$$\max_{b\in\mathcal{A}_s}Q_M^\pi(s,b)-Q_M^\pi(s,a)
\leq 2 \sqrt{\frac{2V_{\max}^2}{\rho_{\min}(s)} I_\rho^M(A;G\mid S=s)}.$$
If $\rho$ is uniform on $m=|\mathcal{A}_s|$ actions, this becomes
$$\max_{b\in\mathcal{A}_s}Q_M^\pi(s,b)-Q_M^\pi(s,a)
\leq 2 \sqrt{2V_{\max}^2m I_\rho^M(A;G\mid S=s)}.$$
\end{corollary}

\begin{proof}
A random variable supported on an interval $[a,b]$ is $(b-a)^2/4$ sub-Gaussian by Hoeffding's lemma. For $G\in[-V_{\max},V_{\max}]$, this gives $\sigma_G^2=V_{\max}^2$. The uniform probe case follows from $\rho_{\min}=1/m$.
\end{proof}

\begin{remark}[Implementation with categorical critics] \label{rem:categorical_I2_computation}
For a critic with $N$ categorical bins, the implemented KL is
$$D_{\mathrm{KL}}(\mathbf p^a\|\bar{\mathbf p})=\sum_{k=1}^N p_k^a\log\frac{p_k^a}{\bar p_k}.$$
Conditional on a fixed state and probe set, let $A\sim\rho$ and $\Pr(J=k|A=a)=p_k^a$. The weighted KL average is exactly $I_\rho(A;J)$ for this categorical channel. It need not equal $I_\rho^M(A;G|S=s)$ for the discounted reward return. That identification additionally requires the critic distributions and probed transition treatment to represent the model return laws. Appendix~\ref{sec:I2_probes} describes the implemented approximation.
\end{remark}

\subsection{Causal Hierarchy Interpretation of the Information Signals}
\label{sec:causal_hierarchy_correspondence}

The three information signals used by the method have different causal interpretations.

\begin{theorem}[Causal hierarchy correspondence]
\label{thm:causal_hierarchy_correspondence}
Under the learned model SCM of Section~\ref{sec:interventional}, the information signals have the following interpretations:
\begin{enumerate}[leftmargin=*]
\item $I_1(t)$ is an observational prediction surprise signal.
\item The ideal Level~2 affordance is $I_\rho^M(A;G|S=s)$, with the policy case given by $\rho=\pi$. The implemented $I_2^{\mathrm{dist}}$ is a model-internal intervention score computed from categorical critic outputs at modal successors. It is exactly the mutual information of the corresponding categorical channel (Remark~\ref{rem:categorical_I2_computation}); its identification with ideal mutual information between actions and returns requires the additional approximation assumptions described in Appendix~\ref{sec:I2_probes}.
\item $I_3^{\mathrm{dist}}(t)$ is a Level~3 inspired partial abduction state sensitivity probe. It becomes an exact Pearl Level~3 counterfactual only under the additional assumption that the perturbation kernel used to construct the perturbed latent state coincides with the posterior counterfactual distribution induced by a fully specified latent state SCM.
\end{enumerate}
\end{theorem}

\begin{proof}
The first signal compares conditional distributions associated with the observed frame and the model prior. It involves no intervention or counterfactual coupling, so it is observational.

For the ideal second signal, setting the initial action in the learned SCM and then following the model and policy gives the interventional return laws of Corollary~\ref{cor:I2dist_do} and Definition~\ref{def:distributional_affordance_general}. Their weighted KL average equals mutual information between actions and returns. For the implemented signal, the same KL identity applies to the categorical channel defined by the critic outputs; replacing that channel by the ideal return channel requires the additional assumptions stated in item~2.

The third signal retains part of the factual latent state, constructs a perturbed alternative by inpainting masked tokens, and compares the predicted downstream return distribution. This has the structure of a partial abduction, action, and prediction procedure.
The formal connection to Pearl's Level~3 framework depends on whether the inpainting kernel matches the posterior counterfactual distribution of the latent state SCM; the conservative interpretation is partial abduction.
\end{proof}

The hierarchy interpretation is model-internal. It supports the use of the signals as learned model credit assignment probes, but it does not by itself establish environment level causal validity without additional assumptions on latent sufficiency, model accuracy, and state action coverage.

\subsection{Model Error and Credit Error}
\label{sec:credit_error}

We record value error bounds that arise from learned model approximation on the shared latent Markov state space of Section~\ref{sec:theory_notation}. The simulation lemma and its variants are classical
\citep[see e.g.][]{jiang2025notes}; we apply them to the model-based credit signal $C^M(s,a) = Q_M^\pi(s,a) - V_M^\pi(s)$, which is the learned model analogue of the advantage function studied in the credit assignment literature \citep{ferret2022thesis, pignatelli2024a}. We apply the same residual analysis to propagation along the detected bottleneck chains in Section~\ref{sec:hierarchical}.

\begin{lemma}[Simulation lemma for a fixed policy
{\citep{jiang2025notes}}]
\label{lem:simulation}
Assume the latent MDP setting of Section~\ref{sec:theory_notation}. For a fixed policy $\pi$, suppose
$$\epsilon_R \doteq \sup_{s,a} |R(s,a)-\widehat R(s,a)| <\infty, \quad \text{ and } \quad \epsilon_P \doteq \sup_{s,a} \|P(\cdot\mid s,a)-\widehat P(\cdot\mid s,a)\|_{\mathrm{TV}}<\infty.$$
Assume $|R(s,a)|\leq r_{\max}$ and define
$V_{\max}\doteq r_{\max}/(1-\gamma)$.
Let $V^\pi,Q^\pi$ be the reference value functions, and let $V_M^\pi,Q_M^\pi$ be the learned model value functions. Define
$$\epsilon_{\mathrm{sim}} \doteq \frac{\epsilon_R}{1-\gamma} + \frac{2\gamma r_{\max}}{(1-\gamma)^2}\epsilon_P.$$
Then
$$\sup_s\left|V_M^\pi(s)-V^\pi(s)\right| \leq \epsilon_{\mathrm{sim}}, \quad \text{ and } \quad \sup_{s,a}\left|Q_M^\pi(s,a)-Q^\pi(s,a)\right| \leq \epsilon_{\mathrm{sim}}.$$
\end{lemma}

\begin{proof}[Proof sketch]
This is the standard fixed policy simulation lemma. Subtract the Bellman equations for $V^\pi$ and $V_M^\pi$, apply the reward error bound, the transition error bound, and the span TV inequality from Section~\ref{sec:theory_notation}, then rearrange the resulting contraction inequality. The $Q$ function bound follows by substituting the value bound into the one-step action value equations.
\end{proof}

\begin{remark}[Scope of the simulation bound]
\label{rem:simulation_scope}
Lemma~\ref{lem:simulation} is a latent state value error bound. It does not include encoder approximation error, latent aliasing, finite sample estimation error, optimization error, or model support violations. A full environment level guarantee from pixels would additionally require
bounding these effects.
\end{remark}

\begin{definition}[Model-based credit]
\label{def:model_based_credit}
The model-based credit of action $a$ at state $s$ is
$$C^M(s,a) \doteq Q_M^\pi(s,a)-V_M^\pi(s).$$
It is the learned model analogue of the advantage function, comparing the value of a specific action against the policy average under the learned dynamics.
\end{definition}

The following properties of model-based credit are elementary but useful; analogous properties for the true advantage are standard in the credit
assignment literature \citep{ferret2022thesis, pignatelli2024a}.

\begin{proposition}[Basic properties of model-based credit] \label{prop:basic_credit_properties}
The model-based credit signal satisfies the following elementary properties.
\begin{enumerate}[leftmargin=*]
\item \textbf{Policy centering.}
For every state $s$, $\sum_{a\in\mathcal{A}}\pi(a\mid s)C^M(s,a)=0$.

\item \textbf{Recovery under a perfect model.}
If $Q_M^\pi(s,a)=Q^\pi(s,a)$ and $V_M^\pi(s)=V^\pi(s)$ for all $s,a$, then
$C^M(s,a)=A^\pi(s,a)$ for all $s,a$.

\item \textbf{Invariance to action independent shifts.}
For any scalar function $b:\mathcal{S}\to\mathbb{R}$, define
$$\widetilde Q_M^\pi(s,a) \doteq Q_M^\pi(s,a)+b(s), \quad \text{ and } \quad
\widetilde V_M^\pi(s) \doteq \sum_{a\in\mathcal{A}}\pi(a\mid s)\widetilde Q_M^\pi(s,a).$$
Then $\widetilde Q_M^\pi(s,a)-\widetilde V_M^\pi(s) = C^M(s,a)$.

\item \textbf{Stability.}
If another value estimate satisfies
$\sup_{s,a} \left|Q_M^\pi(s,a)-Q_{\widetilde M}^\pi(s,a)\right| \leq \epsilon_Q$, then the corresponding centered credits satisfy $\sup_{s,a} \left|C^M(s,a)-C^{\widetilde M}(s,a)\right| \leq 2\epsilon_Q$.
\end{enumerate}
\end{proposition}

\begin{proof}
For centering,
$$\sum_a\pi(a\mid s)C^M(s,a) = \sum_a\pi(a\mid s)Q_M^\pi(s,a) - V_M^\pi(s)\sum_a\pi(a\mid s) = V_M^\pi(s)-V_M^\pi(s) = 0.$$
Perfect model recovery follows by substituting $Q_M^\pi=Q^\pi$ and $V_M^\pi=V^\pi$ into Definition~\ref{def:model_based_credit}.

For shift invariance, $\widetilde V_M^\pi(s) = \sum_a\pi(a\mid s)(Q_M^\pi(s,a)+b(s)) = V_M^\pi(s)+b(s)$,
so $\widetilde Q_M^\pi(s,a)-\widetilde V_M^\pi(s) = Q_M^\pi(s,a)-V_M^\pi(s)$.

For stability,
\begin{align*}
|C^M(s,a)-C^{\widetilde M}(s,a)| &\leq |Q_M^\pi(s,a)-Q_{\widetilde M}^\pi(s,a)| + |V_M^\pi(s)-V_{\widetilde M}^\pi(s)| \\
&\leq \epsilon_Q + \sum_b\pi(b\mid s) \left|Q_M^\pi(s,b)-Q_{\widetilde M}^\pi(s,b)\right| \leq 2\epsilon_Q.
\end{align*}
\end{proof}

\begin{theorem}[Infinite horizon credit error]
\label{thm:infinite_horizon}
Under the assumptions of Lemma~\ref{lem:simulation},
$$\sup_{s,a} \left|C^M(s,a)-A^\pi(s,a)\right| \leq 2\epsilon_{\mathrm{sim}}.$$
Equivalently,
$$\sup_{s,a} \left|C^M(s,a)-A^\pi(s,a)\right| \leq \frac{2\epsilon_R}{1-\gamma} + \frac{4\gamma r_{\max}}{(1-\gamma)^2}\epsilon_P.$$
\end{theorem}

\begin{proof}
For every $s,a$,
\begin{align*}
C^M(s,a)-A^\pi(s,a) &= \left(Q_M^\pi(s,a)-V_M^\pi(s)\right) - \left(Q^\pi(s,a)-V^\pi(s)\right) \\
&= \left(Q_M^\pi(s,a)-Q^\pi(s,a)\right) - \left(V_M^\pi(s)-V^\pi(s)\right).
\end{align*}
Hence
$$|C^M(s,a)-A^\pi(s,a)| \leq |Q_M^\pi(s,a)-Q^\pi(s,a)| + |V_M^\pi(s)-V^\pi(s)|.$$
Both terms are bounded by $\epsilon_{\mathrm{sim}}$ by Lemma~\ref{lem:simulation}. Taking the supremum gives the claim.
\end{proof}

The infinite horizon bound can be loose when $\gamma$ is close to one; the finite horizon result below captures the Dreamer style setting where model error is accumulated only over the imagined rollout and the remaining tail is controlled by a bootstrap value.

\begin{theorem}[Finite horizon bootstrapped credit error] \label{thm:finite_horizon_credit_error}
Let $\widehat V:\mathcal{S}\to\mathbb{R}$ be a learned bootstrap value function satisfying $\epsilon_V \doteq \sup_s|\widehat V(s)-V^\pi(s)| <\infty$. For imagination horizon $H\geq 1$, define the $H$-step learned model bootstrapped action value
$$\widehat Q_H^M(s,a)\doteq \mathbb{E}_{M} \left[\sum_{t=0}^{H-1}\gamma^t\widehat R(s_t,a_t) + \gamma^H\widehat V(s_H) \middle| s_0=s, a_0=a, a_t\sim\pi(\cdot\mid s_t)\text{ for }t\geq 1 \right].$$
Define $\widehat V_H^M(s) \doteq \sum_{a\in\mathcal{A}}\pi(a\mid s)\widehat Q_H^M(s,a)$, and $\widehat C_H^M(s,a) \doteq \widehat Q_H^M(s,a)-\widehat V_H^M(s)$.
Under the assumptions of Lemma~\ref{lem:simulation},
$$|\widehat C_H^M(s,a)-A^\pi(s,a)| \leq 2E_H$$ for every $s,a$, where
$$E_H \doteq \frac{1-\gamma^H}{1-\gamma}\epsilon_R + \frac{2\gamma(1-\gamma^H)}{(1-\gamma)^2}r_{\max}\epsilon_P + \gamma^H\epsilon_V.$$
\end{theorem}

\begin{proof}
We first bound the $H$-step bootstrapped action value error. Define recursively
$\widehat V_0^M(s) \doteq \widehat V(s)$, and for $h\geq 1$,
$$\widehat Q_h^M(s,a) \doteq \widehat R(s,a) + \gamma \int \widehat V_{h-1}^M(s')\widehat P(ds'\mid s,a),$$ with
$\widehat V_h^M(s) \doteq  \sum_{a\in\mathcal{A}}\pi(a\mid s)\widehat Q_h^M(s,a)$. Let
$e_h \doteq \sup_{s,a} |\widehat Q_h^M(s,a)-Q^\pi(s,a)|$ for $h\geq 1$, and let
$e_0 \doteq \sup_s|\widehat V_0^M(s)-V^\pi(s)| \leq \epsilon_V$.
For $h\geq 1$, using
$$Q^\pi(s,a) = R(s,a) + \gamma \int V^\pi(s')P(ds'\mid s,a),$$
we get
\begin{align*}
|\widehat Q_h^M(s,a)-Q^\pi(s,a)| &\leq \epsilon_R + \gamma\left|\int\left(\widehat V_{h-1}^M(s')-V^\pi(s')\right)\widehat P(ds'\mid s,a)\right| \\
&\quad\quad\,\, + \gamma\left|\int V^\pi(s')\left(\widehat P(ds'\mid s,a)-P(ds'\mid s,a)\right)\right| \\
&\leq \epsilon_R + \gamma e_{h-1} + 2\gamma V_{\max}\epsilon_P.
\end{align*}
Since $V_{\max}=r_{\max}/(1-\gamma)$,
$e_h \leq \epsilon_R + \gamma e_{h-1} + \frac{2\gamma r_{\max}}{1-\gamma}\epsilon_P$. Unrolling from $e_0\leq\epsilon_V$ gives
$$e_H \leq \frac{1-\gamma^H}{1-\gamma}\epsilon_R + \frac{2\gamma(1-\gamma^H)}{(1-\gamma)^2}r_{\max}\epsilon_P + \gamma^H\epsilon_V = E_H.$$
Now,
\begin{align*}
\widehat C_H^M(s,a)-A^\pi(s,a) &= \left(\widehat Q_H^M(s,a)-\widehat V_H^M(s)\right)-\left(Q^\pi(s,a)-V^\pi(s)\right) \\
&= (\widehat Q_H^M(s,a)-Q^\pi(s,a)) - (\widehat V_H^M(s)-V^\pi(s)).
\end{align*}
Also,
$$\widehat V_H^M(s)-V^\pi(s) = \sum_{b\in\mathcal{A}}\pi(b\mid s) (\widehat Q_H^M(s,b)-Q^\pi(s,b)),$$
so $|\widehat V_H^M(s)-V^\pi(s)| \leq E_H$. Therefore, $|\widehat C_H^M(s,a)-A^\pi(s,a)| \leq E_H+E_H = 2E_H$.
\end{proof}

\begin{remark}[Practical interpretation]
\label{rem:finite_horizon_practical}
Theorem~\ref{thm:finite_horizon_credit_error} quantifies the dependence of an $H$-step credit estimate on its bootstrap error through $2\gamma^H\epsilon_V$. In \wham{}, imagined $\lambda$-returns bootstrap from $V_\psi$, whose targets incorporate the event prediction and bottleneck critic. For $H=15$ and $\gamma=0.997$, the coefficient $2\gamma^H$ is approximately $1.91$. Holding the model error terms fixed, reducing the relevant uniform bootstrap error by $\delta$ tightens this bound by approximately $1.91\delta$. The theorem motivates accurate bootstrap values; it does not prove that the fused training procedure reduces that error or directly analyze the complete $\lambda$-return update.
\end{remark}

\begin{remark}[Relation to Level~3 counterfactual regret]
\label{rem:credit_not_level3_oracle}
The credit signal $C^M(s,a)$ compares expected returns across actions and equals $A^\pi(s,a)$ under a perfect model. Level~3 counterfactual regret is stronger: it also conditions on the realized exogenous noise. The relationship is formalized in
Section~\ref{sec:cf_regret}.
\end{remark}

\subsection{Hierarchical Bottleneck Value Propagation}
\label{sec:hierarchical}

We now formalize error propagation for the bottleneck value critic along a fixed detected bottleneck chain. The result is deterministic conditional on a replay trajectory and a detected chain. It does not claim that the detector finds the optimal bottlenecks, nor does it bound errors caused by missed or spurious detections. It shows only that, once a chain is fixed, local bottleneck Bellman residuals propagate across bottleneck transitions with discount factors determined by the gaps between bottlenecks. Throughout this section, $V_\chi(s)$ denotes the scalar value readout of the bottleneck value critic at a bottleneck state $s$.

\runin{Fixed bottleneck chain.}
Fix a replay trajectory and detected bottleneck occurrences $s_1,\ldots,s_n$ at timesteps $t_1<\cdots<t_n$. Each index denotes an occurrence, even if two occurrences have identical latent features. Write $\Delta_i=t_{i+1}-t_i$ and $R_i^{\mathrm{BN}}=\sum_{\delta=0}^{\Delta_i-1}\gamma^\delta r_{t_i+\delta}$ for $i<n$. For the final occurrence, let $R_n^{\mathrm{BN}}=\sum_{\delta=0}^{T-t_n}\gamma^\delta r_{t_n+\delta}$, where $T$ is the final reward index. These sums are read from replay. The terminal endpoint used for prediction targets is therefore $T+1$ under this convention.

\runin{Bottleneck Bellman operator.}
Define $T^{\mathrm{BN}}$ on vectors of values indexed by the $n$ occurrences. We write $V(s_i)$ for the $i$th component, with the neural critic vector given by its evaluations $V_\chi(s_i)$. The operator is
$$\big(T^{\mathrm{BN}}V\big)(s_i)=R_i^{\mathrm{BN}}+\gamma^{\Delta_i}V(s_{i+1}),\qquad i=1,\ldots,n-1,$$
and
$$\big(T^{\mathrm{BN}}V\big)(s_n)=R_n^{\mathrm{BN}}.$$
This operator has the form of the Bellman equation for options \citep[Eq.~(8)]{sutton1999between}, evaluated along a fixed replay chain. The fixed chain return vector $V^{\mathrm{BN},*}$ is the unique solution of $V^{\mathrm{BN},*}=T^{\mathrm{BN}}V^{\mathrm{BN},*}$, obtained by backward substitution.

\begin{assumption}[Local bottleneck Bellman residual]
\label{ass:local_bottleneck_residual}
There exists $\epsilon_\chi\geq 0$ such that
$$\left|V_\chi(s_i) - (T^{\mathrm{BN}}V_\chi)(s_i)
\right| \leq \epsilon_\chi \qquad \text{for every } i=1,\ldots,n.$$
\end{assumption}

\begin{theorem}[Hierarchical bottleneck value error bound]\label{thm:hierarchical}
Under Assumption~\ref{ass:local_bottleneck_residual}, for every $i=1,\ldots,n$,
$$\left|V_\chi(s_i) - V^{\mathrm{BN},*}(s_i)\right| \leq \epsilon_\chi \sum_{j=0}^{n-i} \gamma^{\sum_{k=i}^{i+j-1}\Delta_k},$$
where the inner sum is interpreted as zero when $j=0$. In particular, at the first bottleneck,
$$\left|V_\chi(s_1) - V^{\mathrm{BN},*}(s_1) \right| \leq \epsilon_\chi \sum_{j=0}^{n-1} \gamma^{\sum_{k=1}^{j}\Delta_k}.$$
\end{theorem}

\begin{proof}
Define $e_i\doteq \left|V_\chi(s_i) - V^{\mathrm{BN},*}(s_i)\right|$. For the final bottleneck,
$$(T^{\mathrm{BN}}V_\chi)(s_n) = R_n^{\mathrm{BN}} = V^{\mathrm{BN},*}(s_n).$$
Hence Assumption~\ref{ass:local_bottleneck_residual} gives
$$e_n = \left|V_\chi(s_n) - (T^{\mathrm{BN}}V_\chi)(s_n)\right|\leq \epsilon_\chi.$$

For $i<n$, using $V^{\mathrm{BN},*}=T^{\mathrm{BN}}V^{\mathrm{BN},*}$ and the triangle inequality,
\begin{align*}
e_i &= \left|V_\chi(s_i) - V^{\mathrm{BN},*}(s_i) \right| \\
&= \left|V_\chi(s_i) - (T^{\mathrm{BN}}V^{\mathrm{BN},*})(s_i)\right| \\
&\leq \left|V_\chi(s_i) - (T^{\mathrm{BN}}V_\chi)(s_i) \right| + \left|(T^{\mathrm{BN}}V_\chi)(s_i) - (T^{\mathrm{BN}}V^{\mathrm{BN},*})(s_i) \right| \\
&\leq \epsilon_\chi + \gamma^{\Delta_i} \left|V_\chi(s_{i+1}) - V^{\mathrm{BN},*}(s_{i+1})\right| \\
&= \epsilon_\chi + \gamma^{\Delta_i}e_{i+1}.
\end{align*}
Unrolling the recursion yields
$$e_i \leq \epsilon_\chi + \gamma^{\Delta_i}\epsilon_\chi + \gamma^{\Delta_i+\Delta_{i+1}}\epsilon_\chi + \cdots + \gamma^{\Delta_i+\Delta_{i+1}+\cdots+\Delta_{n-1}}\epsilon_\chi = \epsilon_\chi \sum_{j=0}^{n-i} \gamma^{\sum_{k=i}^{i+j-1}\Delta_k},$$
where the term for $j=0$ is $\gamma^0=1$. This proves the claim.
\end{proof}

The bound accumulates local residuals over bottleneck transitions, not over primitive timesteps. The residual at $s_i$ contributes to the error at $s_1$ after multiplication by the cumulative discount factor $\gamma^{\sum_{k=1}^{i-1}\Delta_k}$. Thus long gaps between bottlenecks naturally attenuate downstream errors.

\begin{example}[Crafter diamond chain]\label{ex:diamond}
Use the times $t=(40,70,90,275,320)$ of the five highlighted milestones in Figure~\ref{fig:diamond_chain} to define an illustrative five-anchor chain. These anchors represent stone collection, stone pickaxe crafting, iron collection, iron pickaxe crafting, and diamond collection. Their successive gaps are $(30,20,185,45)$, and their cumulative gaps from the first anchor are $(0,30,50,235,280)$. The final anchor uses the Monte Carlo return to episode end. Under Assumption~\ref{ass:local_bottleneck_residual}, Theorem~\ref{thm:hierarchical} gives
$$|V_\chi(s_1)-V^{\mathrm{BN},*}(s_1)|\leq\epsilon_\chi(1+\gamma^{30}+\gamma^{50}+\gamma^{235}+\gamma^{280})\approx3.70\epsilon_\chi$$
for $\gamma=0.997$. The largest gap attenuates the next anchor's error by $\gamma^{185}\approx0.574$, and the final anchor's residual contributes with weight $\gamma^{280}\approx0.431$. Applying the same recursion at every primitive timestep between these endpoints, with the same final Monte Carlo target, gives the coefficient $\sum_{j=0}^{280}\gamma^j\approx190$. These coefficients multiply different local residual bounds and illustrate how the placement of bootstrap updates affects error accumulation.
\end{example}
The two bounds address different sources of error. Theorem~\ref{thm:finite_horizon_credit_error} controls credit error in terms of model error and the uniform error of the value used to bootstrap an imagined rollout. Theorem~\ref{thm:hierarchical} controls $V_\chi$ along a fixed replay chain from local bottleneck residuals. In \wham{}, $V_\chi$ contributes through event predictions to targets for $V_\psi$, which supplies the imagination bootstrap. Neither theorem alone bounds the intervening prediction and learning errors, so their combination motivates the architecture without guaranteeing improvement from fusion.

\subsection{Counterfactual Regret and Level~2 Approximation}
\label{sec:cf_regret}

We now relate the ideal Level~3 notion of counterfactual regret to the cheaper Level~2 affordance signal used by the method. The distinction is essential: Level~2 quantities compare action conditioned return distributions, whereas Level~3 counterfactual quantities compare alternative actions under the same exogenous noise realization. Therefore, equality of Level~2 return distributions does not generally imply equality of Level~3 counterfactual outcomes.

Together with the distributional affordance bounds in Section~\ref{sec:causal_affordance_theory} (Proposition~\ref{prop:I2_controls_value_gap} and Corollary~\ref{cor:zero_dist_affordance_zero_value_gap_support}), the results below complete the formal justification of Theorem~\ref{thm:cf_informal} in the main text.

\runin{Setup.}
Fix a latent state $s$ and a finite probed action set $\mathcal{A}_s\subseteq\mathcal{A}$. Let $S'_a=g_\phi(s,a,U)$ be a specified shared-noise realization of the learned transition law for every $a\in\mathcal{A}_s$. The following inequalities hold for any such coupling. The tokenwise inverse CDF construction of Remark~\ref{rem:tokenwise_scm} is one choice; interventional transition probabilities alone do not determine all counterfactual couplings \citep{oberst2019counterfactual}.
Define the return after one transition with a continuation value bootstrap by
$$F_a(s,U) \doteq \widehat R(s,a,S'_a) + \gamma V_M^\pi(S'_a).$$

\begin{definition}[Expected shared-noise counterfactual regret]
\label{def:cf_regret}
For a factual action $a\in\mathcal{A}_s$, define the expected shared-noise counterfactual regret by
$$\bar R_{\mathrm{CF}}(s,a) \doteq \mathbb{E}_{U} [\max_{a'\in\mathcal{A}_s}F_{a'}(s,U) - F_a(s,U)].$$
This is a Level~3 model-internal quantity because the factual action and all counterfactual actions are compared under the same exogenous noise realization $U$.
\end{definition}

\begin{definition}[Level~2 interventional value gap]
\label{def:int_gap}
Define the model-based interventional value of action $a$ by
$$Q_M^\pi(s,a) \doteq \mathbb{E}_{U}[F_a(s,U)].$$
The Level~2 interventional value gap over the probed action set is
$$\Delta_{\mathrm{int}}(s,a) \doteq \max_{a'\in\mathcal{A}_s} Q_M^\pi(s,a') - Q_M^\pi(s,a).$$
This compares expected action conditioned values and does not condition on a particular realized noise value.
\end{definition}

\begin{theorem}[Counterfactual regret dominates the interventional value gap]
\label{thm:cf_regret_dominates_int_gap}
For every state $s$ and every action $a\in\mathcal{A}_s$,
$$\bar R_{\mathrm{CF}}(s,a) \geq \Delta_{\mathrm{int}}(s,a) \geq 0.$$
Moreover, equality in the first inequality holds if there exists an action $a^\star\in\mathcal{A}_s$ such that
$a^\star \in \operatorname*{arg max}_{a'\in\mathcal{A}_s} F_{a'}(s,U)$ for almost every $U$, and $a^\star \in \operatorname*{arg max}_{a'\in\mathcal{A}_s} Q_M^\pi(s,a')$.
\end{theorem}

\begin{proof}
By definition,
$$\bar R_{\mathrm{CF}}(s,a) = \mathbb{E}_{U}[\max_{a'\in\mathcal{A}_s}F_{a'}(s,U) - F_a(s,U)] = \mathbb{E}_{U} [\max_{a'\in\mathcal{A}_s}F_{a'}(s,U)] - \mathbb{E}_{U}[F_a(s,U)].$$
The maximum is a convex function of the vector $\left(F_{a'}(s,U)\right)_{a'\in\mathcal{A}_s}$. Jensen's inequality therefore gives
$\mathbb{E}_{U} [\max_{a'\in\mathcal{A}_s} F_{a'}(s,U)] \geq \max_{a'\in\mathcal{A}_s} \mathbb{E}_{U}[F_{a'}(s,U)]$. Substituting this bound yields
\begin{align*}
\bar R_{\mathrm{CF}}(s,a) &\geq \max_{a'\in\mathcal{A}_s} \mathbb{E}_{U}[F_{a'}(s,U)] - \mathbb{E}_{U}[F_a(s,U)] \\
&= \max_{a'\in\mathcal{A}_s} Q_M^\pi(s,a') - Q_M^\pi(s,a) = \Delta_{\mathrm{int}}(s,a).
\end{align*}
The nonnegativity of $\Delta_{\mathrm{int}}(s,a)$ follows because the maximum over $\mathcal{A}_s$ includes $a$ itself.

If there exists an action $a^\star$ that is a pointwise maximizer of $F_{a'}(s,U)$ for almost every $U$ and also maximizes $Q_M^\pi(s,a')$, then $\max_{a'\in\mathcal{A}_s} F_{a'}(s,U) = F_{a^\star}(s,U)$ for almost every $U$. Thus,
$$\mathbb{E}_{U} [\max_{a'\in\mathcal{A}_s} F_{a'}(s,U) ] = \mathbb{E}_{U}[F_{a^\star}(s,U)] = Q_M^\pi(s,a^\star) = \max_{a'\in\mathcal{A}_s} Q_M^\pi(s,a').$$
Hence the Jensen step is tight and
$\bar R_{\mathrm{CF}}(s,a) = \Delta_{\mathrm{int}}(s,a)$.
\end{proof}

\runin{Relation to distributional affordance.}
Corollary~\ref{cor:zero_dist_affordance_zero_value_gap_support} and Proposition~\ref{prop:I2_controls_value_gap} show that ideal affordance $I_\rho^M(A;G|S=s)$ controls Level~2 interventional value gaps. Small ideal affordance yields a small gap under the stated assumptions. Large affordance does not require a large gap, since distributions can differ while their means agree. The inequality $\bar R_{\mathrm{CF}}\geq\Delta_{\mathrm{int}}$ likewise does not turn small affordance into an upper bound on Level~3 regret.

\runin{Why zero Level~2 affordance does not imply zero Level~3 regret.}
Consider $0<\gamma<1$, two actions $a_1,a_2$, two successor states $z_A,z_B$, and $U\sim\operatorname{Uniform}(0,1)$. Let the immediate reward at $s$ be zero, and let the continuation returns at $z_A$ and $z_B$ be deterministically $1$ and $0$, respectively, so $V_M^\pi(z_A)=1$ and $V_M^\pi(z_B)=0$. Choose the coupling
$$g_\phi(s,a_1,U)=\begin{cases}z_A,&U<1/2,\\z_B,&U\geq1/2,\end{cases}\qquad g_\phi(s,a_2,U)=\begin{cases}z_B,&U<1/2,\\z_A,&U\geq1/2.\end{cases}$$
Both actions have return law $\tfrac12\delta_0+\tfrac12\delta_\gamma$. Therefore $I_\rho^M(A;G|S=s)=0$ for every probe distribution supported on these actions, and $\Delta_{\mathrm{int}}(s,a_1)=\Delta_{\mathrm{int}}(s,a_2)=0$. However,
$$\bar R_{\mathrm{CF}}(s,a_1)=\gamma\mathbb{E}_U\left[\max_{a'\in\{a_1,a_2\}}V_M^\pi(g_\phi(s,a',U))-V_M^\pi(g_\phi(s,a_1,U))\right]=\frac{\gamma}{2}>0.$$
This is a counterexample for general shared-noise couplings. It is not the fixed order inverse CDF coupling of two identical categorical distributions, which would give equal successors for each noise value. Thus identical interventional return laws alone do not identify shared-noise counterfactual regret.

\runin{Sufficient condition for zero counterfactual regret.}
If $F_a(s,U)=F_{a'}(s,U)$ for all $a,a'\in\mathcal{A}_s$ and for almost every $U$, then $\bar R_{\mathrm{CF}}(s,a)=0$ for every $a\in\mathcal{A}_s$.

The ideal return affordance provides a Level~2 screen for action importance: under the stated assumptions, a small value bounds the interventional value gap. The implemented $I_2^{\mathrm{dist}}$ is the categorical proxy described in Appendix~\ref{sec:I2_probes}. Its estimation and approximation errors are not bounded here. Even exact knowledge of the ideal interventional return laws does not in general determine Level~3 regret without a specified counterfactual coupling.

\subsection{Connections to Hippocampal Replay}
\label{sec:hippocampal}

Strategies in \wham{} are motivated by computational functions associated with hippocampal replay. Hippocampal replay refers to the offline reactivation of neural activity patterns corresponding to prior or possible experiences, especially during sharp wave ripple events, sleep, rest, and quiet wakefulness. Replay has been linked to memory consolidation, prioritized memory access, planning, prospective simulation, temporal compression, and credit assignment \citep{wilson1994reactivation,foster2017replay,buzsaki2015sharp,wittkuhn2021replay}. These phenomena provide functional inspiration for \wham{}: we draw analogies between established replay phenomena and the algorithmic mechanisms introduced here, without claiming any biological equivalence.

\begin{table}[h]
\centering
\caption{Connections between hippocampal replay phenomena and \wham{} mechanisms. The table states algorithmic analogies, not biological equivalence.}
\footnotesize
\begin{tabular}{p{0.23\linewidth}p{0.29\linewidth}p{0.38\linewidth}}
\toprule
\textbf{Replay function} & \textbf{Biological evidence} & \textbf{\wham{} mechanism}\\
\midrule
Episodic storage and selective reactivation
&
Sleep and awake reactivation of hippocampal ensembles; replay is selective rather than uniform \citep{wilson1994reactivation,foster2017replay,igata2021prioritized}
&
Replay buffer with persistent episode streams; causal prioritized replay reweights episode selection
\\
\midrule
Surprise- and salience-biased replay
&
Replay content is modulated by reward, salience, and expected utility \citep{mattar2018prioritized,igata2021prioritized,wittkuhn2021replay}
&
$I_1$ measures prediction surprise; the combined priority $p(t)$ increases replay probability for surprising, decision-critical, or fragile states
\\
\midrule
Prospective and counterfactual simulation
&
Forward replay and preplay can depict future or untraversed paths \citep{pfeiffer2013hippocampal,olafsdottir2015hippocampal,caze2018hippocampal}
&
$I_2^{\mathrm{dist}}$ probes action conditioned futures; $I_3^{\mathrm{dist}}$ probes plausible state perturbations via MaskGIT inpainting
\\
\midrule
Forward replay / preplay
&
Hippocampal sequences can represent future paths to remembered goals and reward related sequences through unexplored space \citep{pfeiffer2013hippocampal,olafsdottir2015hippocampal}
&
DreamerV3 imagination rollouts, with \wham{} imagination starts biased toward high priority stride states
\\
\midrule
Reverse replay and long range credit
&
Reverse replay occurs after experience and is modulated by reward changes \citep{foster2006reverse,ambrose2016reverse,caze2018hippocampal}
&
Value propagation through $V_\chi$ across replay bottlenecks, with event predictions supplying the long-horizon component of fused targets
\\
\midrule
Temporal compression
&
Extended trajectories can be replayed in compressed sharp wave ripple events, and internally generated sequences may run on variable clocks \citep{davidson2009hippocampal,buzsaki2015sharp,deng2022variable}
&
Event prediction summarizes intervals by duration, accumulated reward, and predicted critic input features of the next bottleneck
\\
\midrule
Hierarchical and multi scale organization
&
Replay operates over sequences embedded in a cognitive map and interacts with cortical consolidation systems \citep{tolman1948cognitive,okeefe1978hippocampus,foster2017replay}
&
$I_1$, $I_2^{\mathrm{dist}}$, the boundary modulated score $S_B(t)$, $V_\chi$, and $W_\xi$ organize computation at primitive and event scales
\\
\midrule
Adaptive replay allocation
&
Normative and empirical accounts suggest replay is prioritized toward behaviorally useful memories \citep{mattar2018prioritized,igata2021prioritized,wittkuhn2021replay}
&
Episode priorities select replay episodes, the priority mixture selects imagination starts, and $V_\chi$ trains on the bottlenecks detected by $S_B(t)$
\\
\bottomrule
\end{tabular}
\label{tab:hippocampal}
\end{table}

\subsubsection{Episodic Storage and Selective Reactivation}
\label{sec:hr_episodic}

\runin{Biological function.}
Hippocampal replay was first characterized as the reactivation of ensemble activity patterns after experience, especially during sleep and offline periods \citep{wilson1994reactivation}. Subsequent work indicates that replay is not merely uniform playback of stored trajectories: its content can be selective, reorganized, and biased toward salient or behaviorally relevant experiences \citep{gupta2010hippocampal,foster2017replay,igata2021prioritized}.

\runin{\wham{} implementation.} The replay buffer stores complete episodes as contiguous sequences of observations, actions, rewards, and continuation flags. During training, persistent episode streams yield sequential chunks, preserving temporal order and Transformer cache consistency. This provides the baseline form of episodic storage and sequential reactivation already present in the DreamerV3 and \emerald{} baselines. Causal prioritized replay modifies episode selection. Episodes with high aggregate priority, $P(\mathrm{ep})$, are sampled more often, where $P(\mathrm{ep})$ is computed from high priority stride points within the episode. Thus, episodes containing high surprise, high affordance, or high sensitivity states are revisited more frequently. This is algorithmically analogous to selective replay of salient experiences.

\subsubsection{Surprise- and Salience-Biased Replay}
\label{sec:hr_surprise}

\runin{Biological function.}
Replay content is modulated by salience, reward relevance, and expected utility. Normative accounts of hippocampal replay predict prioritized memory access according to usefulness for future decisions \citep{mattar2018prioritized}, and empirical work shows that replay can preferentially represent salient reward related locations during learning \citep{igata2021prioritized}. Reviews of replay in neuroscience and machine learning emphasize replay's role in selecting useful past experience rather than merely reusing data uniformly \citep{wittkuhn2021replay}.

\runin{\wham{} implementation.}
The signal $I_1(t)$ measures prediction surprise. During early training, before the distributional critic becomes informative, replay priority is driven primarily by $I_1$. After warmup, the combined priority also includes $I_2^{\mathrm{dist}}$ and $I_3^{\mathrm{dist}}$, so replay is biased toward states that are surprising, decision-critical, or sensitive to plausible latent perturbations. This implements an explicit algorithmic version of salience biased replay allocation.

\subsubsection{Prospective and Counterfactual Simulation}
\label{sec:hr_counterfactual}

\runin{Biological function.}
Hippocampal replay can represent paths not directly experienced by the animal. Place cell sequences may depict future trajectories to remembered goals \citep{pfeiffer2013hippocampal} and reward related sequences through unexplored space \citep{olafsdottir2015hippocampal}. These findings support the view that replay can serve prospective simulation and flexible planning. Reinforcement learning analyses of hippocampal replay likewise distinguish replay functions related to model-based planning, value propagation, and hybrid control \citep{caze2018hippocampal}.

\runin{\wham{} implementation.}
\wham{} implements model-internal analogues of prospective and counterfactual simulation. The action probe $I_2^{\mathrm{dist}}$ evaluates how the predicted return distribution changes when the initial action is set to alternative actions inside the learned world model. This is a model-internal Level~2 intervention in Pearl's sense, as formalized in Section~\ref{sec:interventional}. The state sensitivity probe $I_3^{\mathrm{dist}}$ constructs plausible perturbed latent states through MaskGIT inpainting and measures whether the predicted return distribution changes. As discussed in Section~\ref{sec:causal_hierarchy_correspondence}, $I_3^{\mathrm{dist}}$ implements a partial abduction query that retains factual latent evidence while resampling masked tokens.

\subsubsection{Forward Replay and Imagination}
\label{sec:hr_forward}

\runin{Biological function.}
Forward replay and preplay can represent possible future paths before or during decision making. Prospective hippocampal sequences have been observed before goal directed navigation \citep{pfeiffer2013hippocampal}, and reward related place cell sequences can arise through unexplored space \citep{olafsdottir2015hippocampal}. These phenomena are often interpreted as mechanisms for evaluating possible future trajectories.

\runin{\wham{} implementation.}
The DreamerV3 and \emerald{} baselines already perform latent imagination: the learned world model rolls out future latent states and trains the actor-critic on imagined trajectories. \wham{} modifies where imagination begins. Causal imagination starts bias imagined rollouts toward high priority stride states rather than uniformly sampled states. Thus, the model's simulated futures are concentrated around states where actions are predicted to matter most. This is an algorithmic analogue of prospective replay being concentrated around behaviorally relevant states.

\subsubsection{Reverse Replay and Long Range Credit Assignment}
\label{sec:hr_reverse}

\runin{Biological function.}
Reverse replay of hippocampal place cell sequences occurs after awake experience \citep{foster2006reverse}. Later work showed that reverse replay is uniquely modulated by changing reward, supporting the interpretation that reverse replay contributes to credit assignment from outcomes back to antecedent states \citep{ambrose2016reverse}. Reinforcement learning analyses likewise connect reverse replay to efficient value propagation and credit assignment \citep{caze2018hippocampal}.

\runin{\wham{} implementation.}
\wham{} implements a functional analogy to backward value propagation. The bottleneck critic is trained on returns read from replay between detected bottlenecks. Predicted event features allow this critic to contribute to fused training targets at imagined states. The bound in Section~\ref{sec:hierarchical} controls how local residuals accumulate along the fixed detected chain; it does not establish that local residuals are equal to those of a primitive step critic.

\subsubsection{Temporal Compression}
\label{sec:hr_compression}

\runin{Biological function.}
Hippocampal replay is temporally compressed: extended trajectories can be replayed within brief sharp wave ripple events \citep{davidson2009hippocampal,buzsaki2015sharp}. Recent work further suggests that internally generated hippocampal sequences may operate with variable temporal clocks rather than a fixed playback speed \citep{deng2022variable}.

\runin{\wham{} implementation.}
The event predictor $W_\xi$ summarizes intervals from the current state to the next event through predicted duration and accumulated discounted reward. It also predicts the critic input features of the next bottleneck. This provides an algorithmic analogy to temporal compression: value estimation can use an event summary without simulating every intervening primitive transition.

\subsubsection{Hierarchical and Multi Scale Organization}
\label{sec:hr_hierarchical}

\runin{Biological function.}
Hippocampal replay is embedded in a broader memory system organized across spatial and temporal scales. Cognitive map theories view the hippocampus as representing structured spatial relations rather than merely storing independent trajectories \citep{tolman1948cognitive,okeefe1978hippocampus}. Replay content can involve fragments, reorganized sequences, and prospective paths, suggesting that replay operates over structured representations rather than flat transition records \citep{foster2017replay,wittkuhn2021replay}.

\runin{\wham{} implementation.}
\wham{} uses several temporal scales. Prediction surprise $I_1(t)$ is local; affordance $I_2^{\mathrm{dist}}(t)$ is evaluated at stride points; the active score $S_B(t)$ detects bottlenecks after any boundary modulation. The resulting tables define event intervals. The predictor $W_\xi$ predicts their duration, reward, and successor critic features, and $V_\chi$ propagates value across detected bottlenecks.
These algorithmic temporal abstractions concentrate computation on behaviorally meaningful events and compress routine intervals.

\subsubsection{Adaptive Replay Allocation}
\label{sec:hr_curriculum}

\runin{Biological function.}
Replay is often interpreted as adaptive memory access: the brain preferentially reactivates memories that are useful for future behavior, learning, or planning. A normative account by \citet{mattar2018prioritized} predicts replay according to expected utility for future decisions, and hippocampal replay on predictive maps can prioritize salient reward related locations during learning \citep{igata2021prioritized}. Reviews of replay in minds and machines also emphasize faster learning, planning, generalization, and reduced forgetting as computational functions of replay \citep{wittkuhn2021replay}.

\runin{\wham{} implementation.}
\wham{} implements adaptive replay allocation at three algorithmic sites:
\begin{enumerate}[leftmargin=*]
\item Episode level prioritized replay selects which episodes are replayed for world model training.
\item Priority biased imagination starts select which states within replayed chunks initialize imagined rollouts.
\item Bottleneck training selects which event states receive long-horizon value propagation.
\end{enumerate}
All three mechanisms use information signals derived from the learned model. The result is an automatic curriculum over replayed experience: easy or routine states remain available through the uniform components of the sampler, while surprising, decision-critical, or value relevant states are revisited more often.

\subsubsection{Adaptive Compression and Resource Allocation}
\label{sec:hr_ratedistortion}

The priority signal in \wham{} can be viewed as a resource allocation rule: it assigns more replay capacity to states that are expensive to predict, important for action choice, or fragile under plausible latent perturbations. In this interpretation, $I_1(t)$ acts as a prediction surprise or rate like signal, $I_2^{\mathrm{dist}}(t)$ measures task relevant action sensitivity, and $I_3^{\mathrm{dist}}(t)$ measures sensitivity to plausible state perturbations. The combined priority $p(t)$ (Eq.~\eqref{eq:priority_app}) therefore allocates replay toward states that are difficult to predict or behaviorally consequential. This is aligned with the broad view that replay supports efficient use of limited learning and memory resources \citep{mattar2018prioritized,wittkuhn2021replay,nagy2025adaptive}. 

The correspondences above are functional analogies. \wham{} does not model hippocampal circuitry, sharp wave ripple generation, neuromodulatory control, or biological synaptic plasticity. Rather, several mechanisms in \wham{} implement computational roles that have been attributed to hippocampal replay, including selective reactivation, prospective simulation, prioritized memory access, temporal compression, and long range credit assignment.

\section{Additional Experiments and Analyses}
\label{app:Experiments}

\subsection{The Crafter benchmark}
\label{sub:crafter}

\begin{wrapfigure}{r}{0.33\linewidth}
  \vspace{-1.5em}
  \centering
  \includegraphics[width=\linewidth]{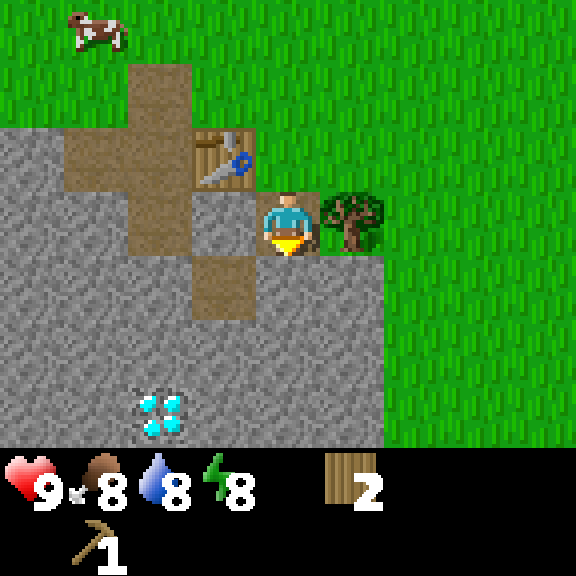}
  \caption{Crafter observation with inventory and agent status.}
  \label{fig:crafter_observation}
  \vspace{-1em}
\end{wrapfigure}
\begin{figure}
    \centering
    \includegraphics[width=0.65\linewidth]{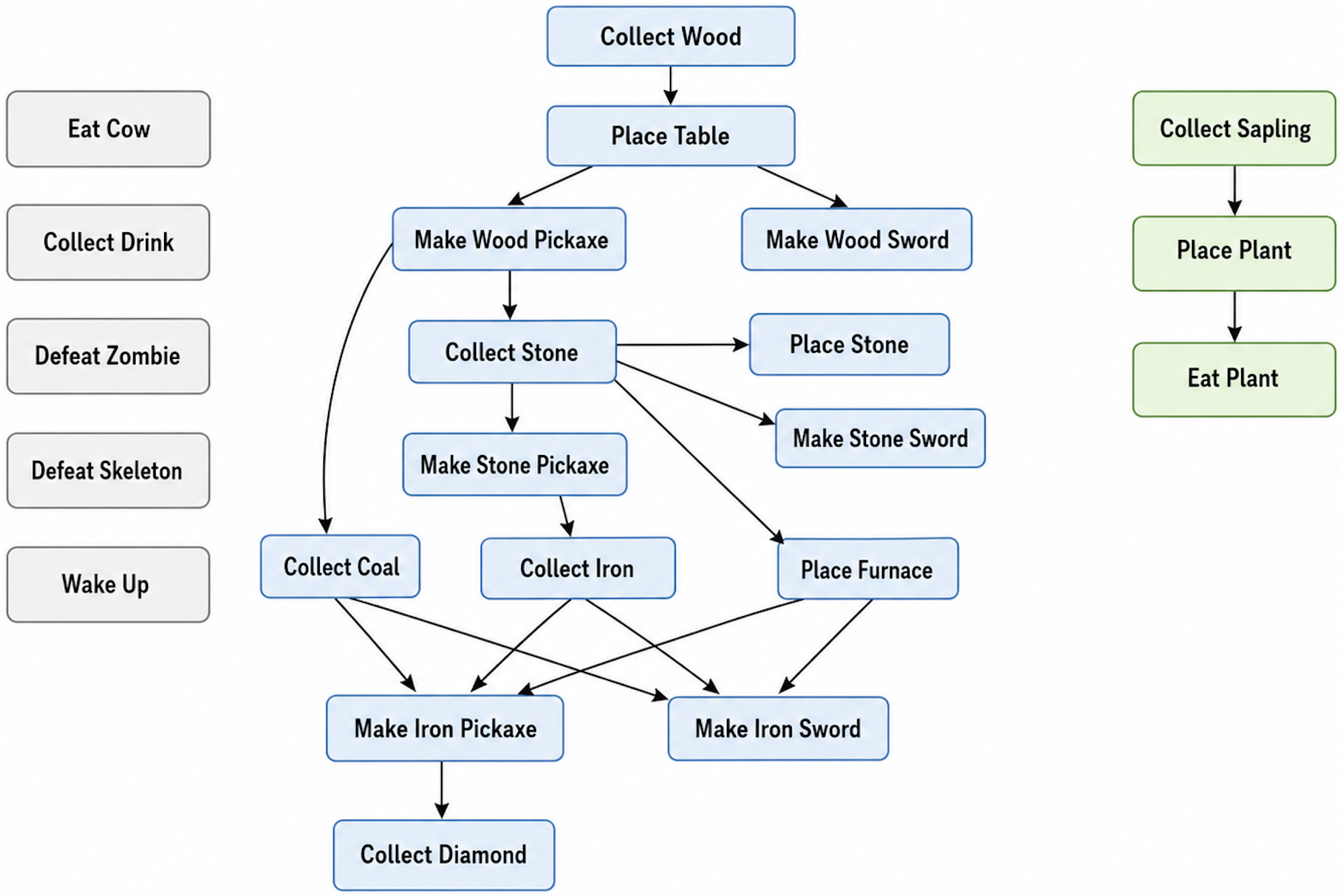}
    \caption{\textbf{Crafter achievement tech tree.} The 22 achievements available within each episode, with arrows indicating prerequisite relations \citep{hafner2022benchmarking}. Multiple arrows into a node denote conjunctive (AND) prerequisites: e.g., \textit{Make Iron Pickaxe} requires all of Place Table, Place Furnace, Collect Iron, and Collect Coal.}
    \label{fig:crafterdag}
\end{figure}

Crafter \citep{hafner2022benchmarking} is a procedurally generated 2D survival environment designed to test exploration, long term reasoning, and generalization within a single benchmark. The agent observes a $64 \times 64$ egocentric view (Figure~\ref{fig:crafter_observation}) and must collect resources, craft tools, place structures, and survive monsters across a day and night cycle. The 22 achievements are organized in a tech tree DAG (Figure~\ref{fig:crafterdag}) with depths ranging from 0 (collect wood, defeat zombie) to 7 (collect diamond). The overall score is the geometric aggregate of per achievement success rates (Eq.~\eqref{eq:crafter_score}) \citep{hafner2022benchmarking}, which heavily penalizes agents that neglect any single achievement and rewards balanced competence across the full tree.

The central challenge for long-horizon credit assignment is the depth of the prerequisite DAG. Reaching diamond requires nine prerequisite achievements: the agent must collect wood, place a table, craft a wood pickaxe, collect stone, collect coal, place a furnace, craft a stone pickaxe, collect iron, and craft an iron pickaxe before it can mine diamond. In one valid topological ordering, the prerequisite DAG is:
\begin{align*}
\text{Wood} \to \text{Table} \to \text{Wood Pick} \to 
\left\{\!\begin{aligned}
&\text{Stone}\to
  \begin{cases}
  \text{Stone Pick}\to\!\text{Iron}\\[-2pt]
  \text{Furnace}
  \end{cases}\\[-2pt]
&\text{Coal}
\end{aligned}\right\}
\to \text{Iron Pick} \to \textbf{Diamond}
\end{align*}
Some of these can be completed in parallel (e.g., coal can be collected any time after getting the wood pickaxe, independently of stone; furnace can be placed any time after getting stone), but the longest path through the DAG has depth~7 and traverses eight achievements. Each achievement step requires the agent to navigate to the correct location and execute the right action, and the full prerequisite set spans hundreds of primitive timesteps (approximately 320 in the episode of Figure~\ref{fig:diamond_chain}), far beyond the 15 step imagination horizon of current world model agents. The reward for collecting diamond (+1) is identical to the reward for collecting wood (+1), yet reaching diamond demands sustained, coordinated behavior across the entire DAG. This makes diamond collection a stringent test of long-horizon credit: the agent must learn that early decisions (e.g., crafting a stone pickaxe) are causally linked to a reward hundreds of steps later.

Crafter can be viewed as a distilled version of Minecraft, which poses similar long chain resource gathering challenges in a vastly more complex 3D environment \citep{guss2019minerl}. Notably, DreamerV3 \citep{hafner2023mastering} demonstrated that world model agents can collect diamonds in Minecraft from scratch without human data or curricula, highlighting diamond collection as a frontier benchmark for long-horizon model-based RL. Crafter isolates the credit assignment challenge of Minecraft's diamond chain in a controlled 2D setting with fast iteration, making it a natural testbed for methods like \wham{} that target long-horizon value propagation.

We use Craftax-Classic \citep{matthews2024craftax}, a JAX reimplementation of Crafter, for faster runtime. Sparse rewards of $+1$ are granted for each achievement (unlocked at most once per episode), with small dense rewards of $\pm 0.1$ per health point gained or lost. The Crafter and Craftax software are distributed under the MIT license.\footnote{\url{https://github.com/danijar/crafter/blob/main/LICENSE} and \url{https://github.com/MichaelTMatthews/Craftax/blob/main/LICENSE}.}

\clearpage
\subsection{Crafter Achievement Rates and Bottleneck Vignettes}\label{sec:Allachievementcurves}

\begin{table}[p]
\centering
\normalsize
\caption{\textbf{Crafter achievement success rates over $256$ evaluation episodes per seed}. Human, DreamerV3 (M/XL), and $\Delta$-IRIS values are taken from \citet{burchi2025emerald}. Panel (a) reports point estimates; for \emerald{} and \wham{}, these are IQMs across ten seeds. Panel (b) reports their $95\%$ bootstrap confidence intervals and observed minimum and maximum across seeds. $D$ is the achievement depth, and $\Delta$ is the reported \wham{} minus \emerald{} difference in percentage points.}
\label{tab:crafter_achievement_success}
\begin{tabular}{@{}c@{\hspace{0.4em}}l@{\hspace{0.4em}}r@{\hspace{0.4em}}r@{\hspace{0.4em}}r@{\hspace{0.4em}}r@{\hspace{0.4em}}r@{\hspace{0.4em}}r@{\hspace{0.4em}}r@{}}
\toprule
\multicolumn{9}{c}{\textbf{(a) Point estimates and differences}} \\
\midrule
D & Achievement & Human & \shortstack{DreamerV3\\(M)} & \shortstack{DreamerV3\\(XL)} & $\Delta$-IRIS & \emerald{} & \wham{} & $\Delta$ \\
\midrule
 & Score & 50.5\% & 34.9\% & 39.6\% & 42.5\% & 59.3\% & 68.9\% & +9.6 \\
\midrule
0 & Collect Wood & 100.0\% & 99.9\% & 99.9\% & 100.0\% & 100.0\% & 100.0\% & +0.0 \\
0 & Collect Drink & 92.0\% & 93.0\% & 96.2\% & 98.4\% & 91.5\% & 92.3\% & +0.7 \\
0 & Eat Cow & 89.0\% & 84.1\% & 94.9\% & 98.4\% & 91.0\% & 93.9\% & +3.0 \\
0 & Collect Sapling & 67.0\% & 86.3\% & 97.0\% & 96.9\% & 99.3\% & 99.2\% & -0.1 \\
0 & Defeat Zombie & 84.0\% & 87.6\% & 92.4\% & 96.9\% & 90.0\% & 90.2\% & +0.2 \\
0 & Defeat Skeleton & 31.0\% & 50.5\% & 74.3\% & 81.3\% & 74.3\% & 77.6\% & +3.3 \\
0 & Wake Up & 73.0\% & 92.2\% & 98.0\% & 89.1\% & 95.4\% & 94.1\% & -1.4 \\
1 & Place Table & 100.0\% & 99.3\% & 99.9\% & 98.4\% & 99.9\% & 100.0\% & +0.1 \\
1 & Place Plant & 24.0\% & 86.3\% & 97.0\% & 96.9\% & 99.2\% & 99.1\% & -0.1 \\
2 & Make Wood Pickaxe & 100.0\% & 96.5\% & 98.6\% & 98.4\% & 99.3\% & 99.7\% & +0.4 \\
2 & Make Wood Sword & 45.0\% & 90.0\% & 96.9\% & 98.4\% & 96.9\% & 96.5\% & -0.4 \\
2 & Eat Plant & 8.0\% & 0.4\% & 0.8\% & 0.0\% & 0.0\% & 0.1\% & +0.1 \\
3 & Collect Stone & 100.0\% & 95.4\% & 98.2\% & 98.4\% & 99.0\% & 99.3\% & +0.4 \\
3 & Collect Coal & 86.0\% & 77.3\% & 86.8\% & 90.6\% & 92.8\% & 94.4\% & +1.6 \\
4 & Place Stone & 90.0\% & 94.8\% & 98.2\% & 98.4\% & 98.3\% & 99.1\% & +0.8 \\
4 & Make Stone Pickaxe & 78.0\% & 72.0\% & 84.2\% & 95.3\% & 95.7\% & 98.2\% & +2.5 \\
4 & Make Stone Sword & 78.0\% & 80.3\% & 91.0\% & 95.3\% & 89.1\% & 95.5\% & +6.4 \\
4 & Place Furnace & 32.0\% & 90.0\% & 96.0\% & 95.3\% & 98.2\% & 99.2\% & +1.0 \\
5 & Collect Iron & 53.0\% & 12.1\% & 32.6\% & 76.6\% & 80.3\% & 90.0\% & +9.7 \\
6 & Make Iron Pickaxe & 26.0\% & 0.0\% & 0.0\% & 0.0\% & 51.0\% & 81.5\% & +30.5 \\
6 & Make Iron Sword & 22.0\% & 0.0\% & 0.0\% & 1.6\% & 54.3\% & 59.6\% & +5.3 \\
7 & Collect Diamond & 12.0\% & 0.0\% & 0.0\% & 0.0\% & 0.3\% & 12.2\% & +11.9 \\
\bottomrule
\end{tabular}
\end{table}

\begin{table}[p]
\ContinuedFloat
\centering
\normalsize
\caption[]{\textbf{Crafter achievement success rates (continued)}. Panel (b) distinguishes uncertainty in the IQM estimate from the observed range across ten seeds. All values are percentages.}
\begin{tabular}{@{}c@{\hspace{0.4em}}l@{\hspace{0.4em}}r@{\hspace{0.4em}}r@{\hspace{0.4em}}r@{\hspace{0.4em}}r@{}}
\toprule
\multicolumn{6}{c}{\textbf{(b) Confidence intervals and seed ranges}} \\
\midrule
& & \multicolumn{2}{c}{\emerald{}} & \multicolumn{2}{c}{\wham{}} \\
\cmidrule(lr){3-4}\cmidrule(lr){5-6}
D & Achievement & $95\%$ CI & $[\min,\max]$ & $95\%$ CI & $[\min,\max]$ \\
\midrule
 & Score & [58.5, 59.9] & [56.7, 60.6] & [66.9, 69.8] & [64.9, 70.4] \\
\midrule
0 & Collect Wood & [100.0, 100.0] & [100.0, 100.0] & [100.0, 100.0] & [100.0, 100.0] \\
0 & Collect Drink & [89.6, 93.0] & [86.7, 94.9] & [91.2, 93.0] & [88.3, 94.1] \\
0 & Eat Cow & [88.8, 93.8] & [87.5, 95.7] & [91.9, 95.6] & [87.1, 96.9] \\
0 & Collect Sapling & [99.0, 99.5] & [98.4, 100.0] & [98.6, 99.5] & [97.3, 99.6] \\
0 & Defeat Zombie & [88.0, 91.7] & [85.9, 93.4] & [89.2, 91.8] & [87.5, 96.5] \\
0 & Defeat Skeleton & [66.9, 77.1] & [54.7, 78.9] & [73.6, 79.8] & [68.0, 81.6] \\
0 & Wake Up & [93.3, 96.6] & [89.5, 98.4] & [90.6, 95.8] & [83.2, 97.7] \\
1 & Place Table & [99.7, 100.0] & [99.2, 100.0] & [99.8, 100.0] & [99.6, 100.0] \\
1 & Place Plant & [99.0, 99.5] & [98.4, 100.0] & [98.5, 99.5] & [97.3, 99.6] \\
2 & Make Wood Pickaxe & [99.0, 99.7] & [98.8, 100.0] & [99.2, 99.9] & [98.8, 100.0] \\
2 & Make Wood Sword & [94.3, 99.0] & [90.2, 100.0] & [93.9, 98.2] & [87.1, 99.2] \\
2 & Eat Plant & [0.0, 0.1] & [0.0, 0.4] & [0.0, 0.3] & [0.0, 0.8] \\
3 & Collect Stone & [98.4, 99.2] & [98.0, 99.6] & [98.8, 99.7] & [98.4, 100.0] \\
3 & Collect Coal & [91.6, 94.0] & [89.5, 96.1] & [93.5, 95.4] & [91.8, 96.5] \\
4 & Place Stone & [97.9, 98.8] & [96.9, 99.2] & [98.4, 99.5] & [98.0, 100.0] \\
4 & Make Stone Pickaxe & [95.4, 96.4] & [95.3, 96.9] & [97.3, 98.9] & [96.5, 99.2] \\
4 & Make Stone Sword & [87.6, 91.0] & [85.2, 92.6] & [92.9, 96.9] & [88.3, 98.0] \\
4 & Place Furnace & [97.3, 98.9] & [96.5, 99.2] & [98.5, 99.6] & [97.7, 100.0] \\
5 & Collect Iron & [74.9, 84.5] & [67.6, 88.3] & [87.5, 92.8] & [85.2, 94.1] \\
6 & Make Iron Pickaxe & [44.4, 60.7] & [34.0, 71.9] & [78.3, 84.3] & [73.8, 86.7] \\
6 & Make Iron Sword & [44.3, 66.6] & [37.5, 72.7] & [56.8, 62.1] & [54.3, 63.3] \\
7 & Collect Diamond & [0.1, 0.8] & [0.0, 1.2] & [8.7, 14.7] & [3.5, 18.4] \\
\bottomrule
\end{tabular}
\end{table}

\begin{figure}[ht]
	\centering
	\includegraphics[width=1.0\linewidth]{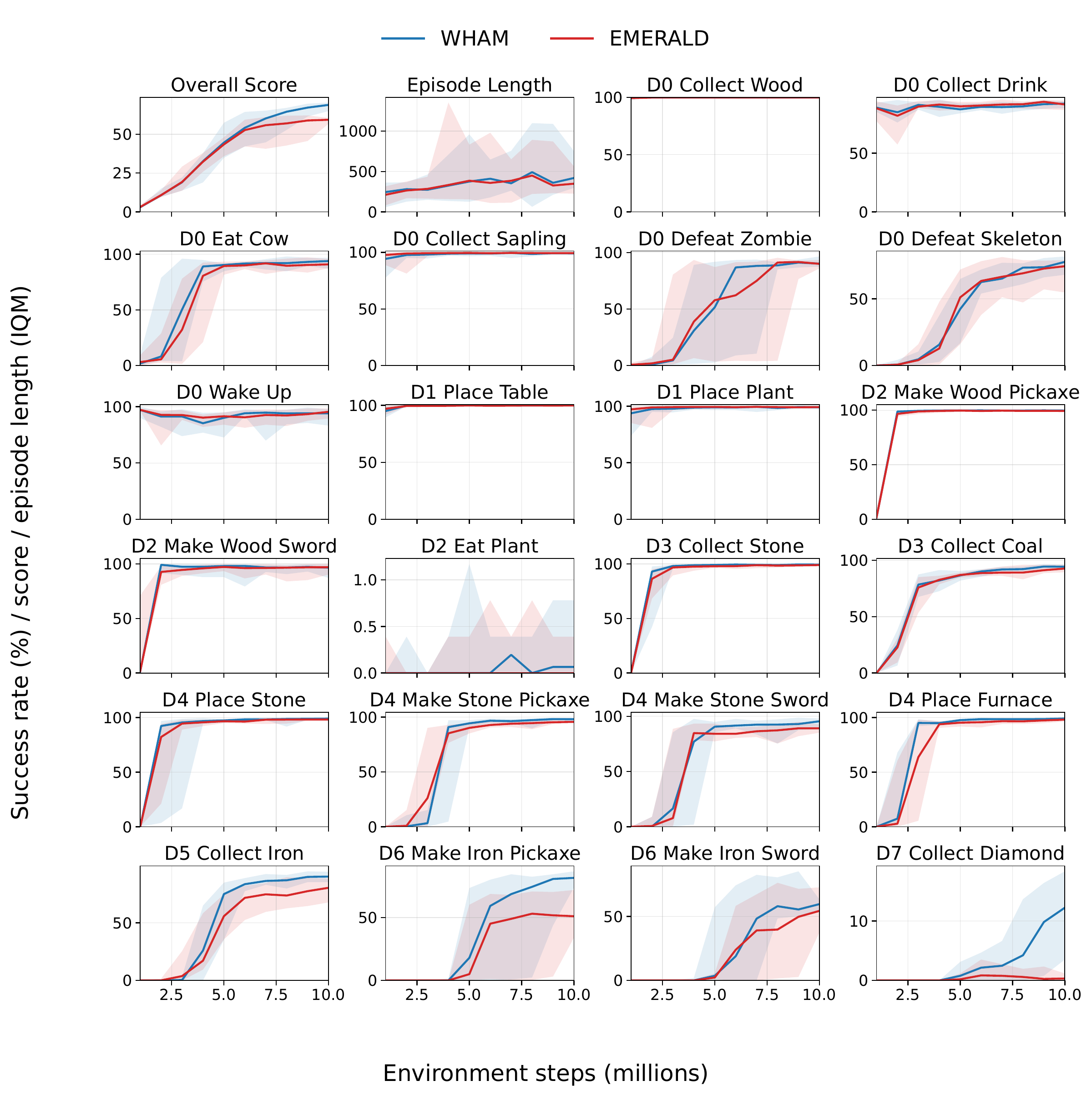}
\caption{\textbf{Crafter achievement curves}. Overall score and episode length, followed by achievement success rates ordered by depth, over $10$M environment steps. \emerald{} is red and \wham{} is blue, each with ten seeds. Lines show IQMs and shaded regions show the minimum and maximum across seeds.}
	\label{fig:achievement_score_All}
\end{figure}

\begin{figure}[ht]
	\centering
	\includegraphics[width=1.0\linewidth]{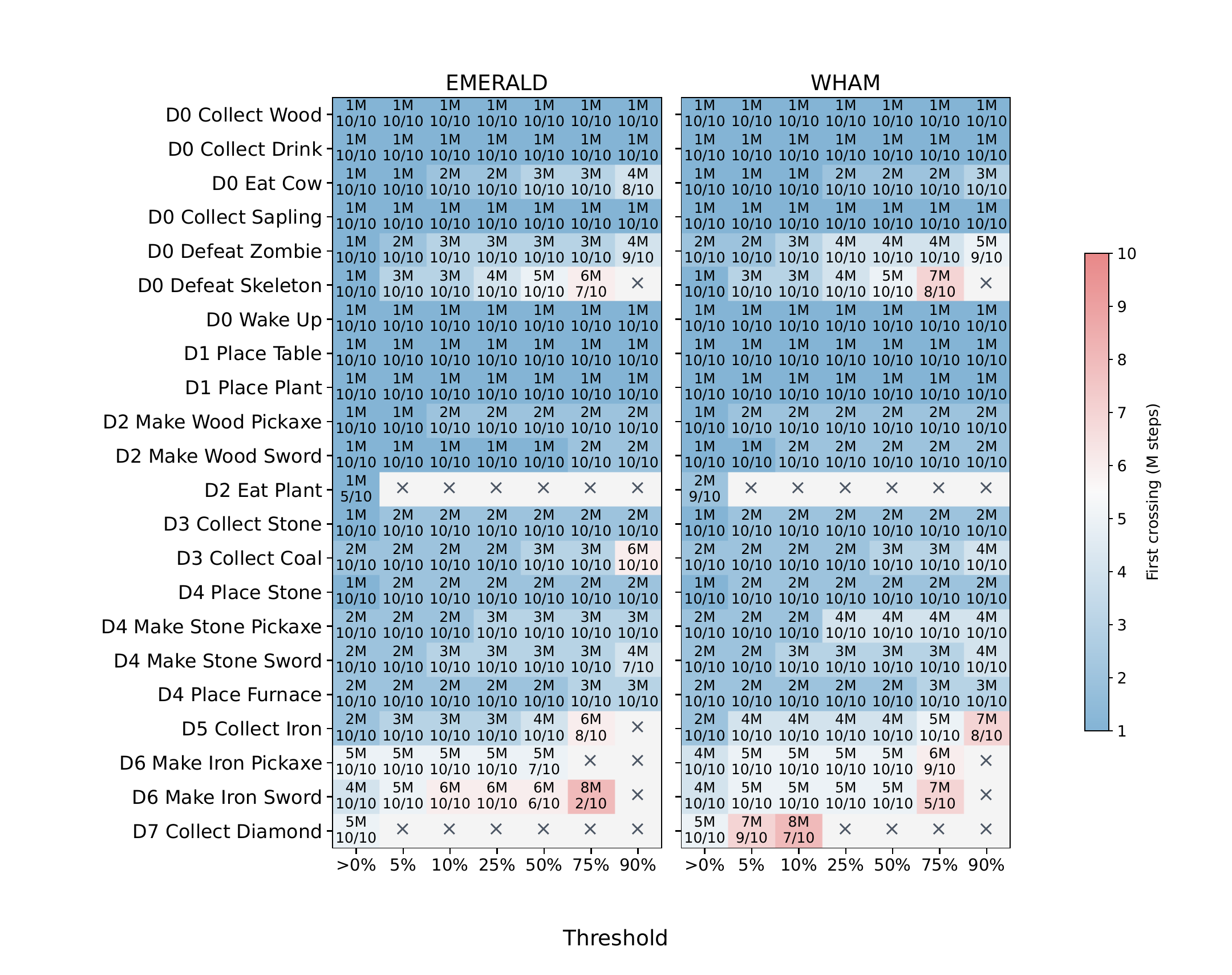}
    \caption{\textbf{Time-to-threshold comparison for achievement-chain progress}. Each cell reports the earliest crossing across seeds and the number of seeds that cross within the training budget; $\times$ indicates no crossing. Compared with \emerald{} (left), \wham{} (right) reaches the higher thresholds of the deepest achievements earlier and with higher seed coverage. The earliest \wham{} crossing of $75\%$ Iron Pickaxe success occurs at $6$M steps, with $9/10$ seeds reaching this threshold over training; the corresponding values for $10\%$ Diamond success are $8$M steps and $7/10$ seeds.}
	\label{fig:heatmap_crossing}
\end{figure}

\begin{figure}[ht]
	\centering
	\includegraphics[width=0.8\linewidth]{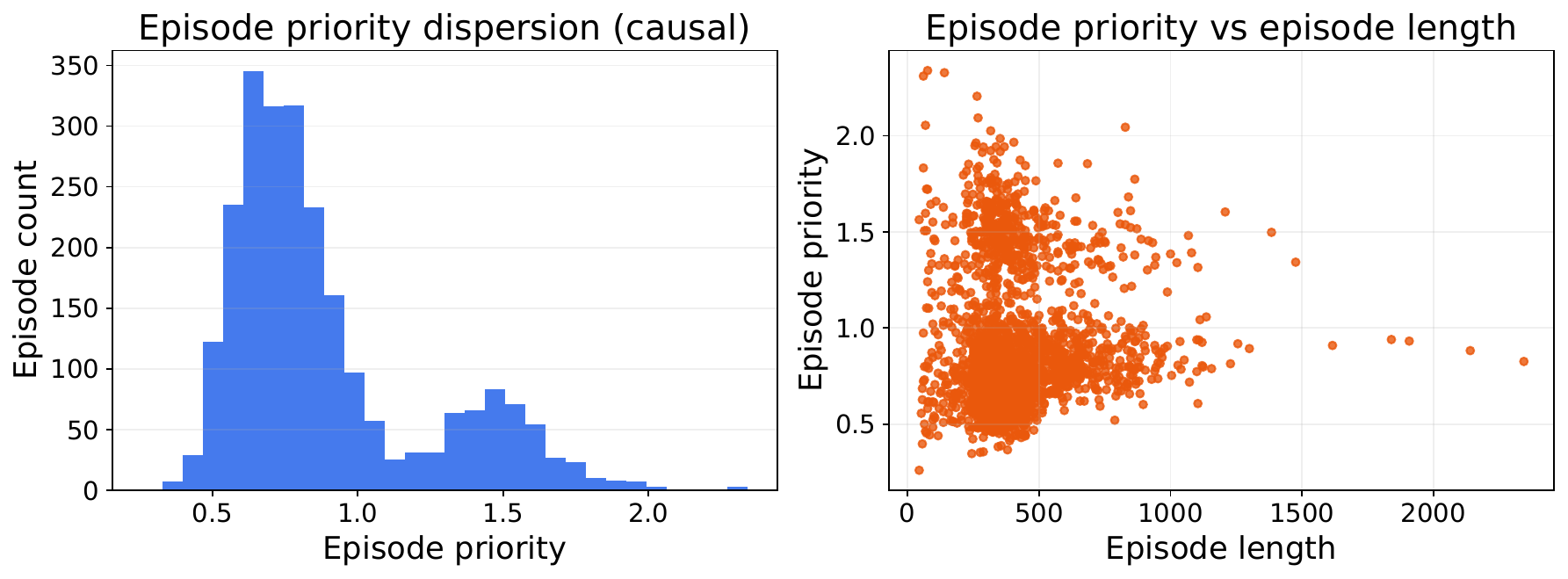}
	\caption{\textbf{Episode level causal priority} (derived from the signal in Eq.~\ref{eq:priority}). The replay buffer snapshot, taken during the final 1M environment steps, shows a bimodal structure: many low priority episodes around $0.5$ to $1.0$ and a separate group of higher priority episodes around $1.2$ to $2.0$. Episode lengths are broadly distributed across both modes, with only a few episodes exceeding 1000 and even 2000 environment steps.}
	\label{fig:episode_priority}
\end{figure}

\begin{table}[p]
\centering
\footnotesize
\setlength{\tabcolsep}{4pt}
\renewcommand{\arraystretch}{1.25}
\caption{\textbf{Crafter sprite glossary}. Listing of game sprites with their corresponding names \citep{hafner2022benchmarking}.}
\label{tab:crafter_asset_glossary}
\begin{tabular}{@{}c l c l c l@{}}
\toprule
Icon & Asset & Icon & Asset & Icon & Asset \\
\midrule
\includegraphics[height=1.6em]{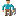} & Player &
\includegraphics[height=1.6em]{figures/crafter_assets/zombie.png} & Zombie &
\includegraphics[height=1.6em]{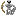} & Skeleton \\
\includegraphics[height=1.6em]{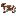} & Cow &
\includegraphics[height=1.6em]{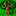} & Tree &
\includegraphics[height=1.6em]{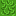} & Leaves \\
\includegraphics[height=1.6em]{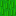} & Grass &
\includegraphics[height=1.6em]{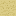} & Sand &
\includegraphics[height=1.6em]{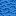} & Water \\
\includegraphics[height=1.6em]{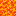} & Lava &
\includegraphics[height=1.6em]{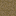} & Path &
\includegraphics[height=1.6em]{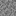} & Stone \\
\includegraphics[height=1.6em]{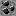} & Coal &
\includegraphics[height=1.6em]{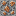} & Iron &
\includegraphics[height=1.6em]{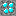} & Diamond \\
\includegraphics[height=1.6em]{figures/crafter_assets/wood.png} & Wood &
\includegraphics[height=1.6em]{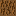} & Log &
\includegraphics[height=1.6em]{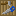} & Table \\
\includegraphics[height=1.6em]{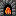} & Furnace &
\includegraphics[height=1.6em]{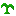} & Sapling &
\includegraphics[height=1.6em]{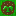} & Young plant \\
\includegraphics[height=1.6em]{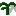} & Plant &
\includegraphics[height=1.6em]{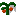} & Ripe plant &
\includegraphics[height=1.6em]{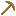} & Wood pickaxe \\
\includegraphics[height=1.6em]{figures/crafter_assets/stone_pickaxe.png} & Stone pickaxe &
\includegraphics[height=1.6em]{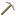} & Iron pickaxe &
\includegraphics[height=1.6em]{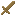} & Wood sword \\
\includegraphics[height=1.6em]{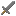} & Stone sword &
\includegraphics[height=1.6em]{figures/crafter_assets/iron_sword.png} & Iron sword &
\includegraphics[height=1.6em]{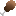} & Food \\
\includegraphics[height=1.6em]{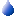} & Drink &
\includegraphics[height=1.6em]{figures/crafter_assets/health.png} & Health &
\includegraphics[height=1.6em]{figures/crafter_assets/energy.png} & Energy \\
\bottomrule
\end{tabular}
\end{table}

\begin{figure}[t]
\centering
\includegraphics[width=1.0\linewidth]{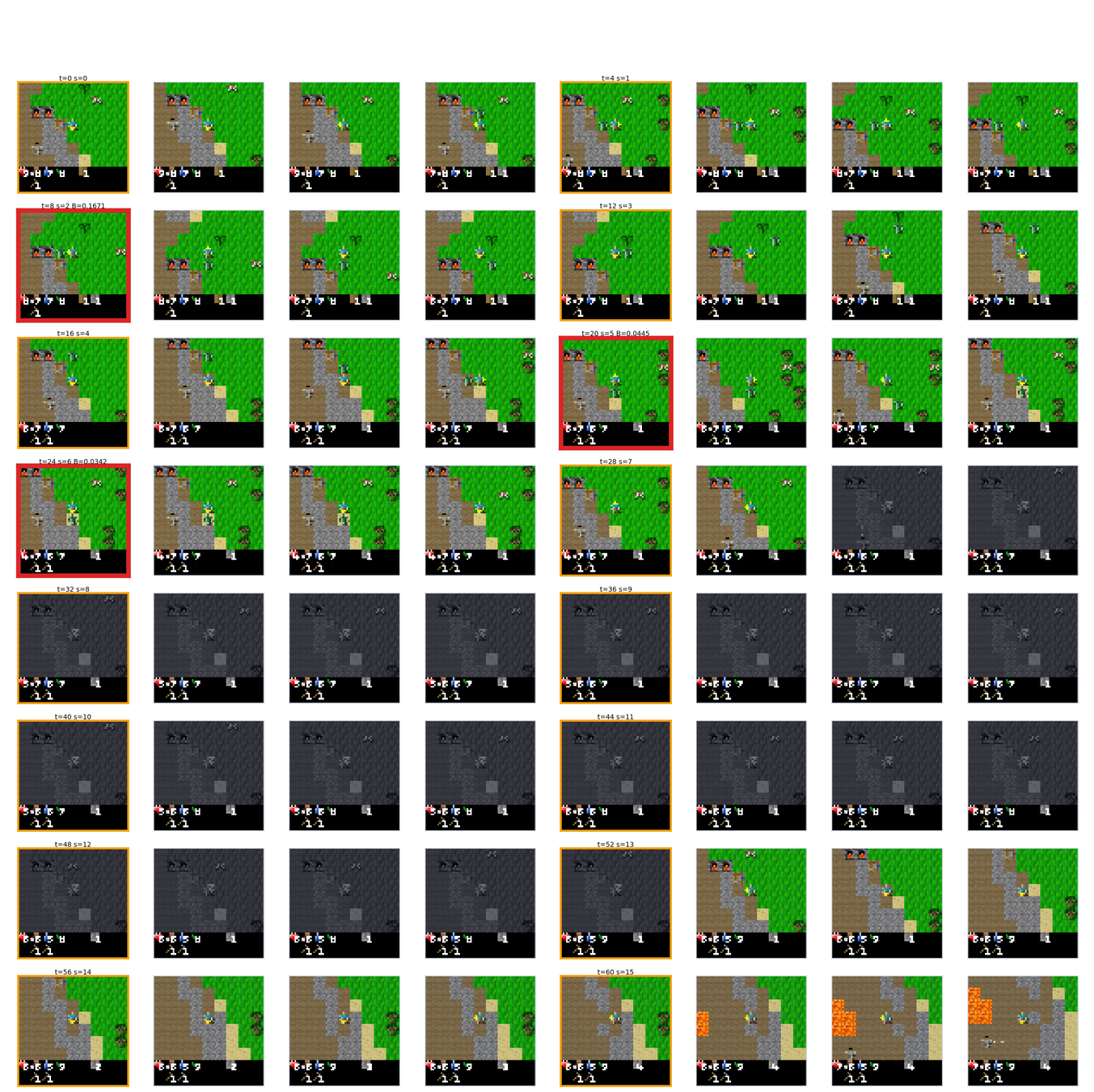}
\caption{\textbf{Fight or flight}
(\protect\includegraphics[height=1.2ex]{figures/crafter_assets/zombie.png}).
Bottleneck states (red borders) in a 64 frame chunk showing a zombie encounter.
\emph{$t=0$ to $7$:} The agent navigates; a zombie spawns nearby. No bottleneck detected (routine movement).
\emph{$t=8$ (bottleneck 1):} The zombie approaches and the agent engages, choosing to fight rather than flee. The return distributions under ``attack'' vs. ``move away'' diverge: attack risks immediate damage but may yield a kill reward; fleeing prolongs the encounter.
\emph{$t=9$ to $19$:} The agent disengages and runs; $I_2^{\mathrm{dist}}$ is low because all movement directions produce similar outcomes. \emph{$t=20$ (bottleneck 2):} The agent hits a wall, the zombie closes in, and the agent briefly fights then disengages again. The wall trap makes the fight or flee decision-critical.
\emph{$t=21$ to $23$:} Running again; low affordance.
\emph{$t=24$ (bottleneck 3):} The zombie catches up; the agent is forced to engage. Within three steps, the agent kills the zombie ($t \approx 27$, defeat zombie achievement). Note that the kill reward arrives at $t \approx 27$ but the causally critical decisions are at $t=8$, $20$, and $24$, illustrating that $I_2^{\mathrm{dist}}$ detects decision points, not reward proximity.}
\label{fig:story_zombie_engage_disengage}
\end{figure}

\begin{figure}[t]
\centering
\includegraphics[width=1.0\linewidth]{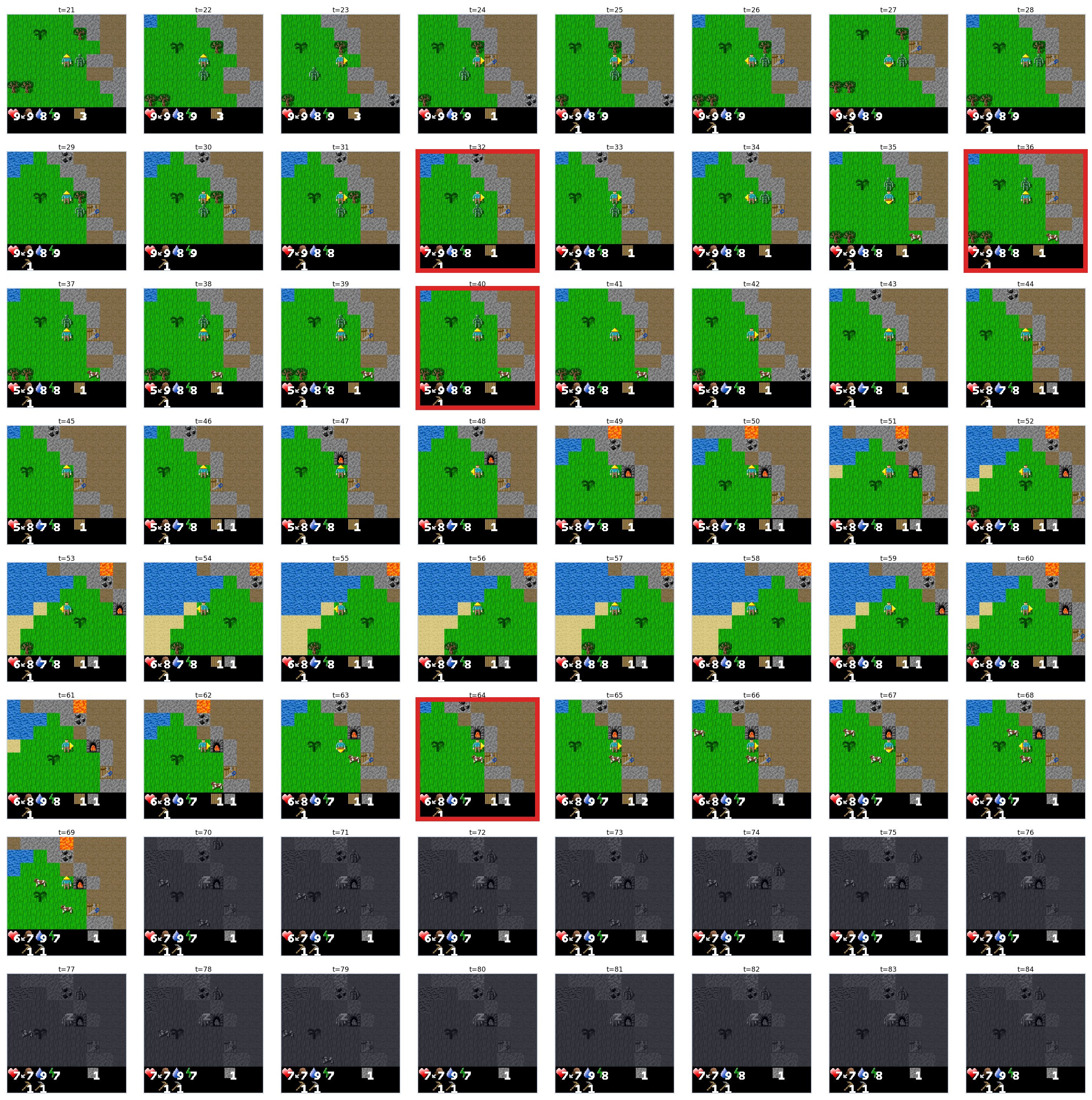}
\caption{\textbf{Interleaved chains}
(\protect\includegraphics[height=1.2ex]{figures/crafter_assets/zombie.png}\,\protect\includegraphics[height=1.2ex]{figures/crafter_assets/stone_pickaxe.png}).
Bottleneck states (red borders) in a 64 frame chunk interleaving combat and crafting chains.
\emph{$t=32$ (bottleneck 1):} The agent collects wood near a crafting table. It already has a wood pickaxe and is near a zombie that has been dealing damage ($t=30$ to $31$: two health points lost). The bottleneck reflects competing priorities: engage the zombie or continue resource gathering.
\emph{$t=36$ (bottleneck 2):} The agent engages the zombie. Combat spans $t=36$ to $40$; the agent loses two additional health points. \emph{$t=40$ (bottleneck 3):} The agent kills the zombie, unlocking the defeat zombie achievement for the first time.
\emph{$t=41$ to $63$:} The agent navigates toward a stone deposit; no bottleneck detected (routine exploration).
\emph{$t=64$ (bottleneck 4):} The agent collects stone. Two steps later at $t=66$, it crafts a stone pickaxe (wood, wood pickaxe, and stone are prerequisites in the Crafter tech tree; see Figure~\ref{fig:crafterdag}). The stone pickaxe craft is causally downstream of the stone collection at $t=64$. This chunk demonstrates that bottleneck detection naturally interleaves achievements from different chains (combat and crafting) within a single training window.}
\label{fig:story_2_fights_crafting_stone_pickaxe}
\end{figure}

\begin{figure}[t]
\centering
\includegraphics[width=1.0\linewidth]{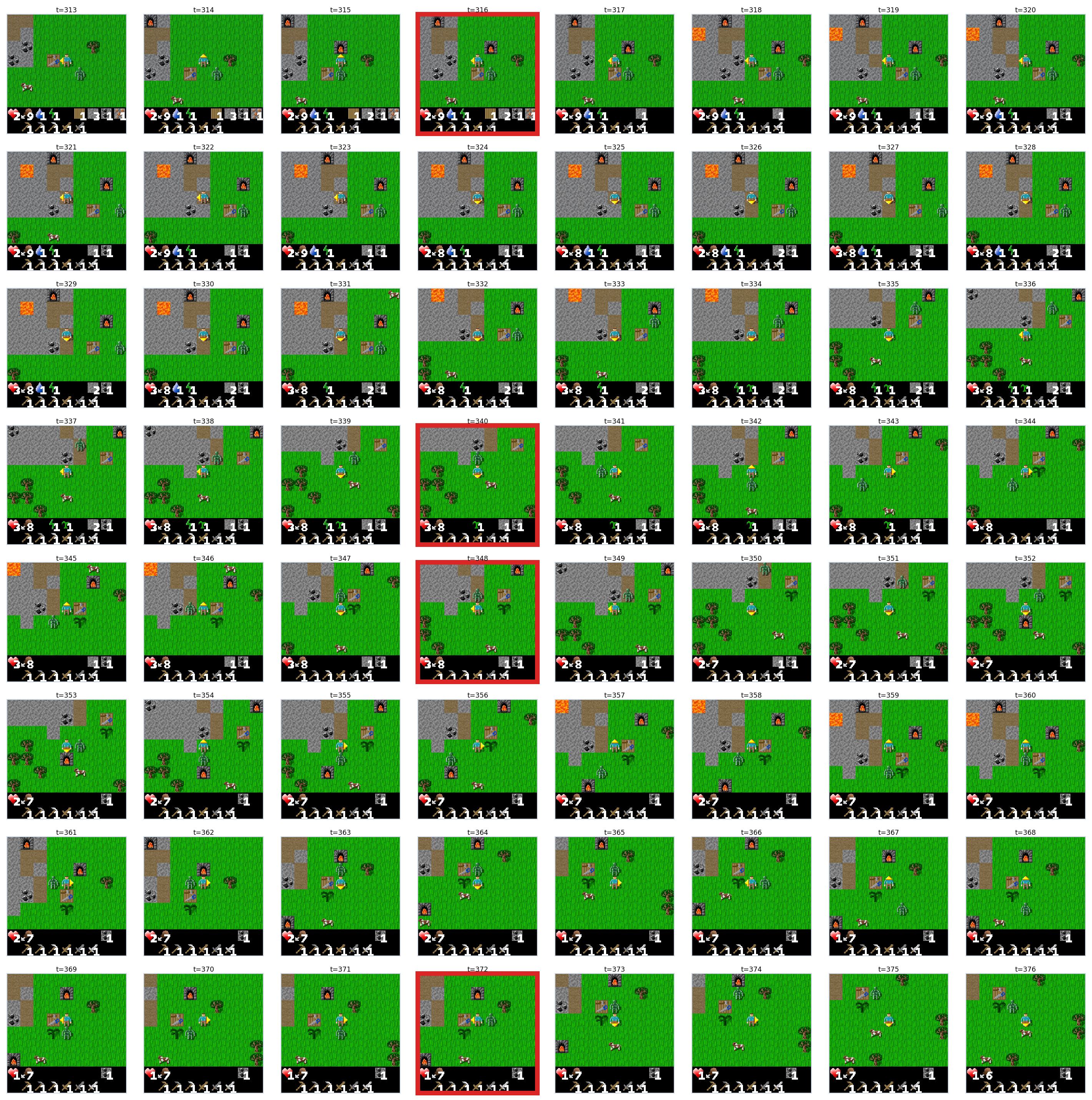}
\caption{\textbf{The iron sword paradox}
(\protect\includegraphics[height=1.2ex]{figures/crafter_assets/iron_sword.png}).
Bottleneck states (red borders) in a 64 frame chunk where the agent crafts an iron sword but never uses it in combat.
\emph{$t=316$ (bottleneck 1):} The agent stands at a crafting table \protect\includegraphics[height=1.2ex]{figures/crafter_assets/table.png} with sufficient materials. By $t=317$, it has crafted an iron sword \protect\includegraphics[height=1.2ex]{figures/crafter_assets/iron_sword.png} for the first time (achievement unlocked).
\emph{$t=340$ (bottleneck 2):} The agent loses its last energy point \protect\includegraphics[height=1.2ex]{figures/crafter_assets/energy.png} (green lightning symbol drops to zero). A zombie \protect\includegraphics[height=1.2ex]{figures/crafter_assets/zombie.png} stands directly in front of the agent. Without energy, health will begin to drain: just after $t=348$, the agent loses one health point \protect\includegraphics[height=1.2ex]{figures/crafter_assets/health.png}. The bottleneck fires because the return distributions under fight vs.\ flee diverge sharply in this depleted state.
\emph{$t=348$ (bottleneck 3):} Health drops by one point immediately afterward, with the zombie still adjacent. The situation is now critical.
\emph{$t=372$ (bottleneck 4):} The agent has a single health point remaining. The zombie is directly adjacent. The agent faces a choice between fighting and fleeing. Despite having just crafted an iron sword, the agent never uses it against this zombie. The paradox illustrates that $I_2^{\mathrm{dist}}$ correctly prioritizes survival over combat: when one health point separates the agent from episode termination, the return distribution is dominated by the binary survive or die outcome, not by the marginal damage bonus of using a sword.}
\label{fig:story_craft_sword_3_fights}
\end{figure}

\clearpage
\section*{NeurIPS Paper Checklist}

\begin{enumerate}

\item {\bf Claims}
    \item[] Question: Do the main claims made in the abstract and introduction accurately reflect the paper's contributions and scope?
    \item[] Answer: \answerYes{}
    \item[] Justification: Our theoretical (see Section \ref{sec:method} and Appendix \ref{app:theory}) and empirical insights (see Section \ref{sec:Experiments} and Appendix \ref{app:Experiments}), backed by a comprehensive analysis, fully substantiate the claims made in the abstract and introduction.

\item {\bf Limitations}
    \item[] Question: Does the paper discuss the limitations of the work performed by the authors?
    \item[] Answer: \answerYes{}
    \item[] Justification: Limitations are discussed in Section \ref{sec:conclusion}.

\item {\bf Theory assumptions and proofs}
    \item[] Question: For each theoretical result, does the paper provide the full set of assumptions and a complete (and correct) proof?
    \item[] Answer: \answerYes{}
    \item[] Justification: The main text states the key assumptions and informal consequences, while Appendix~\ref{app:theory} provides the full formal statements, assumptions, and proofs for all theoretical results.

    \item {\bf Experimental result reproducibility}
    \item[] Question: Does the paper fully disclose all the information needed to reproduce the main experimental results of the paper to the extent that it affects the main claims and/or conclusions of the paper (regardless of whether the code and data are provided or not)?
    \item[] Answer: \answerYes{}
    \item[] Justification: Our paper includes the complete source code and comprehensive step by step instructions needed to reproduce all experiments. The exact Python dependencies (with version numbers) and all random seeds are fully documented within the provided codebase (\url{https://wham-rl.github.io/}).

\item {\bf Open access to data and code}
    \item[] Question: Does the paper provide open access to the data and code, with sufficient instructions to faithfully reproduce the main experimental results, as described in supplemental material?
    \item[] Answer: \answerYes{}
    \item[] Justification: We provide the \href{https://wham-rl.github.io/}{complete source code} together with all necessary details to fully reproduce the presented experiments.

\item {\bf Experimental setting/details}
    \item[] Question: Does the paper specify all the training and test details (e.g., data splits, hyperparameters, how they were chosen, type of optimizer) necessary to understand the results?
    \item[] Answer: \answerYes{}
    \item[] Justification: Yes, training and evaluation routines are provided transparently with the \href{https://wham-rl.github.io/}{code} and are also mentioned in Section \ref{sec:Experiments}.

\item {\bf Experiment statistical significance}
    \item[] Question: Does the paper report error bars suitably and correctly defined or other appropriate information about the statistical significance of the experiments?
    \item[] Answer: \answerYes{}
    \item[] Justification: For reporting the performance and confidence, we follow established statistical procedures from prior works \citep{agarwal2021deep,burchi2025emerald} applied to the same benchmark.

\item {\bf Experiments compute resources}
    \item[] Question: For each experiment, does the paper provide sufficient information on the computer resources (type of compute workers, memory, time of execution) needed to reproduce the experiments?
    \item[] Answer: \answerYes{}
    \item[] Justification: Hardware details and runtimes are provided in Section \ref{sub:runtimes}.

\item {\bf Code of ethics}
    \item[] Question: Does the research conducted in the paper conform, in every respect, with the NeurIPS Code of Ethics \url{https://neurips.cc/public/EthicsGuidelines}?
    \item[] Answer: \answerYes{}
    \item[] Justification: This work fully complies with the NeurIPS Code of Ethics in every respect.

\item {\bf Broader impacts}
    \item[] Question: Does the paper discuss both potential positive societal impacts and negative societal impacts of the work performed?
    \item[] Answer: \answerNA{}
    \item[] Justification: Our work introduces a general methodological advance for deep reinforcement learning research. As such, it has no direct applications or immediate societal consequences, and broader impacts are not discussed.

\item {\bf Safeguards}
    \item[] Question: Does the paper describe safeguards that have been put in place for responsible release of data or models that have a high risk for misuse (e.g., pretrained language models, image generators, or scraped datasets)?
    \item[] Answer: \answerNA{}
    \item[] Justification: No safeguards or misuse mitigations apply.

\item {\bf Licenses for existing assets}
    \item[] Question: Are the creators or original owners of assets (e.g., code, data, models), used in the paper, properly credited and are the license and terms of use explicitly mentioned and properly respected?
    \item[] Answer: \answerYes{}
    \item[] Justification: All related assets (code, data, and models) used in this work are transparently referenced and properly credited to their original creators. Licenses and terms of use are explicitly mentioned and respected.

\item {\bf New assets}
    \item[] Question: Are new assets introduced in the paper well documented and is the documentation provided alongside the assets?
    \item[] Answer: \answerYes{}
    \item[] Justification: The code port of \emerald{} and the implementation of \wham{} are available on the \href{https://wham-rl.github.io/}{project webpage}, along with accompanying documentation.

\item {\bf Crowdsourcing and research with human subjects}
    \item[] Question: For crowdsourcing experiments and research with human subjects, does the paper include the full text of instructions given to participants and screenshots, if applicable, as well as details about compensation (if any)?
    \item[] Answer: \answerNA{}
    \item[] Justification: This paper does not involve crowdsourcing or research with human subjects.

\item {\bf Institutional review board (IRB) approvals or equivalent for research with human subjects}
    \item[] Question: Does the paper describe potential risks incurred by study participants, whether such risks were disclosed to the subjects, and whether Institutional Review Board (IRB) approvals (or an equivalent approval/review based on the requirements of your country or institution) were obtained?
    \item[] Answer: \answerNA{}
    \item[] Justification: This paper does not involve research with human subjects.

\item {\bf Declaration of LLM usage}
    \item[] Question: Does the paper describe the usage of LLMs if it is an important, original, or non standard component of the core methods in this research? Note that if the LLM is used only for writing, editing, or formatting purposes and does \emph{not} impact the core methodology, scientific rigor, or originality of the research, declaration is not required.
    \item[] Answer: \answerNA{}
    \item[] Justification: LLM usage was limited to writing assistance, specifically editing and formatting.

\end{enumerate}

\end{document}